\documentclass[twoside,11pt]{article}

\usepackage{amsmath,amsthm,mathtools}
\usepackage[preprint,nohyperref]{jmlr2e}

\usepackage{microtype}
\usepackage{enumitem}
\usepackage{xcolor}
\usepackage{tikz}
\usepackage{algorithm}
\usepackage{algpseudocode}
\usepackage{float}
\usepackage{standalone}
\usepackage{booktabs}
\usepackage{makecell}
\usepackage{tabularx}
\usepackage{placeins}
\usepackage{caption}
\usepackage{pifont}
\usepackage{hyperref} 

\newcommand{\cmark}{\textcolor{green!60!black}{\ding{51}}}
\newcommand{\xmark}{\textcolor{red!75!black}{\ding{55}}}

\usetikzlibrary{arrows.meta,positioning,calc}
\definecolor{sketchblue}{RGB}{70,130,180}
\definecolor{sketchgreen}{RGB}{60,179,113}

\DeclareMathOperator{\essinf}{ess inf}

\definecolor{mypink}{RGB}{231,84,128}

\title{Certified Bounds for KL-Constrained Robust Optimal Transport via $\epsilon$-Contamination Sets}
\author{\name Zihan Yu\thanks{Corresponding author.} \email zihan.yu@manchester.ac.uk \\
       \addr Department of Computer Science, The University of Manchester, Manchester, United Kingdom
       \AND
       \name Mengqi Chen \email Mengqi.Chen.2@warwick.ac.uk \\
       \addr Department of Statistics, University of Warwick, Coventry, United Kingdom
       \AND
       \name Theodoros Damoulas \email T.Damoulas@warwick.ac.uk \\
       \addr Department of Statistics, University of Warwick, Coventry, United Kingdom\\
       \addr Department of Computer Science, University of Warwick, Coventry, United Kingdom
       \AND
       \name Samuel Kaski \email samuel.kaski@manchester.ac.uk \\
       \addr Department of Computer Science, The University of Manchester, Manchester, United Kingdom\\
       \addr Department of Computer Science, Aalto University, Espoo, Finland\\
       \addr ELLIS Institute, Finland
       \AND
       \name Michele Caprio \email Michele.Caprio@warwick.ac.uk \\
       \addr Department of Computer Science, University of Warwick, Coventry, United Kingdom}

\begin{document}
\jmlrheading{}{2026}{}{}{}{}{Zihan Yu, Mengqi Chen, Theodoros Damoulas, Samuel Kaski, and Michele Caprio}

\ShortHeadings{Certified Bounds for KL-Constrained OT}{Yu, Chen, Damoulas, Kaski, and Caprio}

\firstpageno{1}
\maketitle

\section*{Abstract}
Optimal transport (OT) compares probability distributions while accounting for their underlying geometry. However, it enforces fixed marginals, making it sensitive to their uncertainty. Robust OT (ROT) accounts for such uncertainty by allowing marginals to vary within ambiguity sets, but the constrained problem can be computationally demanding for generic convex solvers. Penalty-based relaxations, such as unbalanced OT, are more tractable but control marginal deviations only indirectly, possibly violating prescribed constraints. For finite categorical marginals under independent sampling and uniform misclassification over the remaining categories, we obtain both explicit control over marginal deviations and tractable computation. Using sample sizes, a noise-rate upper bound and known positive lower bounds on clean category probabilities, we calibrate Kullback--Leibler (KL) ball radii for both marginals with finite-sample coverage guarantees. Inner and outer approximations of these balls by Linear Vacuous (LV) distortion balls have a structure that reduces the surrogate problems to standard balanced OT, solvable with existing solvers. The outer and inner optima thus yield certified lower and upper bounds, respectively, on the exact KL-constrained ROT value. We empirically assess bound tightness on synthetic data and demonstrate reduced runtime on controlled CIFAR-10 and CIFAR-10N screening tasks while preserving all tested decisions of direct constrained optimization.

\begin{keywords}
Robust optimal transport, Marginal uncertainty, Kullback--Leibler divergence, Statistical calibration, Imprecise probability
\end{keywords}

\section{Introduction}
\label{intro}
Optimal transport (OT) provides a geometry-aware way to compare probability distributions by minimizing the cost of transporting mass between them under a prescribed ground cost. Its geometric interpretation and well-developed computational framework have made OT an important tool in modern machine learning and data analysis \citep{10.1561/2200000073,10740308}, with applications ranging from generative modeling \citep{lipman2023flow,tong2024improving}, multimodal learning \citep{chen2023plot,10376751} and computational biology \citep{bunneOT2024,kleinMappingCellsTime2025}.

In practice, however, the underlying distributions are often accessible only through finite samples, making the comparison of empirical measures a central setting for OT-based methods. In this work, we focus on probability distributions over a finite number of categories, which commonly arise in classification problems. OT offers a useful approach to comparing such distributions, as it accounts for the underlying relationships between categories through the ground cost \citep{NIPSa9eb8122}. For such distributions, empirical marginal weights provide estimates of the underlying population proportions and are therefore subject to sampling variability. With limited samples, these estimates may deviate from the true population proportions, with low-probability categories particularly likely to be underrepresented or even unobserved \citep{10.1111/rssb.12236}. In addition, noisy or imperfect observations may cause an observation belonging to one category to be incorrectly assigned to another, a phenomenon known as category misclassification \citep{6685834}. Such misclassification further distorts the allocation of probability mass across categories. These effects make the empirical marginal weights inherently uncertain. Classical OT, however, treats them as exact, causing sampling fluctuations and misclassification-induced mass misallocations to be directly reflected in the transport discrepancy. This motivates retaining the geometric structure of OT while accounting for uncertainty in the marginal weights.

\begin{figure}[h!]
    \centering
    \includegraphics[width=\textwidth]{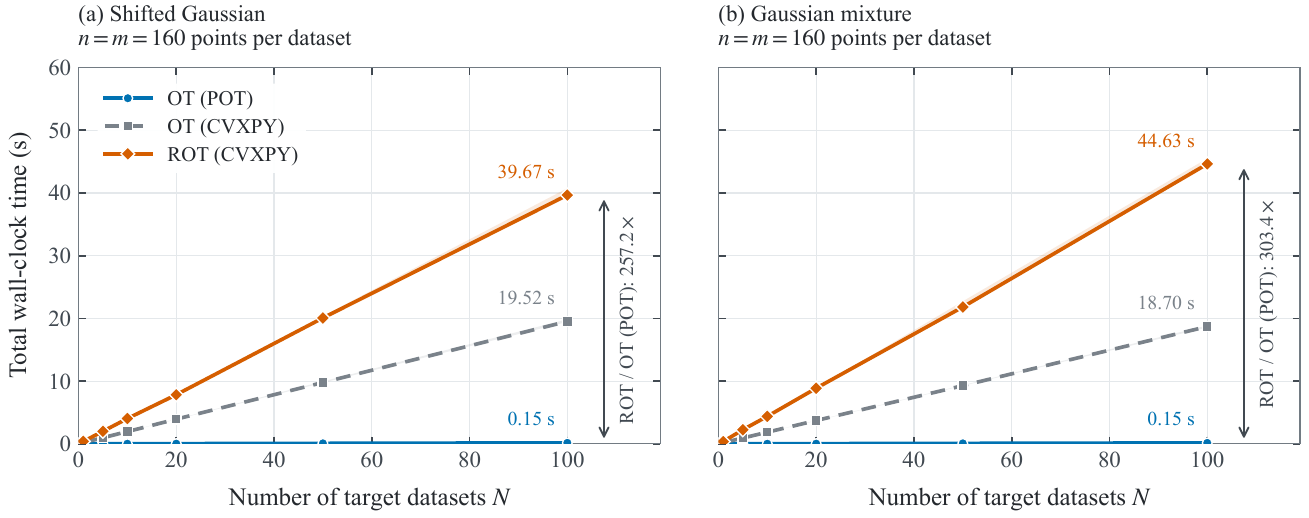}
    \caption{
    Cumulative runtime of OT and KL-constrained ROT on shifted Gaussian (left) and Gaussian mixture (right) data. Both marginal KL radii for ROT are $0.01$. Curves show medians across five seeds; shading indicates the interquartile range. Arrow labels at $N=100$ report the ratio of the ROT (CVXPY) median runtime to that of OT (POT).}
    \label{fig:solver-scaling}
\end{figure}

One direct approach is to model the uncertain marginals as ambiguity sets and solve the resulting constrained OT problem, referred to as robust optimal transport (ROT) \citep{balaji2020robust}. In this paper, we consider ROT with finite categorical marginals and focus on KL divergence balls because their radii can be calibrated to provide finite-sample coverage guarantees under suitable assumptions \citep{9097208}. These calibrated radii specify the admissible levels of marginal uncertainty associated with a prescribed coverage probability. Preserving these constraints is therefore important for maintaining the statistical interpretation of the resulting ROT value. However, directly solving this formulation with generic convex solvers can be computationally demanding, particularly at scale \citep{mukherjee2021outlier}. In contrast to classical OT, which benefits from highly optimized specialized solvers \citep{JMLR:v23:20-277}, the KL-constrained formulation considered here does not directly fit the fixed-marginal structure required by standard OT solvers. As a result, solving ROT through generic convex optimization can become increasingly costly as the number of comparisons grows. Let $n$ and $m$ denote the numbers of source and target support points, respectively. Figure~\ref{fig:solver-scaling} illustrates the cumulative runtime gap between the tested CVXPY implementation \citep{diamond2016cvxpy} of constrained ROT and the POT network simplex implementation \citep{JMLR:v22:20-451} of ordinary OT, when one fixed source dataset is compared with $N$ target datasets and $n=m=160$ is held fixed. This motivates computational approaches that can retain the robustness of ROT while leveraging efficient standard OT solvers.

\begin{figure}[h!]
    \centering
    \includegraphics[width=0.83\textwidth]{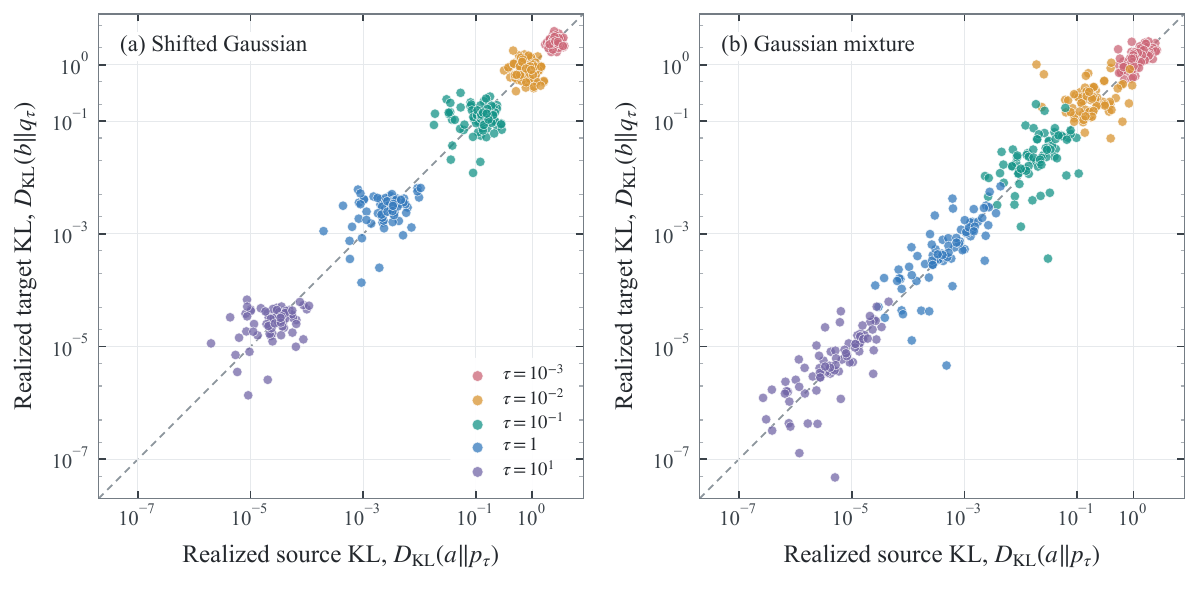}
    \caption{
    Realized marginal discrepancies under fixed shared penalties $\tau_s=\tau_t=\tau$. The left and right panels correspond to shifted Gaussian and Gaussian mixture distributions, respectively. Each point represents one problem instance at a given $\tau$, with colors indicating different penalty coefficients. The horizontal and vertical axes show $D_{\mathrm{KL}}(a\|p_\tau)$ and $D_{\mathrm{KL}}(b\|q_\tau)$ on logarithmic scales, respectively. The dashed line indicates equal source and target discrepancies.
    }
    \label{fig:weakness}
\end{figure}

A common alternative is to relax the marginal constraints through penalty terms in the objective. This gives rise to penalized OT formulations \citep{pmlr-v119-pham20a,JMLR:v24:22-1158}, including mass-preserving and unbalanced variants, where deviations of the marginals are controlled through divergence-based penalties. Efficient specialized algorithms are available for some penalized formulations; for example, \cite{Le2021} develop Sinkhorn-based methods for mass-preserving KL-penalized robust OT. However, the penalty parameters control marginal deviations only indirectly, as they determine the trade-off between transport cost and marginal deviations without directly specifying the maximum allowable deviations. Thus, the optimized marginals are not guaranteed to satisfy the statistically calibrated KL constraints. To recover the solution of the original constrained ROT problem, the penalty parameters generally need to be tuned for each problem instance \citep{SEJOURNE2023407}. Figure~\ref{fig:weakness} illustrates this issue by setting both penalty coefficients to a common value $\tau_s=\tau_t=\tau$. Denoting the resulting optimized marginals by $p_\tau$ and $q_\tau$, we measure their deviations from the nominal source and target marginals $a$ and $b$ using $D_{\mathrm{KL}}(a\|p_\tau)$ and $D_{\mathrm{KL}}(b\|q_\tau)$, respectively. The figure shows that these deviations vary across problem instances even when $\tau$ is fixed, and that equal penalty coefficients do not generally produce equal deviations for the source and target marginals. This illustrates the difficulty of using fixed penalty coefficients to recover the solution of the constrained ROT problem with statistically calibrated KL radii.

\begin{figure}[t]
    \centering
    \includegraphics[width=0.83\textwidth]{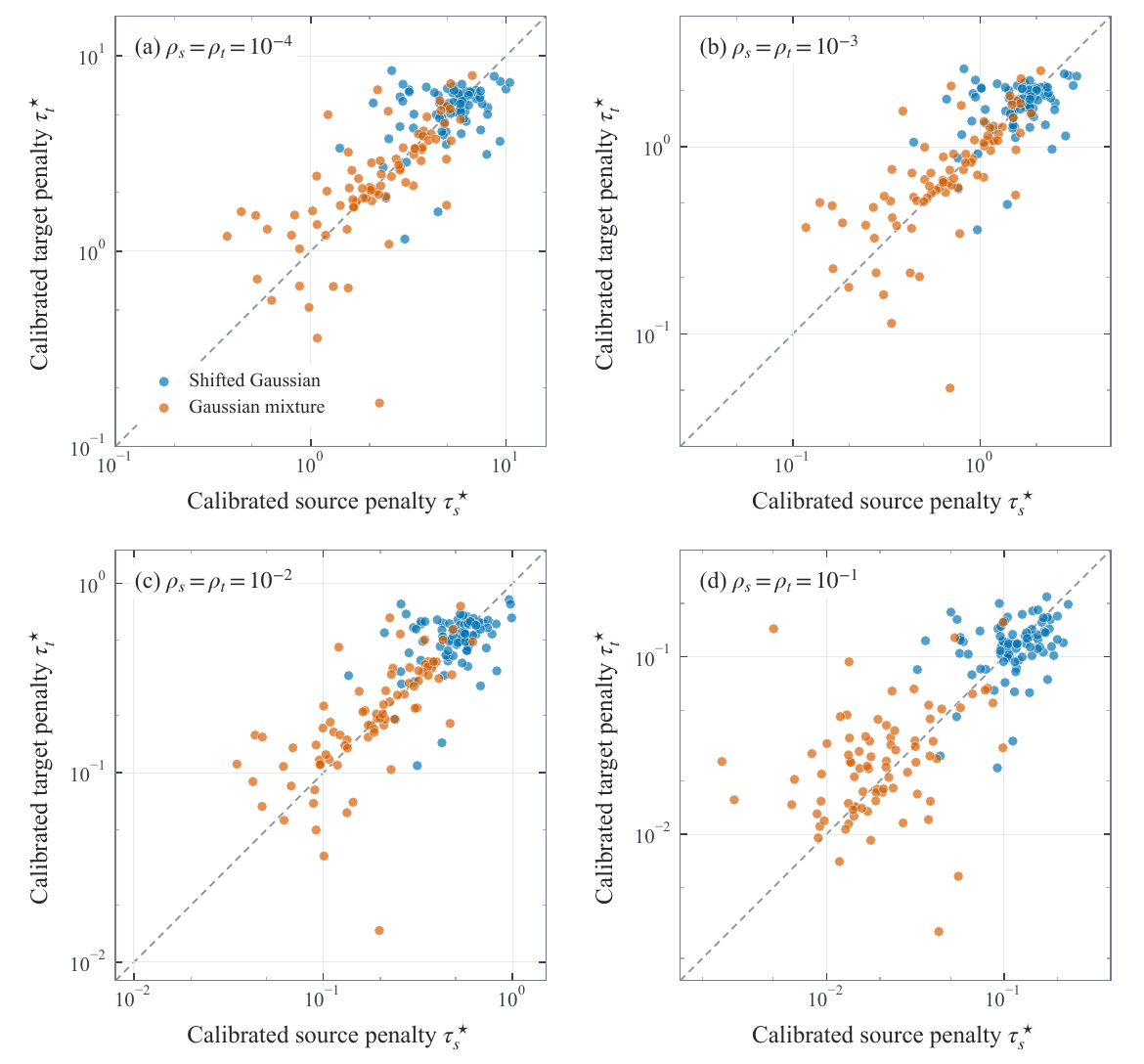}
    \caption{
    Calibrated penalty coefficients for prescribed KL discrepancy levels. The four plots correspond to equal source and target bounds $\rho_s=\rho_t\in\{10^{-4},10^{-3},10^{-2},10^{-1}\}$. Each point shows the calibrated pair $(\tau_s^\star,\tau_t^\star)$ for one problem instance, with colors distinguishing the two distribution families. Both axes use logarithmic scales, and the dashed line denotes $\tau_s^\star=\tau_t^\star$.
    }
    \label{fig:calibration}
\end{figure}

Figure~\ref{fig:calibration} further shows that, for prescribed source and target KL discrepancy bounds $\rho_s$ and $\rho_t$, the penalty coefficients required to match these bounds vary across instances. Matching the prescribed bounds is therefore possible in the tested instances through parameter tuning, but requires additional instance-specific calibration.

\subsection{Key Ideas and Main Results}
The preceding discussion highlights a practical tension between computational efficiency and the preservation of statistically calibrated marginal uncertainty sets. More specifically, the question is how to solve ROT efficiently while retaining the statistical interpretation of the original KL-constrained formulation. Generally speaking, numerical accuracy and computational speed often involve a trade-off. Higher numerical accuracy typically requires more computation time, and vice versa. Thus, our starting point is to ask whether we can construct a reliable approximation to the exact ROT value that simplifies computation.

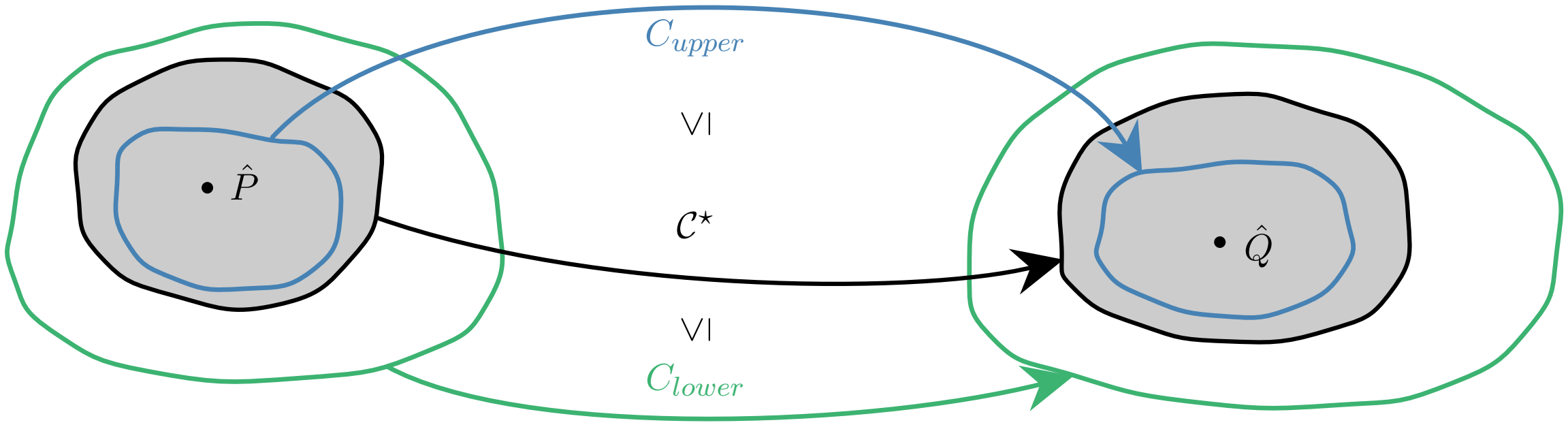
\begin{figure}[t]
    \centering
    \begin{tikzpicture}[x=1cm,y=1cm,line cap=round,line join=round,>={Stealth[length=5mm,width=4.5mm]}]

\tikzset{
  blue stroke/.style={draw=sketchblue,line width=1.35pt},
  green stroke/.style={draw=sketchgreen,line width=1.35pt},
  black stroke/.style={draw=black,line width=1.25pt},
  mark text blue/.style={text=sketchblue},
  mark text green/.style={text=sketchgreen},
  center text/.style={text=black},
  small mark/.style={text=black},
  pq/.style={text=black}
}

% left green outer region
\draw[green stroke]
  plot[smooth cycle,tension=0.9] coordinates {
    (0.35,3.35) (0.55,4.15) (1.00,4.85) (1.80,5.15) (2.75,5.35)
    (3.70,5.20) (4.55,4.85) (5.10,4.15) (5.35,3.35) (5.25,2.50)
    (4.55,1.95) (3.30,1.70) (1.85,1.75) (0.80,2.15) (0.35,2.75)
  };

% left black region
\filldraw[fill=gray!40, black stroke]
  plot[smooth cycle,tension=0.9] coordinates {
    (1.02,3.60) (1.12,4.28) (1.70,4.78) (2.55,4.98) (3.35,4.78)
    (4.00,4.35) (4.12,3.65) (3.85,2.95) (3.05,2.45) (2.00,2.55)
    (1.25,2.95)
  };

% left blue inner region
\draw[blue stroke]
  plot[smooth cycle,tension=0.9] coordinates {
    (1.42,3.70) (1.58,4.16) (2.20,4.26) (2.95,4.16) (3.52,4.00)
    (3.72,3.38) (3.42,2.80) (2.72,2.62) (2.02,2.72) (1.52,3.10)
  };

% right green outer region
\draw[green stroke]
  plot[smooth cycle,tension=0.9] coordinates {
    (10.20,2.85) (10.45,3.85) (11.15,4.60) (12.10,5.05) (13.25,5.12)
    (14.45,4.95) (15.45,4.50) (16.15,3.90) (16.25,3.00) (15.95,2.20)
    (15.10,1.62) (13.95,1.42) (12.55,1.45) (11.30,1.72) (10.45,2.10)
  };

% right black region
\filldraw[fill=gray!40, black stroke]
  plot[smooth cycle,tension=0.9] coordinates {
    (11.15,3.05) (11.25,3.85) (11.85,4.38) (12.85,4.62) (13.70,4.48)
    (14.45,4.10) (14.72,3.35) (14.55,2.60) (13.85,2.18) (12.82,2.08)
    (11.95,2.25) (11.30,2.60)
  };

% right blue inner region
\draw[blue stroke]
  plot[smooth cycle,tension=0.9] coordinates {
    (11.56,3.22) (11.76,3.72) (12.45,3.86) (13.18,3.92) (13.84,3.78)
    (14.10,3.30) (14.06,2.82) (13.52,2.42) (12.78,2.34) (12.05,2.52)
    (11.58,2.84)
  };

% top blue arrow
\draw[blue stroke,-{Stealth[length=5.2mm,width=4.8mm]}]
  (3.02,4.18) .. controls (4.75,6.05) and (10.80,5.90) .. (11.98,3.8);

% bottom green arrow
\draw[green stroke,-{Stealth[length=5.2mm,width=4.8mm]}]
  (4.2,1.82) .. controls (5.55,1.08) and (9.10,1.18) .. (11.27,1.72);

% middle black arrow
\draw[black stroke,-{Stealth[length=5.2mm,width=4.8mm]}]
  (4.1,3.35) .. controls (6.35,2.56) and (9.70,2.56) .. (11.17,2.92);

% labels P and Q with dots
\fill (2.35,3.66) circle (1.7pt);
\node[pq] at (2.73,3.72) {$\hat{P}$};
\fill (12.78,3.10) circle (1.7pt);
\node[pq] at (13.18,3.06) {$\hat{Q}$};

% center text and wedges
\node[center text] at (7.38,4.32)
    {\rotatebox{90}{$\le$}};

\node[center text] at (7.38,3.28)
    {$\mathcal{C}^\star$};

\node[center text] at (7.38,2.20)
    {\rotatebox{90}{$\le$}};

% top and bottom formulas
\node[mark text blue] at (7.38,5.2)
  % {$\mathrm{ROT}_{\mathrm{LV}-\mathrm{inner}}=(1-\epsilon)\mathrm{OT}(P,Q)$};
  {$ C_{upper}$};
\node[mark text green] at (7.38,1.68)
  % {$\mathrm{ROT}_{\mathrm{LV}-\mathrm{outer}}=(1-\epsilon^{\ast})\mathrm{OT}(P,Q)$};
  {$C_{lower}$};

\end{tikzpicture}
    \caption{Schematic of the LV bounds for KL-constrained OT. The black boundaries enclose the KL ambiguity sets centered at the reference distributions $\hat P$ and $\hat Q$. The blue and green boundaries denote the inner and outer LV approximations, respectively. Minimizing the OT cost over the inner sets gives the upper bound $C_{\mathrm{upper}}$, while minimizing over the outer sets gives the lower bound $C_{\mathrm{lower}}$, so that $C_{\mathrm{lower}}\leq\mathcal C^\star\leq C_{\mathrm{upper}}$.}
    \label{fig:schematic diagram}
\end{figure}

The theory of imprecise probability \citep{walley} describes uncertainty through lower and upper probabilities instead of single precise values. Interval bounds can provide a cautious representation of uncertainty and may be easier to compute than exact values under suitable conditions \citep{TESSEM199295}. Inspired by this perspective, we seek to construct lower and upper bounds on the KL-constrained ROT value rather than computing it exactly. To achieve this, we propose a framework that uses Linear Vacuous (LV) distortion balls to construct inner and outer approximations of prescribed KL ambiguity sets. Replacing the KL ambiguity sets with these LV approximations yields two surrogate ROT problems. By the set inclusions, the optimal values of these two surrogate problems give certified lower and upper bounds on the original ROT value. We then show that these surrogate problems can be recast as ordinary balanced OT problems on augmented supports, enabling the use of existing standard OT solvers. This provides a computationally tractable approach to obtaining certified bounds on the original KL-constrained ROT value without tuning penalty parameters. A schematic illustration of the proposed method is shown in Figure~\ref{fig:schematic diagram}.

Moreover, when the KL divergence is taken from the empirical marginal to a candidate marginal, the ambiguity set radius can be calibrated using additive sampling and noise allowances, with a finite-sample coverage guarantee under suitable assumptions. This calibration is independent of the transport cost, so a fixed KL radius retains the same interpretation across different cost functions. Each surrogate problem reduces to an ordinary balanced OT problem on augmented supports. We summarize the main properties of our method compared with existing approaches in Table~\ref{tab:method_comparison}.

\begin{table}[htbp!]
\centering
\caption{Comparison of the OT formulations considered here under marginal uncertainty. For the proposed method, the balanced OT reformulation applies to the LV surrogate problems.}
\label{tab:method_comparison}
\small
\setlength{\tabcolsep}{7pt}
\renewcommand{\arraystretch}{1.35}

\begin{tabular}{lccc}
\toprule
\textbf{Property}
& \textbf{Penalized OT}
& \textbf{KL-constrained ROT}
& \textbf{Proposed method} \\
\midrule

\makecell[l]{Prescribed KL radii\\as inputs}
& \textcolor{red}{\xmark}
& \textcolor{green!60!black}{\cmark}
& \textcolor{green!60!black}{\cmark} \\
\midrule[0.3pt]

\makecell[l]{Penalty tuning for\\constrained ROT}
& \textcolor{green!60!black}{\cmark}
& \textcolor{red}{\xmark}
& \textcolor{red}{\xmark} \\
\midrule[0.3pt]

Output
& Penalized value
& Exact ROT value
& Certified bounds \\
\midrule[0.3pt]

\makecell[l]{Solvable as ordinary\\balanced OT}
& Not directly
& Not directly
& \textcolor{green!60!black}{\cmark} \\

\bottomrule
\end{tabular}
\end{table}

Finally, we conduct experiments to validate the proposed bounds, examine how their width varies with the prescribed KL uncertainty level, and empirically compare their computational performance with direct constrained optimization. The penalty experiments above illustrate the instance dependence of the penalty coefficients when targeting prescribed KL budgets. We evaluate the proposed bounds on controlled CIFAR-10 and CIFAR-10N distribution compatibility tasks in terms of runtime and decision agreement with direct optimization, with exact refinement for unresolved cases.

\noindent\textbf{Contributions.} This work:
\begin{itemize}
\item Develops LV inner and outer approximations of different tightness for KL divergence balls, together with computable mappings from the prescribed KL radius to the corresponding LV radii.

\item Derives certified lower and upper bounds on the KL-constrained ROT value, with both bounds computable using standard OT solvers. This addresses the trade-off between computational efficiency and uncertainty control.

\item Applies these bounds to threshold-based distribution compatibility decisions, achieving computational savings while producing the same decisions as Full Exact in the tested cases.
\end{itemize}

The remainder of the paper is organized as follows. Section~\ref{Background} reviews basic concepts of OT. Section~\ref{sec-3} introduces the construction of the KL ball and derives inner and outer LV approximations of the prescribed KL set. Section~\ref{sec-bounds} develops certified bounds for the corresponding OT value. Section~\ref{sec-exp} presents the numerical experiments, and Section~\ref{concl} concludes. The appendices contain proofs and detailed calculations of the radii required to construct the proposed LV approximations.

\subsection{Related work}
A central issue in ROT is how to represent and control marginal uncertainty. Another important consideration is how to make the resulting ROT problems computationally tractable.

In terms of representing marginal uncertainty, \cite{balaji2020robust} research $f$-divergence relaxations of the marginals, with a focus on $\chi^2$ divergence. \cite{mukherjee2021outlier} propose a total variation penalized formulation for outlier ROT. They establish its equivalence to ordinary OT with a truncated cost, allowing existing OT algorithms to be used. \cite{Le2021} develop Sinkhorn-based algorithms with approximation and complexity guarantees for mass-preserving KL-penalized ROT. Their formulation penalizes $D_{\mathrm{KL}}(p\|a)$ and $D_{\mathrm{KL}}(q\|b)$, whereas we constrain the opposite orientation, $D_{\mathrm{KL}}(a\|p)\leq\rho_s$ and $D_{\mathrm{KL}}(b\|q)\leq\rho_t$. Reversing the KL arguments changes the marginal optimality conditions and the treatment of zero empirical counts. For example, if $a_i=0$, then $D_{\mathrm{KL}}(p\|a)$ is infinite whenever $p_i>0$, whereas $D_{\mathrm{KL}}(a\|p)$ does not impose that restriction. Their algorithmic guarantees for the penalized formulation therefore do not directly extend to our constrained problem.

A related line of work proposes ROT methods specifically for dealing with outliers through a contamination model. \cite{nietert22a} formulate an outlier robust Wasserstein transport by trimming observed distributions and renormalizing the retained mass. Their approach adopts a Huber contamination model, treating observed distributions as contaminated versions of the underlying clean distributions and using trimming to estimate the transport distance between them. Our LV sets can also be viewed as Huber contamination sets, which also appear in their mass addition reformulation, with a transformed radius and a rescaled objective \citep[Proposition~1]{nietert22a}. However, we use LV sets as inner and outer approximations of prescribed KL ambiguity sets centered at the observed marginals, yielding certified bounds on the corresponding KL-constrained transport objective.

Marginal uncertainty can also be modeled from the perspective of imprecise probability. For instance, \cite{LORENZINI2025109429} formulate transport under partially specified marginal probabilities using Dempster-Shafer theory. The sparsity of imprecise transport plans is further investigated by \cite{Andrea2026} through quadratic and group-lasso regularization. In a related direction, \cite{caprio2025optimal} extends the classical OT framework to lower probabilities associated with contamination sets. Our formulation considers transport between marginal distributions within $\epsilon$-contamination sets, whose linear structure facilitates efficient optimization.

From a computational perspective, several studies on ROT seek to improve algorithmic efficiency. \cite{mukherjee2021outlier} establish the equivalence of their total-variation penalized formulation to ordinary OT with a truncated cost, allowing existing OT algorithms to be used. For trimmed Wasserstein transport, \cite{nietert22a} derive a dual formulation that can be implemented through modifications of standard dual OT solvers. Efficient Sinkhorn-based algorithms, together with approximation and complexity guarantees, are developed by \cite{Le2021} for mass-preserving KL-penalized ROT. \cite{Chapel2020} reformulate partial Wasserstein transport as ordinary balanced OT by introducing auxiliary nodes. \cite{caprio2025optimal} shows that a restricted lower-probability Kantorovich formulation for $\epsilon$-contamination sets is equivalent to ordinary OT. The computation of our LV-constrained OT surrogate problems draws on the auxiliary node reduction of \cite{Chapel2020} and the lower probability perspective of \cite{caprio2025optimal}. Specifically, we represent the uncertain residual mass through auxiliary nodes and construct an augmented cost matrix, allowing the resulting problems to be solved using standard OT solvers. 

\begin{figure}[htbp!]
    \centering
    \includegraphics[width=\textwidth]{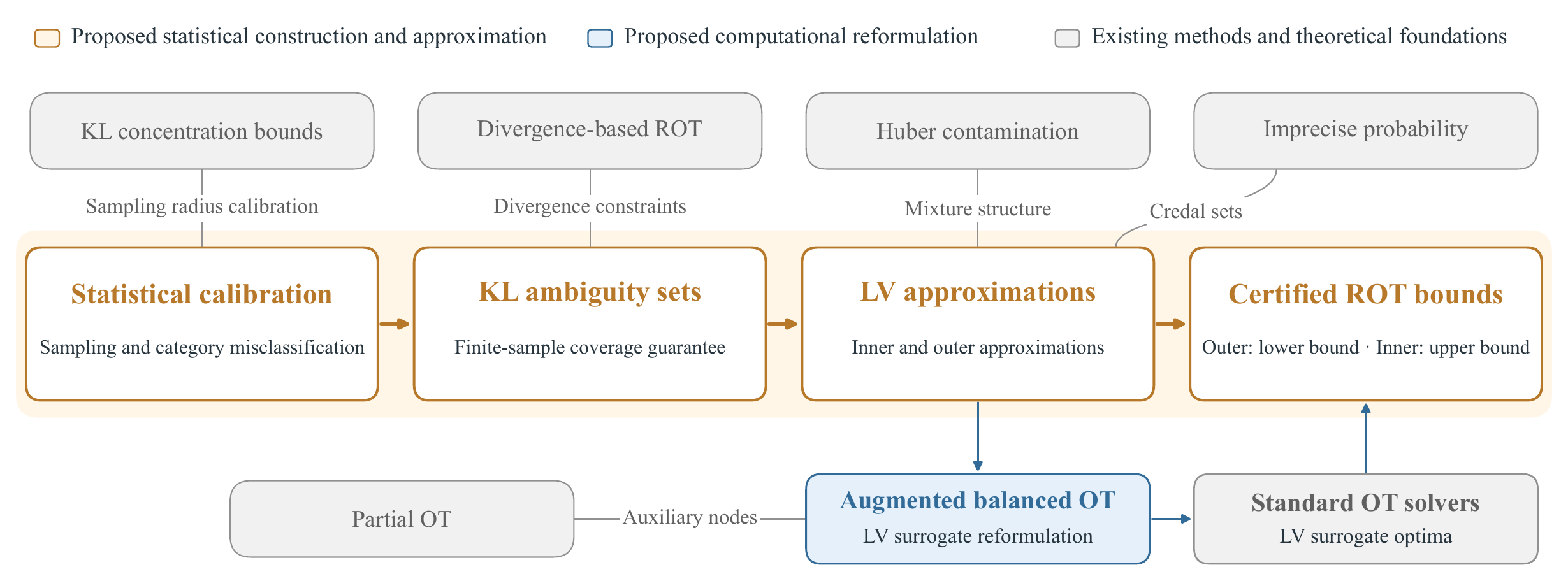}
    \caption{Overview of the proposed certification framework and its connections to related work. Statistically calibrated KL ambiguity sets are approximated by inner and outer LV enclosures, yielding certified upper and lower OT bounds, respectively. The LV surrogate problems are reduced to augmented balanced OT problems and solved using standard OT solvers. The surrounding labels highlight connections to existing research directions. Finite-sample coverage holds under the stated sampling and misclassification assumptions.}
    \label{fig:framework_overview}
\end{figure}

Overall, our framework leverages a simple representation of marginal uncertainty to facilitate efficient computation while providing certified bounds on the prescribed KL constrained OT objective. Figure~\ref{fig:framework_overview} summarizes our framework and its connections to related topic.

\section{Background on Optimal Transport and Its Robust Variants}
\label{Background}

This section reviews OT, ROT, penalized optimal transport, and optimal transport for $\epsilon$-contaminated credal sets (CROT).

The optimal transport problem originates from \cite{monge1781memoire}, who asked how to move mass from one distribution to another at minimum cost. Let $(\Omega_X,\mathcal F_X)$ and $(\Omega_Y,\mathcal F_Y)$ be the source and target measurable spaces, respectively, and let $\Delta_{\Omega_X}$ and $\Delta_{\Omega_Y}$ denote the corresponding sets of probability measures. Given $P\in\Delta_{\Omega_X}$, $Q\in\Delta_{\Omega_Y}$, and a measurable ground-cost function $c:\Omega_X\times\Omega_Y\to[0,\infty)$, the Monge problem seeks a measurable map $T:\Omega_X\to\Omega_Y$ that transports $P$ onto $Q$ while minimizing the total cost:
\begin{equation}
\label{eq:monge}
    \inf_{T_{\#} P= Q}
    \int_{\Omega_X}
    c\bigl(x,T(x)\bigr)\,\mathrm d P(x),
\end{equation}
where $T_{\#}P$ denotes the pushforward of $P$ under $T$. Here, $P$ specifies how probability mass is distributed over the source space, while $T$ maps each source location $x$ to a single destination $T(x)$. The constraint $T_{\#}P=Q$ ensures that the transported
probability mass follows the target distribution $Q$. This requirement makes \eqref{eq:monge} restrictive: a feasible map need not exist.

\cite{kantorovich1942} relaxed the problem by replacing the transport map with a joint distribution, allowing mass associated with a source region to be distributed among multiple target regions \citep{10.1561/2200000073}:
\begin{equation}
\label{eq:OT}
    \operatorname{OT}_{c}(P, Q)
    \coloneqq
    \inf_{\alpha\in\Gamma(P, Q)}
    \int_{\Omega_X\times\Omega_Y}
    c(x,y)\,\mathrm d\alpha(x,y),
\end{equation}
where $\Gamma(P,Q)$ denotes the set of joint distributions with marginals $P$ and $Q$, and $c(x,y)$ denotes the cost of transporting mass from $x$ to $y$, as in the Monge formulation. A transport plan $\alpha\in\Gamma(P,Q)$ specifies the amount of probability mass transported from a source region $A\in\mathcal F_X$ to a target region $B\in\mathcal F_Y$ through $\alpha(A\times B)$. Unlike \eqref{eq:monge}, the feasible set $\Gamma(P, Q)$ is always nonempty as it contains $P\otimes Q$, and the minimum is attained in the finite support setting considered below. The Kantorovich formulation \eqref{eq:OT} therefore serves as the basis for all formulations considered in this paper.

In the finite support setting, the general formulation above admits a vector-matrix representation of probability measures and transport plans. Following the categorical setting introduced in Section~\ref{intro}, we consider distributions defined on fixed finite state spaces, where each state represents a known category, such as a class label in a classification problem. In particular, let

\[
    \mathcal X=\{x_1,\ldots,x_n\},
    \qquad
    \mathcal Y=\{y_1,\ldots,y_m\},
\]

and define

\[
    \Delta_n
    \coloneqq
    \left\{
        p\in\mathbb R_+^n:
        \mathbf 1_n^\top p=1
    \right\},
    \qquad
    \Delta_m
    \coloneqq
    \left\{
        q\in\mathbb R_+^m:
        \mathbf 1_m^\top q=1
    \right\}.
\]

For $p\in\Delta_n$, $q\in\Delta_m$, and $C\in\mathbb R_+^{n\times m}$ with $C_{ij}=c(x_i,y_j)$, we write
\[
    \Gamma(p,q)
    \coloneqq
    \left\{
        \pi\in\mathbb R_+^{n\times m}:
        \pi\mathbf 1_m=p,\;
        \pi^\top\mathbf 1_n=q
    \right\},
\]
and
\begin{equation}
\label{eq:finite_OT}
    \operatorname{OT}_{C}(p,q)
    \coloneqq
    \min_{\pi\in\Gamma(p,q)}
    \langle C,\pi\rangle,
    \qquad
    \langle C,\pi\rangle
    \coloneqq
    \sum_{i=1}^n\sum_{j=1}^m C_{ij}\pi_{ij}.
\end{equation}

Thus, $\operatorname{OT}_c$ denotes the general measure theoretic formulation with ground cost function $c$, whereas $\operatorname{OT}_C$ denotes its finite dimensional counterpart with cost matrix $C$.

\begin{remark}[Fixed ambient state space]
Since finite samples may not contain observations from every category, we retain the full state spaces $\mathcal X$ and $\mathcal Y$, including categories with zero empirical frequency, when constructing the KL ambiguity sets and their LV approximations. A zero empirical frequency does not generally force the corresponding probability to be zero throughout the KL ball. Zero coordinates are handled explicitly by the numerical procedure in Appendix~\ref{radius-est}.
\end{remark}

In large-scale settings, computing optimal transport via linear programming can be computationally expensive. Entropic regularization is therefore commonly used to obtain a computationally efficient approximation \citep{Cuturi2013}. Given a fixed nonzero finite reference measure $\nu$ on
$\Omega_X\times\Omega_Y$, define
\[
    H_\nu(\alpha)
    \coloneqq
    -\int_{\Omega_X\times\Omega_Y}
    p_\alpha(x,y)\log p_\alpha(x,y)\,\mathrm d\nu(x,y),
    \qquad
    p_\alpha=\frac{\mathrm d\alpha}{\mathrm d\nu},
\]
whenever $\alpha\ll\nu$, with the convention $0\log0=0$. Assuming that a finite minimum is attained, an entropically regularized transport plan is defined by
\[
    \alpha_\tau^\star
    \in
    \arg\min_{\alpha\in\Gamma(P,Q)}
    \left\{
        \int c(x,y)\,\mathrm d\alpha(x,y)
        -\tau H_\nu(\alpha)
    \right\},
    \qquad
    \tau>0.
\]
The objective is understood as $+\infty$ when $\alpha\not\ll\nu$. Following the convention used in this paper, the transport-cost component is denoted by
\begin{equation*}
    \operatorname{OT}_{c,\tau}(P,Q)
    \coloneqq
    \int_{\Omega_X\times\Omega_Y}
    c(x,y)\,\mathrm d\alpha_\tau^\star(x,y).
\end{equation*}

To account for uncertainty in empirical distributions, ROT allows the marginals to vary within ambiguity sets centered at the observed empirical measures \citep{mohajerin2018,mukherjee2021outlier}. Its optimal transport cost is defined as
\begin{equation*}
\mathrm{ROT}_{c}^{\epsilon_P,\epsilon_Q}({P}, {Q}) \coloneqq  
\inf_{\substack{
\alpha \in \Gamma(P', Q') \\
P' \in \mathcal{B}^{\epsilon_P}({P}), Q' \in \mathcal{B}^{\epsilon_Q}({Q})
}}\int_{\Omega_X\times\Omega_Y} c(x, y)  \text{d}\alpha(x, y),
\end{equation*}
where $\mathcal{B}^{\epsilon_P}({P})$ and $\mathcal{B}^{\epsilon_Q}({Q})$ denote ambiguity sets centered at ${P}$ and ${Q}$, respectively, with radii $\epsilon_P$ and $\epsilon_Q$ under a given divergence. 

We next provide two examples of ambiguity sets: the LV ball and the KL ball. Given a nominal distribution $P_0$ and a distribution $P$ on $(\Omega_X,\mathcal{F}_X)$, the LV distortion \citep{montes2020unifying} and the KL divergence are defined, respectively, as
\begin{align*}
D_{\mathrm{LV}}(P,P_0)
&:=
\sup_{\substack{A\in\mathcal{F}_X\\P_0(A)>0}}
\frac{P_0(A)-P(A)}{P_0(A)},\\
D_{\mathrm{KL}}(P_0\Vert P)
&:=
\begin{cases}
\displaystyle
\int_{\Omega_X}
\log\left(\frac{\mathrm{d}P_0}{\mathrm{d}P}\right)
\,\mathrm{d}P_0,
& P_0\ll P,\\
+\infty, & \text{otherwise}.
\end{cases}
\end{align*}
It is worth noting that both divergences are asymmetric; accordingly, the argument orientations specified above are intentional and will be maintained consistently throughout.

The corresponding LV and KL ambiguity sets are given by
\[
\mathcal{B}_{\mathrm{LV}}^{\epsilon}(P_0)
:=
\left\{
P \in \Delta_{\Omega_X}
:
D_{\mathrm{LV}}(P,P_0) \leq \epsilon
\right\},
\,\,
\mathcal{B}_{\mathrm{KL}}^{\rho}(P_0)
:=
\left\{
P \in \Delta_{\Omega_X}
:
D_{\mathrm{KL}}(P_0 \Vert P) \leq \rho
\right\}.
\]

In the discrete setting, the LV ambiguity sets admit equivalent coordinate-wise and mixture representations. Specifically, for nominal probability vectors
$\hat p\in\Delta_n$ and $\epsilon\in[0,1]$, we have
\begin{align}
\mathcal{B}_{\mathrm{LV}}^{\epsilon}(\hat p)
&=\left\{p\in\Delta_n:p\geq(1-\epsilon)\hat p\right\}=\left\{(1-\epsilon) \hat p+\epsilon r: r \in \Delta_n\right\}.
\nonumber
\end{align}
Each distribution in the LV set consists of a fixed component $(1-\epsilon)\hat p$ and a remaining mass $\epsilon$ that can be allocated freely across categories. Geometrically, the set is the simplex $\Delta_n$ scaled by $\epsilon$ and shifted by $(1-\epsilon)\hat p$.

A natural alternative is to replace the hard marginal constraints with reverse KL penalties. Specifically, let
\[
\alpha_\tau^\star
\in
\arg\min_{\alpha\in\mathcal P(\Omega_X\times\Omega_Y)}
\left\{
\int c(x,y)\,\mathrm d\alpha(x,y)
+
\tau D_{\mathrm{KL}}(P\Vert\alpha_1)
+
\tau D_{\mathrm{KL}}(Q\Vert\alpha_2)
\right\},
\]
where $\alpha_1$ and $\alpha_2$ are the first and second marginals of $\alpha$, respectively, and $\tau>0$ is the penalty parameter. We restrict $\alpha$ to be a probability measure, so this formulation preserves total mass and differs from standard UOT over nonnegative finite measures \citep{SEJOURNE2023407}. We denote the corresponding transport cost component by
\begin{equation*}
\label{eq:penalizedOT}
\operatorname{POT}_{c,\tau}(P, Q)
\coloneqq
\int_{\Omega_X\times\Omega_Y}
c(x,y)\,\mathrm d\alpha_\tau^\star(x,y).
\end{equation*}

In the framework of imprecise probability \citep{walley,augustin2014introduction,TroffaesDeCooman2014,LORENZINI2025109429}, uncertainty around the two marginals can instead be represented by $\epsilon-$contaminated credal sets \citep{caprio2025optimal}. For
$(\epsilon_P,\epsilon_Q)\in[0,1]^2$, define
\[
\mathcal P_{\epsilon_P}(P)
\coloneqq
\left\{
(1-\epsilon_P) P+\epsilon_P R:
R\in\Delta_{\Omega_X}
\right\},\,\,
\mathcal Q_{\epsilon_Q}(Q)
\coloneqq
\left\{
(1-\epsilon_Q) Q+\epsilon_Q S:
S\in\Delta_{\Omega_Y}
\right\}.
\]
The corresponding credal robust optimal transport value is
\begin{equation}
\label{eq:CROT}
\mathrm{CROT}_{c}^{\epsilon_P,\epsilon_Q}({P}, {Q}) \coloneqq  
\inf_{\substack{
\alpha \in \Gamma(P', Q') \\
P' \in \mathcal{P}_{\epsilon_{P}}(P), Q' \in \mathcal{Q}_{\epsilon_{Q}}(Q)
}}\int_{\Omega_X\times\Omega_Y} c(x, y)  \text{d}\alpha(x, y).
\end{equation}

When the underlying state space is finite, \citet{montes2020unifying} showed that an $\epsilon$-contamination set coincides with the corresponding LV ambiguity ball. Applied separately to the source and target spaces, this gives
\[
\mathcal P_{\epsilon_P}(P)
=
\mathcal B_{\mathrm{LV}}^{\epsilon_P}(P),
\qquad
\mathcal Q_{\epsilon_Q}(Q)
=
\mathcal B_{\mathrm{LV}}^{\epsilon_Q}(Q).
\]
The same equivalence remains valid for possibly uncountable state spaces under the assumptions stated in \citet[Proposition~2.3]{chen2026bulk}. Consequently,
\eqref{eq:CROT} can equivalently be written as
\begin{equation*}
\mathrm{CROT}_{c}^{\epsilon_P,\epsilon_Q}({P}, {Q}) \coloneqq  
\inf_{\substack{
\alpha \in \Gamma(P', Q') \\
P' \in \mathcal{B}_{\mathrm{LV}}^{\epsilon_{P}}({P}), Q' \in \mathcal{B}_{\mathrm{LV}}^{\epsilon_{Q}}({Q})
}}\int_{\Omega_X\times\Omega_Y} c(x, y)  \text{d}\alpha(x, y).
\end{equation*}

\section{Construction and Approximation of KL Divergence Ball}
\label{sec-3}
To account for uncertainty arising from finite-sample variability and category misclassification in empirical marginals, we adopt KL divergence balls as our ambiguity sets. Their connection to multinomial likelihood and well-established statistical tools allows their radii to be calibrated with probabilistic coverage guarantees \citep{9097208}.

In Section~\ref{subsec:construction}, we construct KL balls that contain the underlying population marginals with a prescribed probability. We then develop inner and outer LV approximations of these KL balls in Section~\ref{subsec:approximation}, including sharp constructions for finite categorical distributions, to obtain certified bounds on the KL-constrained ROT value using standard OT solvers.

\subsection{Construction of KL Ball}
\label{subsec:construction}

Let $p^\star \in \Delta_K$ denote an unknown clean population marginal on a known finite state space of size $K \geq 2$. Clean categorical observations are sampled independently from $p^\star$ and corrupted independently: each observation retains its original category with probability $1-\eta$ and is otherwise uniformly assigned to one of the other $K-1$ categories. The resulting observation marginal is
\begin{equation*}
\label{eq:noise_channel}
    s_i^\star
    =
    (1-\eta)p_i^\star
    + \frac{\eta}{K-1}(1-p_i^\star),
    \qquad i=1,\ldots,K,
\end{equation*}
where $\eta\in[0,1]$ is the category misclassification probability. For a fixed sample size $N\geq1$, let
\[
    \boldsymbol n=(n_1,\ldots,n_K)
    \sim \operatorname{Multinomial}(N,s^\star),
    \qquad
    \hat p_i=\frac{n_i}{N}.
\]

Although $\hat p$ estimates the corrupted marginal $s^\star$, our uncertainty set is intended to cover the clean marginal $p^\star$. We therefore account separately for sampling uncertainty around $s^\star$ and for the distortion from $s^\star$ to $p^\star$.

For a prescribed total failure probability $\delta\in(0,1)$, choose a sampling failure probability $\delta_s\in(0,\delta]$. Let $d=K-1$ and let $t_s=t_s(K,\delta_s)$ be the unique solution in $(d,\infty)$ of the equation below. Define the sampling KL radius $\epsilon_s$ by
\begin{equation}
\label{eq:kl_sampling_radius}
    t_s-d-d\log(t_s/d)=\log(1/\delta_{s}),
    \qquad
    t_s>d,
    \qquad
    \epsilon_s=\frac{t_s}{N}.
\end{equation}
The subscript $s$ denotes sampling. The quantity $t_s$ is a deterministic threshold for $N D_{\mathrm{KL}}(\hat p\|s^\star)$, determined by the number of categories $K$ (through $d=K-1$) and the sampling failure probability $\delta_s$. By \citet[Theorem~I.2]{9097208}, this choice gives
\[
    \mathbb P\left\{
        D_{\mathrm{KL}}(\hat p\|s^\star)\leq\epsilon_s
    \right\}
    \geq1-\delta_{s}.
\]

Since a small misclassification probability may lead to a large KL discrepancy when the underlying probability of a category is close to zero, we assume a known positive lower bound to control this effect:
\[
    p_i^\star \geq \ell \quad \text{for all } i,
    \qquad 0<\ell<1/K.
\]
The role and practical choice of $\ell$ are discussed in the remark following Proposition~\ref{prop:kl_noise_radius}. We further suppose that the unknown misclassification probability satisfies
\[
    \eta\leq\bar\eta,
    \qquad
    \bar\eta\in[0,1],
\]
where $\bar\eta$ is a prescribed upper bound on the corruption level.

For the noise contribution, define
\begin{equation*}
\label{eq:noise_ratio_bounds}
    r_+
    =
    1-\bar\eta
    +\frac{\bar\eta}{K-1}
        \left(\frac{1}{\ell}-1\right),
\end{equation*}
and the corresponding additive noise allowance
\begin{equation*}
\label{eq:noise_constants}
    \epsilon_\eta=\log r_+.
\end{equation*}

The sampling radius $\epsilon_s$ controls the KL deviation of $\hat p$ from $s^\star$, while $\epsilon_\eta$ is the additional KL allowance for label corruption. The parameters $\eta$ and $\bar\eta$ are probabilities in $[0,1]$. The quantities $\epsilon_s$ and $\epsilon_\eta$ are nonnegative allowances on the KL scale and need not lie in $[0,1]$. The resulting KL radius $\rho$ is also distinct from the LV contamination radii $\epsilon\in[0,1]$ used below to approximate the KL ball. Combining the two KL allowances gives the following clean population coverage guarantee.

\begin{proposition}[Additive sampling and noise allowance]
\label{prop:kl_noise_radius}
Under the preceding assumptions, let
\begin{equation}
\label{eq:kl_noise_radius}
    \epsilon_{\mathrm{joint}}
    =
    \epsilon_s+\epsilon_\eta.
\end{equation}
Then, for every fixed $N\geq1$ and every
$\eta\leq\bar\eta$,
\begin{equation*}
\label{eq:kl_noise_coverage}
    \mathbb P
    \left\{
        D_{\mathrm{KL}}(\hat p\|p^\star)
        \leq\epsilon_{\mathrm{joint}}
    \right\}
    \geq
    1-\delta.
\end{equation*}
Moreover, the same guarantee holds for
\begin{equation}
\label{eq:kl_noise_radius_tightened}
    \rho
    =
    \min\left\{
        \epsilon_{\mathrm{joint}},
        \log(1/\ell)
    \right\}.
\end{equation}
\end{proposition}

\begin{proof}
    See Appendix~\ref{prf:kl_noise_radius}.
\end{proof}

To construct the KL ball using Proposition~\ref{prop:kl_noise_radius}, we need to specify $\ell$ and $\bar\eta$. The following remark discusses how these parameters can be chosen in applications.

\begin{remark}[Choice of $\ell$ and $\bar\eta$]
The lower bound $\ell$ is a modeling assumption that must be justified by external information or domain knowledge to ensure that $0<\ell\leq\min_i p_i^\star$. Besides, the positivity of \(\ell\) is important for the chosen KL direction: if a category has zero clean probability but a positive observed count, then \(D_{\mathrm{KL}}(\hat p\|p^\star)=+\infty\), so no finite-radius KL ball can contain \(p^\star\).

The parameter $\bar\eta$ specifies the maximum label misassignment probability allowed in the model. If the noise rate $\eta$ is known or directly set in an experiment, one may simply set $\bar\eta=\eta$; in particular, $\bar\eta=0$ recovers the noise-free sampling case.

Alternatively, if we prefer not to specify an upper bound on $\eta$ in advance, we can use independent paired calibration data when available. Each pair contains a clean label and its corrupted version under the same noise model. From these data, we can construct a one-sided Clopper--Pearson upper bound $\bar\eta$ satisfying $\mathbb P\{\eta\leq\bar\eta\}\geq1-\delta_\eta$. With this calibrated upper bound, we can set $\delta$ in the coverage statement of Proposition~\ref{prop:kl_noise_radius} as $\delta_s+\delta_\eta$. The sampling coverage holds with probability at least $1-\delta_s$, while the noise-ratio bound requires $\eta\leq\bar\eta$, which holds with probability at least $1-\delta_\eta$. The KL bound follows when both events hold, so a union bound gives coverage of at least $1-\delta_s-\delta_\eta$. We therefore can choose $\delta_s+\delta_\eta\leq\delta$ to retain coverage of at least $1-\delta$.
\end{remark}

Using the radius, we define the KL credal set
\begin{equation*}
\label{eq:kl_credal_set}
    \mathcal B^{\rho}_{{\mathrm{KL}}}(\hat p)
    \coloneqq
    \left\{
        p\in\Delta_K:
        D_{\mathrm{KL}}(\hat p\|p)
    \leq\rho
    \right\}.
\end{equation*}
The lower bound $\ell$ is used only in calibrating $\rho$ and is not imposed on candidate marginals. Thus, the form of the KL ambiguity set is unchanged; noise affects only its calibrated radius. The resulting set is approximated by the LV neighborhoods developed below.

\subsection{Inner and Outer Approximations}
\label{subsec:approximation}
As discussed in the introduction, directly computing the KL-constrained ROT value can be computationally expensive, while penalized approaches do not directly control the marginal uncertainty budgets specified in the original formulation. We therefore aim to obtain computable certificates for the KL-constrained ROT value.

To obtain computable certificates for KL-constrained OT, we use LV sets to approximate the KL ambiguity set from inside and outside. We give two inner approximations: a universal one and a sharp one with the same center as the KL ball. We also give two outer approximations: a sharp one that keeps the center fixed and an optimal one that allows the center to change. The resulting set inclusions induce certified lower and upper bounds on the original KL-constrained OT value, while the corresponding problems admit simpler OT-based formulations. 

\subsubsection{Inner approximation of the KL Divergence Ball}
We show that every KL ball admits an inner approximation in the form of an LV ball. More specifically, if an LV ball centered at \(P_0\) serves as an inner approximation of a KL ball, then the radius of the KL ball can be characterized in terms of the LV ball constraint. This relationship is established in Theorem~\ref{thm:inner-ball}.

\begin{theorem}[Forward LV Ball Inner Approximation of the KL ball]
\label{thm:inner-ball}
Let $(\Omega,\mathcal F)$ be an arbitrary measurable space, and let $P_0$ be any probability measure on $(\Omega,\mathcal F)$. For any $\epsilon\in [0,1)$ and any probability measure $P$ on $(\Omega,\mathcal F)$, 
\[
D_{\mathrm{LV}}(P,P_0) \le \epsilon 
\quad\implies\quad 
D_{\mathrm{KL}}(P_0\|P) \le \rho,
\]
with $\rho=-\log(1-\epsilon)$, i.e.,
\[
\mathcal{B}^{\epsilon}_{\mathrm{LV}}(P_0) 
\subseteq 
\mathcal{B}^{\rho}_{\mathrm{KL}}(P_0).
\]
\end{theorem}

\begin{proof}
    See Appendix~\ref{prf:thm-1}.
\end{proof}

Theorem \ref{thm:inner-ball} tells us that for a KL ball $\mathcal{B}^{\rho}_{\mathrm{KL}}(P_0)$ of radius $\rho$, there exists an inner-approximating LV ball $\mathcal{B}^{\epsilon}_{\mathrm{LV}}(P_0)$ of radius $\epsilon=1-\exp{(-\rho)}$.

The radius provided by Theorem~\ref{thm:inner-ball} is valid for arbitrary probability measures. For strictly positive probability vectors on a finite state space, a sharper inner approximation can be obtained by exploiting the geometry of the probability simplex.

\begin{proposition}[Sharp inner radius on a finite simplex]
\label{prop:tight_inner_radius}
Let
\[
\Delta_K = \left\{q \in \mathbb{R}_+^K : \sum_{i=1}^K q_i = 1\right\},
\]
denote the $(K-1)$-dimensional simplex, where $K \geq 2$, and let $a \in \Delta_K$. Write $m = \min_i a_i$. We use the convention $0\log(0/q_i)=0$, including when $q_i=0$. For any $\epsilon \in [0,1)$, the forward LV ball
\[
B_{\mathrm{LV}}^\epsilon(a)
= \left\{q \in \Delta_K :
q_i \geq (1-\epsilon)a_i \text{ for every } i\right\}
\]
satisfies
\[
\max_{q \in B_{\mathrm{LV}}^\epsilon(a)}
D_{\mathrm{KL}}(a \| q) = H_m(\epsilon),
\]
where
\[
H_m(\epsilon) =
\begin{cases}
-(1-m)\log(1-\epsilon)
-m\log\left(1-\epsilon+\dfrac{\epsilon}{m}\right),
& m>0,\\[2mm]
-\log(1-\epsilon),
& m=0.
\end{cases}
\]
Consequently, for a prescribed KL radius $\rho \geq 0$, the largest radius of a same-center LV ball contained in
\[
B_{\mathrm{KL}}^{\rho}
= \left\{q \in \Delta_K :
D_{\mathrm{KL}}(a \| q) \leq \rho\right\}
\]
is denoted by $\epsilon_{\mathrm{in}}^\star$, where the subscript $\mathrm{in}$ refers to the inner approximation. Then $\epsilon_{\mathrm{in}}^\star \in [0,1)$ is the unique solution of
\[
H_m\bigl(\epsilon_{\mathrm{in}}^\star\bigr)
= \rho.
\]

Equivalently, for every $\epsilon \in [0,1)$,
\[
B_{\mathrm{LV}}^\epsilon(a)
\subseteq B_{\mathrm{KL}}^{\rho}
\quad\Longleftrightarrow\quad
\epsilon \leq \epsilon_{\mathrm{in}}^\star.
\]
In particular, if $m=0$, then
\[
\epsilon_{\mathrm{in}}^\star
= 1-\exp\bigl(-\rho\bigr).
\]
This case also includes $a_i=1$ for some $i$, since $K\geq2$ then implies $m=0$.
\end{proposition}

\begin{proof}
See Appendix~\ref{prf:tight_inner_radius}.
\end{proof}

A numerical procedure for computing $\epsilon_{\mathrm{in}}^\star$ is provided in Appendix~\ref{radius-est}.

\subsubsection{Necessary and sufficient conditions for an outer approximation}

We now investigate the existence of an outer approximation and derive necessary and sufficient conditions under which such an approximation exists. 

Specifically, given a KL ball of radius \(\rho\), we ask whether there exists a nondecreasing $[0,1)$ valued function \(f(\rho)\) such that this KL ball is contained in an LV ball of radius \(f(\rho)\). Equivalently, we seek conditions under which the KL divergence inequality implies the corresponding LV ball constraint. To formalize this notion, we begin with the following definition.

\begin{definition}[Fixed center KL-to-LV outer approximation property]
\label{def:outer-approx-property}
We say that a distribution $P_0$ of interest admits a \emph{fixed-center KL-to-LV outer approximation over all probability measures} if there exists a nondecreasing function
\[
    f:[0,\infty)\to[0,1),
    \qquad
    f(0)=0,
    \qquad
    \lim_{x\downarrow0}f(x)=0,
\]
such that, for all $\rho\geq0$,
\[
    \mathcal{B}_{\mathrm{KL}}^{\rho}(P_0)
    \subseteq
    \mathcal{B}_{\mathrm{LV}}^{f(\rho)}(P_0).
\]
Equivalently,
\[
    D_{\mathrm{KL}}(P_0\|P)\leq\rho
    \implies
    D_{\mathrm{LV}}(P,P_0)\leq f(\rho)
\]
for all probability measures $P$ on $(\Omega,\mathcal{F})$. In this definition, the center of the outer LV ball is required to remain $P_0$ for every $\rho$.
\end{definition}

This fixed-center property is often difficult to verify directly. We therefore derive a necessary and sufficient condition for its existence for a given distribution $P_0$, as stated in Theorem~\ref{thm:outer-approx-iff-finite-support}.

\begin{theorem}[Necessary and sufficient condition for a fixed-center
outer approximation]
\label{thm:outer-approx-iff-finite-support}
Let $(\Omega,\mathcal{F})$ be a measurable space, and let $P_0$ be a probability measure on $(\Omega,\mathcal{F})$. Recall that $A\in\mathcal{F}$ is a \emph{$P_0$-atom} if $P_0(A)>0$ and $P_0(B)\in\{0,P_0(A)\}$ for every measurable $B\subseteq A$. Then the following are equivalent:
\begin{enumerate}[label=(\roman*)]
    \item
    $P_0$ admits a fixed-center KL-to-LV outer approximation
    over all probability measures in the sense of
    Definition~\ref{def:outer-approx-property}.

    \item
    There exists $m>0$ such that
    \[
        P_0(A)>0
        \implies
        P_0(A)\geq m
        \qquad\text{for all }A\in\mathcal{F}.
    \]
    Equivalently, $P_0$ is supported, modulo a $P_0$-null set, on finitely many $P_0$-atoms, each having mass bounded below by $m$: there exist pairwise disjoint $P_0$-atoms $A_1,\ldots,A_k\in\mathcal{F}$ with
    \[
        P_0\Bigl(\bigcup_{i=1}^{k}A_i\Bigr)=1
        \qquad\text{and}\qquad
        \min_{1\leq i\leq k}P_0(A_i)\geq m>0.
    \]
\end{enumerate}
\end{theorem}

\begin{proof}
See Appendix~\ref{prf:thm-2}.
\end{proof}

Theorem~\ref{thm:outer-approx-iff-finite-support} establishes that, for the finite categorical marginals considered here, fixed center LV outer approximations can be constructed with radii tending to zero as the KL radius vanishes. This guarantee does not generally extend to non atomic or infinitely supported reference distributions.

We now restrict attention to the finite simplex $\Delta_K$ on $\Omega=\{\omega_1,\ldots,\omega_K\}$, with $\mathcal F=2^\Omega$, $K\geq2$, and $p_{0,i}=P_0(\{\omega_i\})>0$ for every $i$. Let $m=\min_i p_{0,i}$. As shown in Appendix~\ref{sharp_approx}, the sharp fixed-center outer approximation is given by
\[
    \mathcal B_{\mathrm{KL}}^{\rho}(P_0)
    \subseteq
    \mathcal B_{\mathrm{LV}}^{\epsilon^\star(\rho,m)}(P_0).
\]

The radius $\epsilon^\star(\rho,m)$ is the unique solution $\epsilon\in[0,1)$ of
\begin{equation}
\label{eq:fixed-center-radius}
    -m\log(1-\epsilon)
    -(1-m)\log\left(1+\frac{m\epsilon}{1-m}\right)
    =\rho.
\end{equation}

Notably, $\epsilon^\star(\rho,m)$ is nondecreasing in $\rho$ and satisfies $\epsilon^\star(0,m)=0$. Moreover, for fixed $m$,
\[
    \epsilon^\star(\rho,m)
    =
    \sqrt{\frac{2(1-m)}{m}}\,\sqrt{\rho}
    +o(\sqrt{\rho})
    \qquad\text{as }\rho\downarrow0.
\]
A procedure for estimating this radius is provided in Appendix~\ref{radius-est}.

Furthermore, any enclosing LV ball must impose coordinate lower bounds no larger than the KL ball's coordinatewise minima $\ell_i$. Using all these minima gives the smallest LV enclosure; normalizing them gives the center of the LV ball, and \(1-\sum_i\ell_i\) is the free residual mass, which is also the radius of the LV ball. The normalization of singleton lower probabilities is the general optimal
LV outer approximation construction of
\citet[Proposition~8]{montes2018outer}. The following proposition
specializes this construction to reverse KL balls by evaluating their
coordinatewise minima and treating zero nominal probabilities explicitly.

\begin{proposition}[Optimal recentered outer approximation]
\label{prop:recenter-existence-optimality}
Let $\Omega=\{\omega_1,\ldots,\omega_K\}$, $\mathcal F=2^\Omega$,
and $K\geq2$, with $p_{0,i}=P_0(\{\omega_i\})\geq0$ for every $i$.
For finite $\rho\geq0$, define
\begin{equation*}
\label{eq:recenter_coordinate_lower}
    \ell_i
    \coloneqq
    \min_{P\in\mathcal B_{\mathrm{KL}}^{\rho}(P_0)}
    P(\{\omega_i\}).
\end{equation*}
Each minimum exists, and
\begin{equation}
\label{eq:recenter_binary_kl}
\ell_i=
\begin{cases}
0, & p_{0,i}=0,\\[2pt]
\text{the unique }x\in(0,p_{0,i}]
\text{ solving }
d_{\mathrm{Ber}}(p_{0,i}\|x)=\rho,
& 0<p_{0,i}<1,\\[2pt]
e^{-\rho}, & p_{0,i}=1,
\end{cases}
\end{equation}
where
\[
d_{\mathrm{Ber}}(a\|x)
=
a\log\frac{a}{x}
+(1-a)\log\frac{1-a}{1-x}.
\]
Set
\begin{equation}
\label{eq:recenter_parameters}
    s=\sum_{i=1}^{K}\ell_i,
    \qquad
    \epsilon^{\mathrm{rec}}=1-s,
    \qquad
    P^{\mathrm{rec}}_0(\{\omega_i\})=\frac{\ell_i}{s}.
\end{equation}
Then $s\in(0,1]$, and
\begin{equation*}
\label{eq:recenter_outer_inclusion}
    \mathcal B_{\mathrm{KL}}^{\rho}(P_0)
    \subseteq
    \mathcal B_{\mathrm{LV}}^{\epsilon^{\mathrm{rec}}}
        (P^{\mathrm{rec}}_0)
    =
    \left\{
        P\in\Delta_K:
        p_i\geq\ell_i
        \text{ for every }i
    \right\},
\end{equation*}
where $p_i=P(\{\omega_i\})$.
When $m=\min_i p_{0,i}>0$, the additional inclusion
\[
    \mathcal B_{\mathrm{LV}}^{\epsilon^{\mathrm{rec}}}
        (P^{\mathrm{rec}}_0)
    \subseteq
    \mathcal B_{\mathrm{LV}}^{\epsilon^\star(\rho,m)}
        (P_0)
\]
also holds.

Among all LV balls with centers in $\Delta_K$ enclosing
$\mathcal B_{\mathrm{KL}}^{\rho}(P_0)$,
the recentered ball is smallest by set inclusion and has
the minimum radius.
Moreover, $\epsilon^{\mathrm{rec}}(\rho)$
is nondecreasing, $\epsilon^{\mathrm{rec}}(0)=0$, and
\[
    \epsilon^{\mathrm{rec}}(\rho)\to0,
    \qquad
    P^{\mathrm{rec}}_0(\rho)\to P_0
    \qquad\text{as }\rho\downarrow0.
\]
\end{proposition}

\begin{proof}
See Appendix~\ref{app:recenter-proof}.
\end{proof}

For uniform $P_0$, symmetry gives $P^{\mathrm{rec}}_0=P_0$, and the recentered construction coincides with the sharp fixed-center approximation. Computationally, recentering requires one scalar inversion per distinct nominal atom mass, followed by normalization. The resulting center and radius can be used directly in the LV-based OT formulation.
Only the auxiliary outer approximation is recentered; the original KL ball remains centered at $P_0$. Thus, $\epsilon^\star(\rho,m)$ provides the fixed-center guarantee in Definition~\ref{def:outer-approx-property}, whereas $(P^{\mathrm{rec}}_0,\epsilon^{\mathrm{rec}})$ provides a potentially tighter enclosure with a variable center. In general, $\epsilon^{\mathrm{rec}}$ cannot replace $\epsilon^\star(\rho,m)$ in the fixed-center inclusion. 

\begin{figure}[t]
    \centering
    \includegraphics[width=\textwidth]{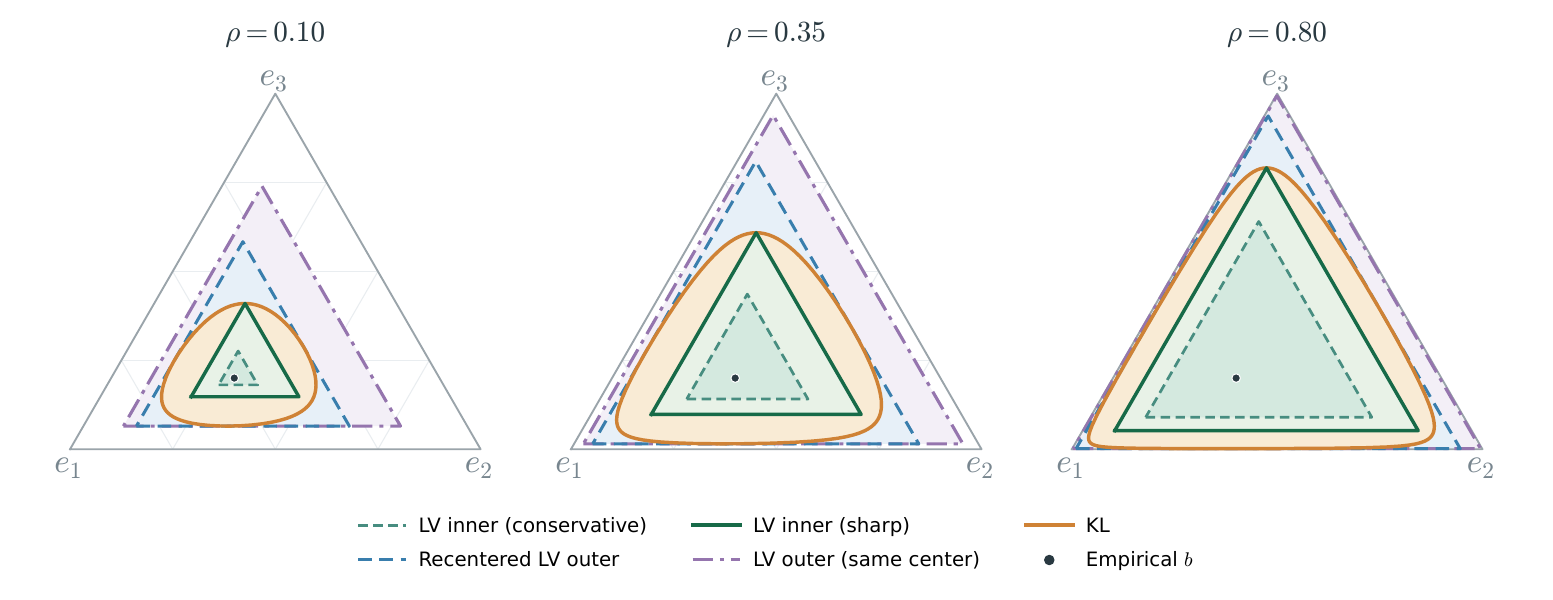}
    \caption{\textbf{KL ambiguity sets and LV approximations on the three-class simplex.} For the fixed empirical distribution $b=(0.50,0.30,0.20)$, the panels correspond to KL radii $\rho=0.10,\,0.35,\,0.80$ from left to right. The orange boundary encloses the KL ball. The solid green and dashed teal boundaries denote the sharp and universal (conservative) LV inner approximations, respectively. The dashed blue and dash-dotted purple boundaries denote the recentered and fixed-center LV outer approximations, respectively. Black dots mark the unchanged empirical distribution $b$. The vertices $e_1,e_2,e_3$ represent unit mass on each of the three classes.}
    \label{fig:kl-lv-simplex}
\end{figure}

We provide a simple three-class example to illustrate the relationship between the KL ambiguity set and its LV approximations. The resulting sets are visualized on the probability simplex in Figure~\ref{fig:kl-lv-simplex}. There, as the KL radius increases from left to right, the KL ball and all four LV approximations expand. For the sharp inner approximation (solid green), the radius is chosen so that the vertex attaining the largest value of $D_{\mathrm{KL}}(b\|q)$ over the LV ball lies on the KL boundary. In this example, this is the upper vertex toward $e_3$; increasing the LV radius further would move this vertex outside the KL ball. The universal inner approximation (dashed teal) follows from a general KL inequality and gives a smaller, more conservative inner set. The recentered outer approximation (dashed blue) is the smallest LV enclosure of the KL ball when the center is allowed to change. The fixed-center outer approximation (dash-dotted purple) is obtained by expanding an LV ball centered at $b$ until it first contains the entire KL ball. 

Table~\ref{tab:lv-radii} summarises the radii and computational requirements of these four constructions. All scalar equations can be solved by safeguarded Newton--bisection. Appendix~\ref{radius-est} provides a common numerical procedure and explains how to select bracket endpoints that preserve the inner and outer set inclusions.

\begin{table}[htbp]
\centering
\small
\caption{Summary of the four LV approximations for a prescribed KL radius $\rho$.}
\label{tab:lv-radii}
\renewcommand{\arraystretch}{1.3}
\begin{tabularx}{\linewidth}{@{}l c l X@{}}
\toprule
Construction & LV center & LV radius & Computation \\
\midrule
Universal inner
& $P_0$
& $1-e^{-\rho}$
& Explicit. \\

Sharp same-center inner
& $P_0$
& $\epsilon_{\mathrm{in}}^\star$
& Solve $H_m(\epsilon)=\rho$; explicit when $m=0$. \\

Sharp fixed-center outer
& $P_0$
& $\epsilon^\star(\rho,m)$
& Solve \eqref{eq:fixed-center-radius}. \\

Optimal recentered outer
& $P_0^{\mathrm{rec}}$
& $\epsilon^{\mathrm{rec}}=1-s$
& Compute $\ell_i$ using \eqref{eq:recenter_binary_kl}, then normalize using \eqref{eq:recenter_parameters}. \\
\bottomrule
\end{tabularx}
\end{table}

\section{Upper and Lower Bounds for Constrained Robust Optimal Transport}
\label{sec-bounds}

In this section, we use the inner and outer LV approximations established in Section~\ref{sec-3} to construct computable lower and upper bounds for KL-constrained ROT. Computational details for these bounds are provided in Appendix~\ref{numerical-implementation}.

\subsection{Bounds Induced by LV Approximations}
\label{subsec:kl-rot-bounds}
Suppose that the KL balls centered at the empirical source and target distributions $\hat P$ and $\hat Q$ admit both inner and outer LV approximations on their respective finite support simplices.

The inner approximation may use either the universal construction of Theorem~\ref{thm:inner-ball} or the sharp same-center construction, while the outer approximation may use either the sharp fixed-center or the optimal recentered construction; these alternatives are summarized in Appendix~\ref{radius-est}. The same set-inclusion argument yields valid bounds for each choice. Below, we use the sharp same-center inner and optimal recentered outer approximations, yielding an upper bound no larger and a lower bound no smaller than those obtained using the respective alternatives.

For KL radii $\rho_P,\rho_Q\geq0$, apply Proposition~\ref{prop:recenter-existence-optimality} separately to $(\hat P,\rho_P)$ and $(\hat Q,\rho_Q)$ when the respective state space has at least two states; for a singleton state space, use the unchanged center and zero radius specified in Appendix~\ref{radius-est}. Denote the resulting recentered outer LV ball centers and radii by
\[
    (\hat P^{\mathrm{rec}},\epsilon_{P}^{\mathrm{out}})
    \qquad\text{and}\qquad
    (\hat Q^{\mathrm{rec}},\epsilon_{Q}^{\mathrm{out}}),
\]
respectively. Let $m_P$ and $m_Q$ denote the smallest nominal masses in $\hat P$ and $\hat Q$, respectively. For a marginal on at least two states with strictly positive nominal masses, its sharp same center inner radius is the unique solution in $[0,1)$ of the corresponding equation

\[
    H_{m_P}(\epsilon_P^{\mathrm{in}})=\rho_P,
    \qquad
    H_{m_Q}(\epsilon_Q^{\mathrm{in}})=\rho_Q.
\]
For a marginal with a zero empirical coordinate, use the sharp inner radius $1-\exp(-\rho)$; for a singleton ambient state space, use zero. These branches are established in Appendix~\ref{radius-est} and are applied separately to each marginal.

These inner and outer LV balls give
\begin{equation}
\label{eq:source-target-sandwich}
\begin{aligned}
    \mathcal B_{\mathrm{LV}}^{\epsilon_P^{\mathrm{in}}}(\hat P)
    &\subseteq
    \mathcal B_{\mathrm{KL}}^{\rho_P}(\hat P)
    \subseteq
    \mathcal B_{\mathrm{LV}}^{\epsilon_P^{\mathrm{out}}}(\hat P^{\mathrm{rec}}),\\
    \mathcal B_{\mathrm{LV}}^{\epsilon_Q^{\mathrm{in}}}(\hat Q)
    &\subseteq
    \mathcal B_{\mathrm{KL}}^{\rho_Q}(\hat Q)
    \subseteq
    \mathcal B_{\mathrm{LV}}^{\epsilon_Q^{\mathrm{out}}}(\hat Q^{\mathrm{rec}}).
\end{aligned}
\end{equation}
Only the outer LV balls are recentered; the KL balls and the inner LV balls remain centered at $\hat P$ and $\hat Q$.

The KL constrained ROT value is defined as
\begin{equation*}
\label{rot_kl}
    \mathcal C_{\mathrm{KL}}^\star
    \coloneqq
    \inf_{\substack{
        P\in\mathcal B_{\mathrm{KL}}^{\rho_P}(\hat P),\;
        Q\in\mathcal B_{\mathrm{KL}}^{\rho_Q}(\hat Q)\\
        \alpha\in\Gamma(P,Q)
    }}
    \int c(x,y)\,\mathrm d\alpha(x,y).
\end{equation*}

For centers $\hat P, \hat Q$ in the respective source and target simplices and LV radii $\epsilon_P,\epsilon_Q\in[0,1]$, denote
\begin{equation*}
\label{eq:crot-definition}
    \operatorname{CROT}_{c}^{\epsilon_P,\epsilon_Q}(\hat P,\hat Q)
    =
    \inf_{\substack{
        P\in\mathcal B_{\mathrm{LV}}^{\epsilon_P}(\hat P),\;
        Q\in\mathcal B_{\mathrm{LV}}^{\epsilon_Q}(\hat Q)\\
        \alpha\in\Gamma(P, Q)
    }}
    \int c(x,y)\,\mathrm d\alpha(x,y).
\end{equation*}

We first use the inner LV approximations to define
\begin{equation*}
\label{rot-upper}
    C_{\mathrm{upper}}
    \coloneqq
    \operatorname{CROT}_{c}^{\epsilon_P^{\mathrm{in}},\epsilon_Q^{\mathrm{in}}}
        (\hat P,\hat Q).
\end{equation*}
By the first inclusions in \eqref{eq:source-target-sandwich}, its feasible set is contained in that of the KL-constrained problem. Hence
\begin{equation}
\label{eq:upper-bound}
    \mathcal C_{\mathrm{KL}}^\star
    \leq C_{\mathrm{upper}}.
\end{equation}

Similarly, using the recentered outer LV approximations, define
\begin{equation*}
\label{rot-lower}
    C_{\mathrm{lower}}
    \coloneqq
    \operatorname{CROT}_{c}^{
    \epsilon_{P}^{\mathrm{out}},\epsilon_{Q}^{\mathrm{out}}
    }(\hat P^{\mathrm{rec}},\hat Q^{\mathrm{rec}}).
\end{equation*}
By the second inclusions in \eqref{eq:source-target-sandwich}, its feasible set contains that of the KL-constrained problem. Therefore,
\begin{equation}
\label{eq:lower-bound}
    C_{\mathrm{lower}}
    \leq \mathcal C_{\mathrm{KL}}^\star.
\end{equation}

Combining \eqref{eq:upper-bound} and \eqref{eq:lower-bound} gives the interval bound
\begin{equation}
\label{bound}
    C_{\mathrm{lower}}
    \leq
    \mathcal C_{\mathrm{KL}}^\star
    \leq
    C_{\mathrm{upper}}.
\end{equation}
For strictly positive nominal marginals on state spaces with at least two states, Proposition~\ref{prop:recenter-existence-optimality} shows that the recentered outer LV balls are contained in the corresponding sharp fixed center outer LV balls. Thus $C_{\mathrm{lower}}$ is no smaller than the lower bound obtained from the fixed center construction in this setting.

Both bounds can be computed using the LV-based OT formulation: the upper bound uses the original centers $(\hat P,\hat Q)$, while the lower bound uses the recentered distributions $(\hat P^{\mathrm{rec}},\hat Q^{\mathrm{rec}})$. 

\subsection{Statistical Interpretation of the Bounds}

The bounds in \eqref{bound} enclose the optimal value of the KL-constrained ROT problem. We now clarify their statistical implications for the OT cost between the true population distributions $P^\star$ and $Q^\star$.

\begin{corollary}[Statistical guarantee of lower bound]
\label{cor:population_lower_bound}
Suppose that the KL ambiguity sets $\mathcal B_{\mathrm{KL}}(\hat P)$
and $\mathcal B_{\mathrm{KL}}(\hat Q)$ satisfy
\[
\mathbb P(P^\star\in\mathcal B_{\mathrm{KL}}(\hat P))\geq 1-\delta_P,
\qquad
\mathbb P(Q^\star\in\mathcal B_{\mathrm{KL}}(\hat Q))\geq 1-\delta_Q.
\]
Then,
\begin{equation*}
\mathbb P\left(
C_{\mathrm{lower}}
\leq \operatorname{OT}_c(P^\star,Q^\star)
\right)
\geq 1-\delta_P-\delta_Q.
\end{equation*}
Moreover, under the null hypothesis
$H_0:\operatorname{OT}_c(P^\star,Q^\star)\leq h$,
we have
\begin{equation*}
\mathbb P_{H_0}(C_{\mathrm{lower}}>h)
\leq \delta_P+\delta_Q.
\end{equation*}
\end{corollary}

\begin{proof}
By the union bound, both true distributions lie in their respective KL ambiguity sets with probability at least $1-\delta_P-\delta_Q$. On this event, $(P^\star,Q^\star)$ is feasible for the KL-constrained ROT problem. Hence,
\[
C_{\mathrm{lower}}
\leq C_{\mathrm{KL}}^\star
\leq \operatorname{OT}_c(P^\star,Q^\star).
\]
The first result follows immediately. Under $H_0$, this inequality also implies that $C_{\mathrm{lower}}>h$ can occur only when the joint coverage event fails.
\end{proof}

\begin{remark}[Interpretation of the Upper Bound]
\label{rem:bounds_interpretation}

While $C_{\mathrm{upper}}$ provides an upper bound on the KL-constrained ROT optimum, it is not necessarily an upper bound on the true population OT cost.

Nevertheless, $C_{\mathrm{upper}}$ provides an existence certificate. In particular, if $C_{\mathrm{upper}}\leq h$, there exist distributions $P$ and $Q$ within the corresponding KL ambiguity sets such that
\[
\operatorname{OT}_c(P,Q)\leq h.
\]
This certifies the existence of a compatible explanation, but does not imply $\operatorname{OT}_c(P^\star,Q^\star)\leq h$.

When $C_{\mathrm{upper}}>h$, the upper bound alone is inconclusive about the existence of a compatible explanation.

\end{remark}

\subsection{Computation of the Bounds}
\label{subsec:bound-computation}

The bounds derived in Section~\ref{subsec:kl-rot-bounds} require the evaluation of two LV-constrained ROT problems. We focus here on the finite support case. We first show that an LV-constrained ROT problem admits a finite dimensional linear programming formulation, and then establish that this formulation can be represented exactly as a standard optimal transport problem on an augmented state space. Finally, we apply entropic regularization to the augmented transport problems to obtain a scalable computational approach for bounding the original ROT value under prescribed KL uncertainty budgets.

\subsubsection{Exact Reformulation as an Augmented OT Problem}
\label{subsubsec:augmented-ot}

Suppose that the source and target distributions are supported on the finite
sets
\[
\mathcal X=\{x_1,\ldots,x_n\},
\qquad
\mathcal Y=\{y_1,\ldots,y_m\},
\]
respectively. Let
\[
\hat p\in\Delta_n,
\qquad
\hat q\in\Delta_m,
\]
be the corresponding probability vectors, and let
\[
C_{ij}=c(x_i,y_j),
\qquad
C\in\mathbb R_+^{n\times m},
\]
be the ground-cost matrix.

For generic radii \(\epsilon_P,\epsilon_Q\in[0,1]\), the finite dimensional LV ambiguity sets are given by
\begin{align*}
\mathcal B_{\mathrm{LV}}^{\epsilon_P}(\hat p)
&\coloneqq
\left\{
(1-\epsilon_P)\hat p+\epsilon_P r:
r\in\Delta_n
\right\}
\nonumber\\
&=
\left\{
p\in\Delta_n:
p\geq(1-\epsilon_P)\hat p
\right\},
\label{eq:finite_lv_p}
\\
\mathcal B_{\mathrm{LV}}^{\epsilon_Q}(\hat q)
&\coloneqq
\left\{
(1-\epsilon_Q)\hat q+\epsilon_Q s:
s\in\Delta_m
\right\}
\nonumber\\
&=
\left\{
q\in\Delta_m:
q\geq(1-\epsilon_Q)\hat q
\right\},
\end{align*}
where the vector inequalities are understood componentwise.

Therefore, by eliminating the marginal variables \(p\) and \(q\), the finite-support LV-constrained ROT problem can be written as the linear program
\begin{equation}
\label{eq:finite-crot-lp}
\operatorname{CROT}_{c}^{\epsilon_P,\epsilon_Q}(\hat p,\hat q)
=
\min_{\pi\in\mathbb R_+^{n\times m}}
\left\{
\langle C,\pi\rangle:
\begin{array}{l}
\pi\mathbf 1_m
\geq
(1-\epsilon_P)\hat p,
\\[1mm]
\pi^\top\mathbf 1_n
\geq
(1-\epsilon_Q)\hat q,
\\[1mm]
\mathbf 1_n^\top\pi\mathbf 1_m=1
\end{array}
\right\}.
\end{equation}
Here, the first two constraints ensure that the source and target marginals induced by \(\pi\) belong to their respective LV ambiguity balls, while the last constraint ensures that \(\pi\) has unit total mass. Since the feasible set of \eqref{eq:finite-crot-lp} is compact and the objective is linear, the infimum is attained in the finite support setting. Hence, the problem can be expressed using a minimum.

The LP formulation above is tractable, but it does not yet exploit the structure of optimal transport. Motivated by \cite{caprio2025optimal} and \cite{Chapel2020}, we ask whether the LV-constrained problem can still be solved as a standard OT problem. An optimal coupling for the linear program~\eqref{eq:finite-crot-lp} may include nominal-to-contamination, contamination-to-nominal, and contamination-to-contamination transport in addition to transport between the fixed nominal components. This motivates representing the freely allocated contamination mass of each marginal by an auxiliary node. Each such node represents residual mass that may be allocated anywhere on the corresponding original support. The costs of nominal-to-nominal, nominal-to-contamination, contamination-to-nominal, and contamination-to-contamination transport are therefore $C_{ij}$, $\min_j C_{ij}$, $\min_i C_{ij}$, and $\min_{i,j} C_{ij}$, respectively. Based on these observations, the linear program~\eqref{eq:finite-crot-lp} can be reformulated exactly as a standard balanced OT problem on the augmented supports, as stated in the following proposition.

\begin{proposition}[Augmented representation of finite support CROT]
\label{prop:augmented_lv_ot}
Assume that both the nominal and contaminating distributions are supported on \(\mathcal X=\{x_1,\dots,x_n\}\) and \(\mathcal Y=\{y_1,\dots,y_m\}\), respectively, and let \(C\in\mathbb R_+^{n\times m}\), \(C_{ij}\coloneqq c(x_i,y_j)\), be the associated cost matrix, whose rows are indexed by the atoms of \(\hat p\) and whose columns are indexed by those of \(\hat q\). Define the row-wise minimum cost vector \(\underline c_X\in\mathbb R_+^{n}\), the column-wise minimum cost vector \(\underline c_Y\in\mathbb R_+^{m}\), and the global minimum cost \(\underline c\in\mathbb R_+\) entrywise by
\begin{equation*}
\label{eq:minimum-cost-vectors}
(\underline c_X)_i
\coloneqq
\min_{1\leq j\leq m} C_{ij}
\quad (1\le i\le n),
\qquad
(\underline c_Y)_j
\coloneqq
\min_{1\leq i\leq n} C_{ij}
\quad (1\le j\le m),
\qquad
\underline c
\coloneqq
\min_{\substack{
1\leq i\leq n\\
1\leq j\leq m
}}
C_{ij},
\end{equation*}

Regarding \(\underline c_X,\underline c_Y\) as column vectors, introduce the augmented cost matrix
\begin{equation*}
\label{eq:augmented-cost-matrix}
\widetilde C
\coloneqq
\begin{pmatrix}
C & \underline c_X\\
\underline c_Y^\top & \underline c
\end{pmatrix}
\in
\mathbb R_+^{(n+1)\times(m+1)},
\end{equation*}
i.e.\ \(\widetilde C_{ij}=C_{ij}\),
\(\widetilde C_{i,m+1}=(\underline c_X)_i\) for \(1\le i\le n\), \(\widetilde C_{n+1,j}=(\underline c_Y)_j\) for \(1\le j\le m\), and \(\widetilde C_{n+1,m+1}=\underline c\), where the extra row and column correspond to the source
and target contaminating masses, respectively. Introduce also the augmented marginals
\begin{equation*}
\label{eq:augmented-marginals}
\widetilde p_{\epsilon_P}
\coloneqq
\begin{pmatrix}
(1-\epsilon_P)\hat p\\
\epsilon_P
\end{pmatrix}
\in\Delta_{n+1},
\qquad
\widetilde q_{\epsilon_Q}
\coloneqq
\begin{pmatrix}
(1-\epsilon_Q)\hat q\\
\epsilon_Q
\end{pmatrix}
\in\Delta_{m+1}.
\end{equation*}
Then,
\begin{equation}
\label{eq:augmented-crot-representation}
\operatorname{CROT}_{c}^{\epsilon_P,\epsilon_Q}(\hat p,\hat q)
=
\operatorname{OT}_{\widetilde C}
\left(
\widetilde p_{\epsilon_P},
\widetilde q_{\epsilon_Q}
\right),
\end{equation}
where
\begin{equation*}
\operatorname{OT}_{\widetilde C}(a,b)
\coloneqq
\min_{\widetilde\pi\in\Gamma(a,b)}
\langle\widetilde C,\widetilde\pi\rangle.
\end{equation*}
\end{proposition}

\begin{proof}
See Appendix~\ref{prf:aguOT}.
\end{proof}

Applying Proposition~\ref{prop:augmented_lv_ot} gives
\begin{equation*}
C_{\mathrm{lower}}=
\operatorname{OT}_{\widetilde C}
\left(
\widetilde p^{\mathrm{rec}}_{\epsilon_P^{\mathrm{out}}},
\widetilde q^{\mathrm{rec}}_{\epsilon_Q^{\mathrm{out}}}
\right),\,\,
C_{\mathrm{upper}}=
\operatorname{OT}_{\widetilde C}
\left(
\widetilde p_{\epsilon_P^{\mathrm{in}}},
\widetilde q_{\epsilon_Q^{\mathrm{in}}}
\right),
\end{equation*}
where $\widetilde p^{\mathrm{rec}}_{\epsilon_P^{\mathrm{out}}}$ and $\widetilde q^{\mathrm{rec}}_{\epsilon_Q^{\mathrm{out}}}$ are the augmented marginals constructed from $\hat p^{\mathrm{rec}}$ and $\hat q^{\mathrm{rec}}$ using the respective outer radii, while $\widetilde p_{\epsilon_P^{\mathrm{in}}}$ and $\widetilde q_{\epsilon_Q^{\mathrm{in}}}$ are constructed from $\hat p$ and $\hat q$ using the respective inner radii, following the augmentation in Proposition~\ref{prop:augmented_lv_ot}.

Consequently, the exact interval
\begin{equation*}
\label{eq:exact-augmented-interval}
C_{\mathrm{lower}}
\leq
\mathcal C_{\mathrm{KL}}^\star
\leq
C_{\mathrm{upper}}
\end{equation*}
can be computed by solving two ordinary balanced OT problems with the same augmented cost matrix \(\widetilde C\), but with different augmented marginals.

\subsubsection{Entropic Regularization of OT Problems}
\label{subsubsec:entropic-ot}

For large-scale problems, we apply entropic regularization to the OT problem, which can be solved efficiently using the Sinkhorn algorithm \citep{NIPS2017_491442df}. Since the entropically regularized solution only approximates the exact OT solution, when using entropic regularization to solve the augmented OT problem, it is necessary to establish bounds relating the regularized and exact optimal values. This section provides such an analysis.

Let \(C\in\mathbb R_+^{n\times m}\), \(\tau>0\), and for \(a\in\Delta_n\), \(b\in\Delta_m\) let
\[
\Gamma(a,b)
\coloneqq
\left\{
\pi\in\mathbb R_+^{n\times m}:
\pi\mathbf 1_m=a,\ 
\pi^\top\mathbf 1_n=b
\right\}.
\]
Define the entropy of \(\pi\in\Gamma(a,b)\) by
\begin{equation}
\label{eq:discrete-entropy}
H(\pi)
\coloneqq
-\sum_{i,j}\pi_{ij}\log\pi_{ij},
\end{equation}
with the convention \(0\log 0=0\). Let
\begin{equation*}
\label{eq:discrete-ot-problems}
\begin{aligned}
\pi^\star(a,b)
&\in
\operatorname*{arg\,min}_{\pi\in\Gamma(a,b)}
\langle C,\pi\rangle,
\\
\pi_\tau^\star(a,b)
&\coloneqq
\operatorname*{arg\,min}_{\pi\in\Gamma(a,b)}
\left\{
\langle C,\pi\rangle-\tau H(\pi)
\right\},
\end{aligned}
\end{equation*}
where both problems admit minimizers since \(\Gamma(a,b)\) is a nonempty compact set and both objectives are continuous on it; the regularized minimizer is moreover unique by strict convexity of \(-H\). Set \(\operatorname{OT}_C(a,b) \coloneqq\langle C,\pi^\star(a,b)\rangle\), and define the regularized objective value and the transport cost of the regularized plan, respectively, by
\begin{align*}
\operatorname{OT}_{C,\tau}^{\mathrm{reg}}(a,b)
&\coloneqq
\langle C,\pi_\tau^\star(a,b)\rangle
-\tau H\bigl(\pi_\tau^\star(a,b)\bigr),
\\
\operatorname{OT}_{C,\tau}^{\mathrm{cost}}(a,b)
&\coloneqq
\langle C,\pi_\tau^\star(a,b)\rangle.
\end{align*}
For \(f\in\mathbb R^n\) and \(g\in\mathbb R^m\),
define the entropic dual objective by
\begin{equation}
\label{eq:entropic-dual-objective}
D_{C,\tau}(f,g;a,b)
\coloneqq
f^\top a+g^\top b
-\tau\sum_{i,j}
\exp\left(
\frac{f_i+g_j-C_{ij}}{\tau}-1
\right).
\end{equation}

\begin{proposition}[Bounds relating OT and entropically regularized OT]
\label{prp2}
For any \(a\in\Delta_n\), \(b\in\Delta_m\),
\(f\in\mathbb R^n\), and \(g\in\mathbb R^m\), one has
\begin{equation*}
\label{eq:entropic-ot-sandwich}
D_{C,\tau}(f,g;a,b)
\leq
\operatorname{OT}_{C,\tau}^{\mathrm{reg}}(a,b)
\leq
\operatorname{OT}_{C}(a,b)
\leq
\operatorname{OT}_{C,\tau}^{\mathrm{cost}}(a,b).
\end{equation*}
\end{proposition}

\begin{proof}
The first inequality follows from weak duality for
entropically regularized OT
\citep[Section~4.4]{10.1561/2200000073},
with the dual objective expressed under the entropy
convention in \eqref{eq:discrete-entropy}.
The second follows by evaluating the regularized objective
at \(\pi^\star(a,b)\) and using
\(H(\pi^\star(a,b))\geq0\).
The last follows from the feasibility of
\(\pi_\tau^\star(a,b)\).
\end{proof}

Applying Proposition~\ref{prp2} to the augmented OT problem gives the corresponding primal and dual bounds. Moreover, combining the dual lower bound with the previously established lower bound
\[
\operatorname{OT}_{\widetilde C}
\left(
\widetilde p^{\mathrm{rec}}_{\epsilon_P^{\mathrm{out}}},
\widetilde q^{\mathrm{rec}}_{\epsilon_Q^{\mathrm{out}}}
\right)
\geq \underline c
\]
yields
\begin{equation*}
\begin{aligned}
&\max\left\{
\underline c,\,
D_{\widetilde C,\tau}
\left(
f_{\mathrm{out}},g_{\mathrm{out}};
\widetilde p^{\mathrm{rec}}_{\epsilon_P^{\mathrm{out}}},
\widetilde q^{\mathrm{rec}}_{\epsilon_Q^{\mathrm{out}}}
\right)
\right\}
\\
&\qquad\leq
\operatorname{OT}_{\widetilde C}
\left(
\widetilde p^{\mathrm{rec}}_{\epsilon_P^{\mathrm{out}}},
\widetilde q^{\mathrm{rec}}_{\epsilon_Q^{\mathrm{out}}}
\right)
\leq
\mathcal C_{\mathrm{KL}}^\star
\\
&\qquad\leq
\operatorname{OT}_{\widetilde C}
\left(
\widetilde p_{\epsilon_P^{\mathrm{in}}},
\widetilde q_{\epsilon_Q^{\mathrm{in}}}
\right)
\leq
\operatorname{OT}_{\widetilde C,\tau}^{\mathrm{cost}}
\left(
\widetilde p_{\epsilon_P^{\mathrm{in}}},
\widetilde q_{\epsilon_Q^{\mathrm{in}}}
\right),
\end{aligned}
\end{equation*}
where \(f_{\mathrm{out}},g_{\mathrm{out}}\) are dual
potentials for the recentered outer augmented marginals.

Even when Sinkhorn is stopped before convergence, valid lower and upper bounds can still be obtained. The lower bound can be computed directly from the resulting dual potentials. For the upper bound, we correct the resulting Sinkhorn plan to satisfy the marginal constraints, obtaining
\[
\widehat\pi_{\mathrm{in}} \in \Gamma\left(\widetilde p_{\epsilon_P^{\mathrm{in}}}, \widetilde q_{\epsilon_Q^{\mathrm{in}}}\right).
\]
The transport cost $\langle\widetilde C,\widehat\pi_{\mathrm{in}}\rangle$ then provides a valid upper bound. To ensure rigorous numerical guarantees, the lower and upper bounds must be adjusted downwards and upwards, respectively, to account for numerical errors.

We summarize the LV ball approximation procedure for the KL-constrained ROT problem in Algorithm~\ref{alg:lv_approx}.

\begin{algorithm}[htbp!]
\caption{LV ball approximation for KL-constrained robust optimal transport}
\label{alg:lv_approx}
\begin{algorithmic}[1]

\Statex \textbf{Input:} Marginals \(\hat p\in\Delta_n\) and \(\hat q\in\Delta_m\), cost matrix \(C\), KL radii \(\rho_P,\rho_Q\), chosen inner and outer LV approximation methods, scale threshold \(M_{\mathrm{thres}}\), entropic regularization parameter \(\tau>0\), and Sinkhorn tolerance \(\varepsilon>0\)

\Statex \textbf{Assumption:} \(n,m\geq1\) and \(0\leq\rho_P,\rho_Q<\infty\)

\Statex \textbf{Output:} Interval estimate \((C_{\mathrm{lower}},C_{\mathrm{upper}})\)

\State Call the calibration framework in Appendix~\ref{radius-est} for \((\hat p,\rho_P)\) and \((\hat q,\rho_Q)\) using the selected approximation methods, obtaining conservative inner radii and outer LV ball centers and radii:
\[
\bigl(\epsilon_P^{\mathrm{in}},\hat p^{\mathrm{out}},\epsilon_P^{\mathrm{out}}\bigr),
\qquad
\bigl(\epsilon_Q^{\mathrm{in}},\hat q^{\mathrm{out}},\epsilon_Q^{\mathrm{out}}\bigr).
\]

\State Compute the row-wise, column-wise, and global minimum costs
\[
(\underline c_X)_i\gets\min_j C_{ij},
\qquad
(\underline c_Y)_j\gets\min_i C_{ij},
\qquad
\underline c\gets\min_{i,j}C_{ij}.
\]

\State Construct the augmented cost matrix
\[
\widetilde C\gets
\begin{pmatrix}
C & \underline c_X\\
\underline c_Y^\top & \underline c
\end{pmatrix}.
\]

\State Construct the inner augmented marginals
\[
\widetilde p_{\mathrm{in}}\gets
\begin{pmatrix}
(1-\epsilon_P^{\mathrm{in}})\hat p\\
\epsilon_P^{\mathrm{in}}
\end{pmatrix},
\qquad
\widetilde q_{\mathrm{in}}\gets
\begin{pmatrix}
(1-\epsilon_Q^{\mathrm{in}})\hat q\\
\epsilon_Q^{\mathrm{in}}
\end{pmatrix},
\]
and the outer augmented marginals
\[
\widetilde p_{\mathrm{out}}\gets
\begin{pmatrix}
(1-\epsilon_P^{\mathrm{out}})\hat p^{\mathrm{out}}\\
\epsilon_P^{\mathrm{out}}
\end{pmatrix},
\qquad
\widetilde q_{\mathrm{out}}\gets
\begin{pmatrix}
(1-\epsilon_Q^{\mathrm{out}})\hat q^{\mathrm{out}}\\
\epsilon_Q^{\mathrm{out}}
\end{pmatrix}.
\]

\State Compute the problem scale \(M\gets(n+1)(m+1)\).

\If{\(M\leq M_{\mathrm{thres}}\)}

    \State Solve the two augmented OT problems exactly and set
    \[
    \begin{aligned}
    C_{\mathrm{lower}}
    &\gets
    \operatorname{OT}_{\widetilde C}
    (\widetilde p_{\mathrm{out}},\widetilde q_{\mathrm{out}}),\\
    C_{\mathrm{upper}}
    &\gets
    \operatorname{OT}_{\widetilde C}
    (\widetilde p_{\mathrm{in}},\widetilde q_{\mathrm{in}}).
    \end{aligned}
    \]

\Else

    \State Remove zero-marginal rows and columns separately for the two augmented problems.

    \State Run Sinkhorn with tolerance \(\varepsilon\), obtaining outer dual potentials \(f_{\mathrm{out}},g_{\mathrm{out}}\) and an inner approximate plan \(\pi_{\tau,\mathrm{in}}\).

    \State Compute the outer dual value \(D_{\tau,\mathrm{out}}\) using \eqref{eq:entropic-dual-objective} on the retained outer support.

    \State Correct the inner plan for feasibility and extend it by zeros to obtain \(\widehat\pi_{\tau,\mathrm{in}}\in\Gamma(\widetilde p_{\mathrm{in}},\widetilde q_{\mathrm{in}})\).

    \State Set
    \[
    C_{\mathrm{lower}}
    \gets
    \max\{\underline c,D_{\tau,\mathrm{out}}\},
    \qquad
    C_{\mathrm{upper}}
    \gets
    \langle\widetilde C,\widehat\pi_{\tau,\mathrm{in}}\rangle.
    \]

\EndIf

\State \Return \((C_{\mathrm{lower}},C_{\mathrm{upper}})\)

\end{algorithmic}
\end{algorithm}

\subsubsection{Complexity Analysis}

The computational cost of Algorithm~\ref{alg:lv_approx} can be decomposed into two parts: \(i)\) the calibration of the selected inner and outer LV approximations and the construction of the augmented marginals and cost matrix, and \(ii)\) the solution of the two augmented optimal transport problems, either exactly or through entropic regularization. The complexity is expressed in terms of the cost of these subroutines.

\paragraph{Complexity of Step (i).}
The calibration cost depends on the selected approximation methods. The explicit inner construction requires no numerical root solve, whereas the sharp inner construction requires at most one per marginal. The fixed-center outer construction requires at most one numerical root solve per marginal, whereas the recentered outer construction requires at most one per positive nominal coordinate. Analytic cases and singleton ambient state spaces are handled directly according to Appendix~\ref{radius-est}.

Let \(N_{\mathrm{root}}\) denote the total number of numerical root solves performed by the selected calibration procedures, and let \(T_{\mathrm{root}}(\tau_{\mathrm{num}})\) be an upper bound on the cost of one scalar solve with bracket-width tolerance \(\tau_{\mathrm{num}}\). Then \(N_{\mathrm{root}}\leq n+m+2\), and the numerical root-solving cost is
\[
O\bigl(N_{\mathrm{root}}T_{\mathrm{root}}(\tau_{\mathrm{num}})\bigr).
\]
The remaining calibration operations and the construction of the augmented marginals require \(O(n+m)\) operations. Computing the row-wise, column-wise, and global minimum costs and constructing the augmented cost matrix require \(O(nm)\) operations. Therefore, the overall complexity of Step (i) is
\[
O\bigl(N_{\mathrm{root}}T_{\mathrm{root}}(\tau_{\mathrm{num}})+nm\bigr).
\]
In particular, the uniform worst-case bound is
\[
O\bigl((n+m)T_{\mathrm{root}}(\tau_{\mathrm{num}})+nm\bigr).
\]

\paragraph{Complexity of Step (ii).}
The complexity of Step (ii) depends on the augmented OT solver used within the algorithm. Let \(M=(n+1)(m+1)\) denote the problem scale, defined as the total number of entries in the augmented cost matrix. We denote by \(T_{\mathrm{OT}}(M)\) an upper bound on the cost of solving one exact augmented OT problem at scale \(M\), and by \(T_{\mathrm{Sink}}(M,\tau,\varepsilon)\) an upper bound on the cost of running Sinkhorn to tolerance \(\varepsilon\) for one entropically regularized augmented OT problem at that scale.

Since the algorithm solves both the inner and outer augmented OT problems, the total transport solving cost is bounded by \(2T_{\mathrm{OT}}(M)\) in the exact branch and \(2T_{\mathrm{Sink}}(M,\tau,\varepsilon)\) in the entropically regularized branch. Removing zero-marginal rows and columns can reduce the retained problem sizes, so \(M\) provides a common upper bound for both problems.

In the entropically regularized branch, removing zero-marginal rows and columns, evaluating the outer dual objective, correcting the inner plan for feasibility, extending it by zeros, and evaluating the final bounds introduce an additional cost, denoted by \(T_{\mathrm{post}}(M)\). With dual potentials available from the Sinkhorn iterations and a feasibility-correction routine requiring \(O(M)\) operations, this postprocessing cost satisfies \(T_{\mathrm{post}}(M)=O(M)=O(nm)\).

\paragraph{Overall Complexity.}
Hence the overall complexity of Algorithm~\ref{alg:lv_approx} can be written as
\[
O\bigl(
N_{\mathrm{root}}T_{\mathrm{root}}(\tau_{\mathrm{num}})
+nm
+2T_{\mathrm{OT}}(M)
\bigr)
\quad\text{in the exact branch,}
\]
and
\[
O\bigl(
N_{\mathrm{root}}T_{\mathrm{root}}(\tau_{\mathrm{num}})
+nm
+2T_{\mathrm{Sink}}(M,\tau,\varepsilon)
+T_{\mathrm{post}}(M)
\bigr)
\quad\text{in the entropically regularized branch. 
}
\]

When the calibration, construction, and postprocessing costs are asymptotically bounded by the transport solving cost, Algorithm~\ref{alg:lv_approx} has the same asymptotic complexity order as the underlying OT method applied to the augmented problems.

\begin{remark}[Computational complexity]
The proposed approach is not tied to a particular OT solver. Its computational complexity largely depends on the underlying OT solver, allowing it to benefit from advances in OT algorithms while providing bounds on the ROT value under prescribed KL uncertainty budgets.
\end{remark}

\section{Experiments}
\label{sec-exp}

In this section, we evaluate the proposed LV bounds on synthetic datasets and distribution compatibility tasks under label noise. We assess the coverage of the KL ambiguity sets, the numerical enclosure and tightness of the ROT value intervals, and the resulting detection performance. We further examine whether LV provides computational savings beyond elementary screening while retaining the decisions of direct constrained optimization through exact refinement of unresolved cases.

The experiments are conducted on an Apple M5 computer with 16\,GiB RAM running macOS 26.5.2, using one native thread per solver process. We use Python 3.14.2, NumPy 2.4.1, SciPy 1.17.0, POT 0.9.6.post1, CVXPY 1.8.1, and Clarabel 0.11.1.

For the synthetic and label-noise experiments in this section, we use the following default solver settings. The LP backend is used in both studies and employs POT's network simplex with its default optimality test and a limit of \(10^6\) iterations. The Sinkhorn backend is used in the synthetic comparison, with \(\tau=10^{-3}\). It checks the target-marginal \(\ell_2\) residual every ten iterations, stopping when it falls below \(10^{-10}\) or after \(5{,}000\) iterations. Outputs reaching the iteration limit are retained only when the feasibility corrections and bound checks pass. Direct KL-constrained problems are solved through CVXPY using Clarabel, with absolute-gap, relative-gap, and feasibility tolerances all set to \(2\times10^{-10}\), a limit of 700 iterations, and warm starts disabled.

The certification results are exact arithmetic statements. The empirical
enclosure and decision agreement results reported here are numerical
checks using the repairs and tolerances in
Appendix~\ref{numerical-implementation}.

\subsection{Validity of the upper and lower bounds}
\label{exp_valid}
We consider a 2D synthetic setting with \(n=m=K\), where \(K\in\{5,10,20,40\}\). The source distribution is \(\mathcal{N}(0,I_2)\), and the target distribution is its translated version \(\mathcal{N}((2,2),I_2)\). Both nominal marginals are uniform, i.e., \(a_i=b_j=1/K\) for all \(i,j\). The cost matrix is defined as
\[C_{ij}=\frac{\|x_i-y_j\|_2^2}
{\max_{k,\ell}\|x_k-y_\ell\|_2^2}.
\]
For each pair of point clouds, the cost matrix is normalized once and reused across all nominal weight settings, prescribed KL radii, and methods.

We consider both one-sided and two-sided uncertainty. In the one-sided setting, we fix the source marginal \(a\) and relax only the target marginal:
\[
V_{\mathrm{exact}}^{\mathrm{one}}(\rho)
\coloneqq
\min_{q\in\Delta_K} OT_C(a,q)
\quad\text{subject to}\quad
D_{\mathrm{KL}}(b\|q)\le\rho.
\]
In the two-sided setting, we relax both marginals with symmetric budgets
\(\rho_s=\rho_t
=\rho\):
\[
\begin{aligned}
V_{\mathrm{exact}}^{\mathrm{two}}(\rho)
&\coloneqq
\min_{p,q\in\Delta_K} OT_C(p,q),\\
\text{subject to}\quad
&D_{\mathrm{KL}}(a\|p)\le\rho,
\qquad
D_{\mathrm{KL}}(b\|q)\le\rho.
\end{aligned}
\]

For each support size, we run 20 random seeds (0--19) and keep the sampled point clouds unchanged while varying \(\rho\) over 25 logarithmically spaced values from \(10^{-5}\) to \(10^{-1}\). The one-sided and two-sided experiments use identical point clouds and cost matrices for each matched instance. The source marginal is fixed in the one-sided setting, whereas both marginals are subject to the same prescribed KL radius in the two-sided setting. For each radius, we compute the LV lower and upper bounds using LP and Sinkhorn, denoted by LP-LV and Sinkhorn-LV, respectively, and compare them with the numerical reference obtained by directly solving the original KL-constrained ROT problem.

We use the sharp inner approximation and the recentered outer approximation throughout this experiment. The numerical reference, labelled ``Exact'' and denoted by \(V_{\mathrm{ref}}\), is a high-accuracy numerical estimate computed as the average of independently checked primal and dual objective values. A reference is accepted only when the solver termination status and independent feasibility checks pass, both objective values are finite, and the checked primal--dual gap is nonnegative and at most \(2\times10^{-7}\) as mentioned in Appendix~\ref{numerical-implementation}. Unaccepted references are recorded as unresolved and excluded from reference-based comparisons; none occurs in this experiment. We write \(V_0=\operatorname{OT}_C(a,b)\) for the nominal OT cost with both marginals fixed.

\begin{figure}[!t]    
    \centering
    \includegraphics[width=\textwidth]
{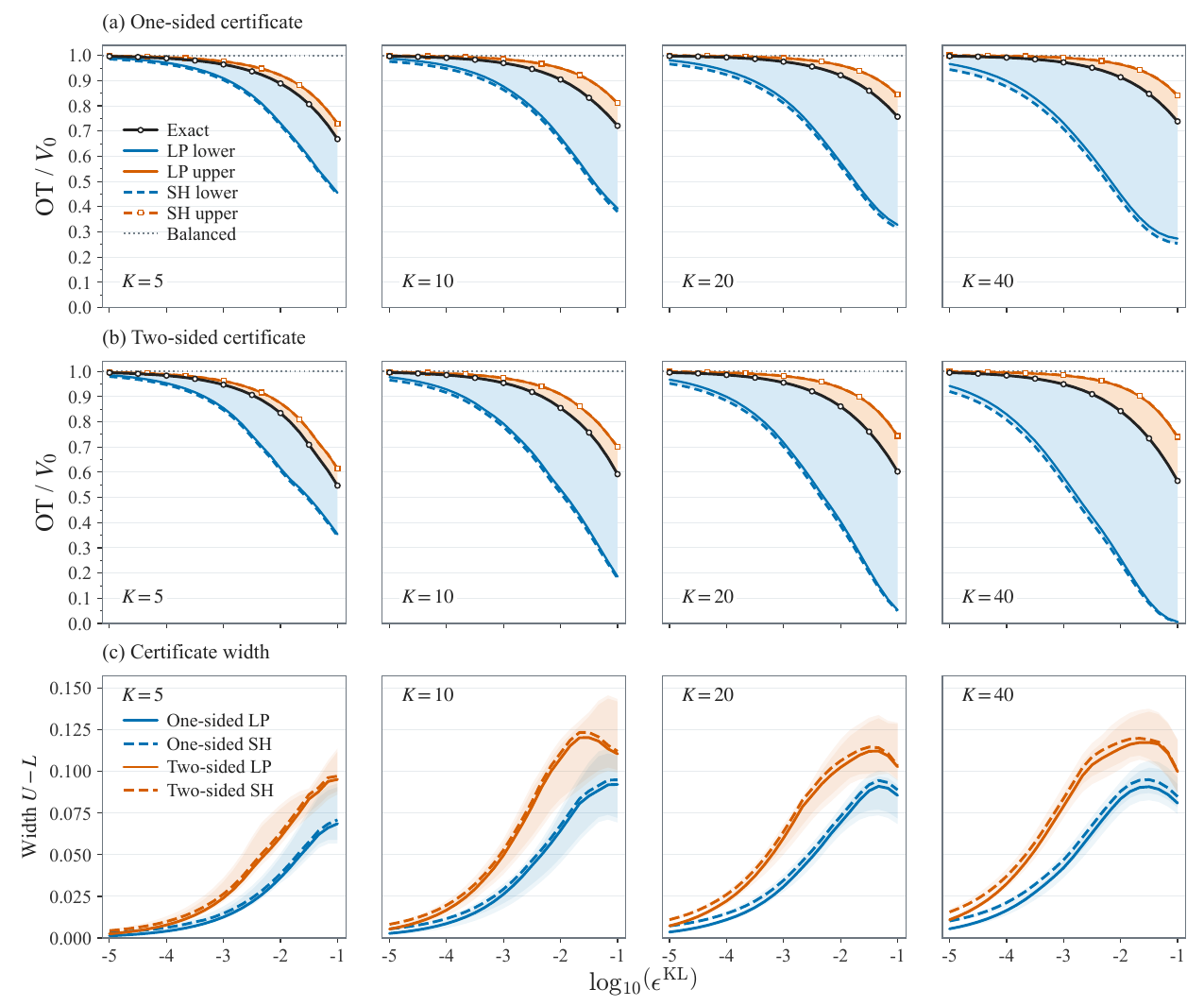}
    \caption{LV certificates for single-sided and two-sided KL-constrained OT. Columns correspond to \(K=5,10,20,40\).
    Rows (a) and (b) show bounds and numerical references normalized
    by \(V_0\). LP (linear programming) and SH (Sinkhorn) bounds use
    solid and dashed curves, respectively; shading shows SH intervals,
    and dotted lines mark \(V_0\).
    Row (c) shows absolute interval widths: blue denotes single-sided
    and orange two-sided uncertainty. Curves show medians over
    20 seeds, with bands spanning the 25th--75th percentiles.
    The horizontal axis is \(\log_{10}(\rho)\).}
    \label{fig:valid}
    \vspace{-5mm}
\end{figure}

Figure~\ref{fig:valid} shows the lower and upper bounds on the optimal value \(\mathcal C_{\mathrm{KL}}^\star\) of the original KL-constrained ROT problem, computed using LP-LV and Sinkhorn-LV, together with its numerical reference \(V_{\mathrm{ref}}\), labelled ``Exact''. Both one-sided and two-sided uncertainty settings are shown, using seed 2 across the four support sizes. For each method, the plotted curves are \(L/V_0\), \(U/V_0\), and \(V_{\mathrm{ref}}/V_0\), where \(L\) and \(U\) denote the computed lower and upper bounds, respectively.

To assess interval validity beyond the uniform shifted Gaussian setting, we conduct an additional experiment with \(K=40\) under three support geometries: shifted Gaussian, anisotropic Gaussian, and Gaussian mixture. The anisotropic setting uses source covariance \(\Sigma=\operatorname{diag}(1.8,0.2)\) and target covariance
\(R\Sigma R^\top\), where \(R\) is a rotation by \(45^\circ\); the source and target means are \((0,0)\) and \((2,2)\), respectively. The mixture setting uses source component centers \(\pm(\sqrt{1.5},0)\), equal mixing proportions, and covariance \(0.25I_2\), with target centers translated by \((2,2)\). Each mixture support is generated by stratified sampling, with \(K/2\) points per component followed by a random shuffle. These continuous distributions generate support locations; the resulting OT problems are finite discrete problems with prescribed nominal weights.

We use power-law nominal weights
\[
w_i(\alpha)
=
\frac{i^{-\alpha}}{\sum_{j=1}^{K}j^{-\alpha}},
\qquad \alpha\in\{0,1,2\},
\]
representing uniform, moderate-imbalance, and strong-imbalance settings. Independent source and target permutations assign these weights to the support points. For each seed, the permutations are reused across geometries and weight settings. Within each geometry-seed pair, the point clouds and cost matrix remain fixed across all weights, KL radii, and uncertainty settings. We retain the setting of cost scaling.

\begin{figure}[htbp]
    \centering
    \includegraphics[width=\textwidth]
    {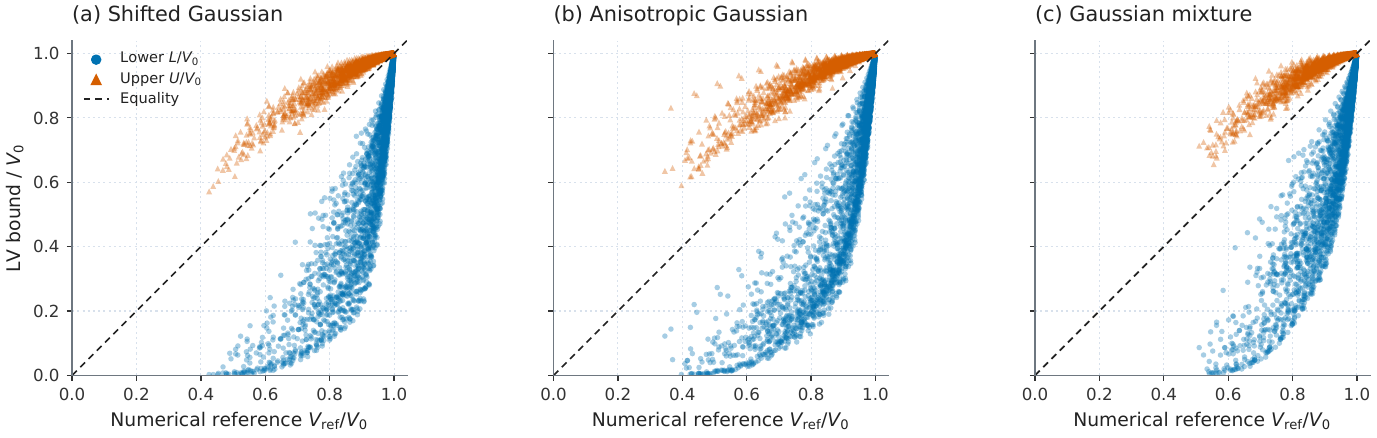}
    \caption{Numerical validation of LP-LV intervals for
    (a) shifted Gaussian, (b) anisotropic Gaussian, and
    (c) Gaussian mixture supports, with \(K=40\).
    Points pool 20 seeds, 25 KL radii, three nominal weight settings, and both single-sided and two-sided uncertainty. For each checked reference, the normalized lower and upper bounds are plotted at \((V_{\mathrm{ref}}/V_0,L/V_0)\) and \((V_{\mathrm{ref}}/V_0,U/V_0)\), respectively. The dashed diagonal denotes equality. Panels (a)--(c) contain 2,997, 2,998, and 2,994 verified cases, respectively, out of 3,000 cases per geometry; the remaining 3, 2, and 6 cases have unresolved numerical references and are omitted from the scatter plots.}
    \label{fig:validity_geometries}
\end{figure}

Figure~\ref{fig:validity_geometries} shows numerical enclosure across all three geometries, with lower bounds generally less tight than upper bounds. Both LP and Sinkhorn intervals enclose the numerical reference values in all 8,989 cases with resolved numerical references; the remaining 11 cases have unresolved references. 

\subsection{Distribution Compatibility Testing under Label Noise}
\label{subsec:cifar10_source_selection}

We evaluate KL-constrained ROT in two settings: CIFAR-10 with synthetic symmetric label noise and CIFAR-10N with real human annotation errors. Noisy batch histograms define uncertainty sets over target marginals, and LV bounds the minimum OT cost to a trusted reference using fixed transport costs derived from features. We assess calibration, detection, and LV's additional computational benefit beyond elementary screening. Computational certification is reported separately from statistical coverage.

\subsubsection{CIFAR-10: Calibration under Controlled Label Noise}

We consider five CIFAR-10 classes: cat, dog, deer, horse, and automobile, with reference proportions $a=(0.35,0.25,0.18,0.12,0.10)$ \citep{krizhevsky2009}. A frozen ImageNet-pretrained ResNet-18 \citep{He2016} provides $\ell_2$-normalized penultimate-layer features. Using a reference set of $5{,}081$ images, obtained by uniformly sampling $10{,}000$ CIFAR-10 training images without replacement (seed $2026100302$) and retaining the five selected classes, we average these features within each class and normalize the resulting centroids $c_i$ to unit length. The cost matrix $C_{ij}=1-\langle c_i,c_j\rangle$ is fixed across all settings and methods.

Starting from $a$, we define three families of clean target compositions: \[ \begin{aligned} p^\star_{\mathrm{dog}}(s) &=(0.35-0.33s,\;0.25+0.33s,\;0.18,\;0.12,\;0.10),\\ p^\star_{\mathrm{auto}}(s) &=(0.35-0.33s,\;0.25,\;0.18,\;0.12,\;0.10+0.33s),\\ p^\star_{\mathrm{rev}}(s) &=(1-s)a+s(0.10,\;0.12,\;0.18,\;0.25,\;0.35), \end{aligned} \] where $s\in\{0.05,0.10,0.20,0.40,0.60,0.80,1\}$. The first two families transfer cat mass to dog or automobile. Together with the unchanged composition $a$, these give 22 target compositions, all satisfying $p_j^\star\ge\ell=0.02$.

For a given composition $p^\star$, a test batch of size $N$ is generated from $N$ independent clean labels drawn from $\operatorname{Categorical}(p^\star)$. Each label is independently reassigned to a uniformly chosen different class with probability $\eta$, and otherwise retained. The resulting class counts $n_j$ define the observed histogram $\hat b_j=n_j/N$. For fixed $p^\star$, trial and $\eta$, batches of different sizes use the first $N$ labels of the same sequence of $1000$ noisy test labels. Separately, we draw an independent calibration sample of $N_{\mathrm{cal}}=500$ clean labels from the same $p^\star$ and apply the same corruption mechanism and rate. This calibration sample is shared across sample sizes. We use $N\in\{50,100,200,500,1000\}$, $\eta\in\{0,0.05,0.10,0.20\}$, and 100 trials per $(p^\star,N,\eta)$ setting, yielding 44,000 test batches. For each composition and trial, independent test and calibration streams are derived from seed $20261004$; the same clean labels and corruption draws are reused across noise rates.

For noise calibration, we retain each noisy calibration label together with its clean original. Their mismatch count $E$ yields a one-sided $97.5\%$ Clopper--Pearson upper confidence bound $\eta_U$ on $\eta$ \citep{CLOPPER1934}.

Set $\delta_s=\delta_\eta=0.025$ and obtain the sampling allowance $\epsilon_s$ from \eqref{eq:kl_sampling_radius} with $\delta=\delta_s$. For $K=5$, the noise allowance and calibrated KL radius are \[ \epsilon_\eta=\log(1+11.25\eta_U), \qquad \rho=\min\left\{\epsilon_s+\epsilon_\eta,\log(1/\ell)\right\}. \] By Proposition~\ref{prop:kl_noise_radius} and a union bound, $\mathbb P\{D_{\mathrm{KL}}(\hat b\|p^\star)\le\rho\}\ge0.95$ for each batch, over both sampling and calibration randomness. Neither $p^\star$ nor the injected $\eta$ is supplied to the radius construction, and test performance is not used for tuning.

All 44,000 tested batches are empirically covered. The mean calibrated radius is 44.36 times the mean observed KL discrepancy, indicating substantial slack on this grid. This empirical coverage does not establish a simultaneous coverage guarantee.

For each observed target histogram $\hat b$, we consider \[ V(\rho)=\min_{q\in\Delta_5} OT_C(a,q) \quad\text{subject to}\quad D_{\mathrm{KL}}(\hat b\|q)\le\rho. \] Before generating the batches, we fix the decision tolerance at \[ h=0.1\,\operatorname{median}_{i\ne j} C_{ij}. \]

% Requires \usepackage{algorithm,algpseudocode}

Writing $\rho=\rho$, our task is to compare $V(\rho)$ with the threshold $h$. The most direct approach, Full Exact, solves the original KL-constrained OT problem for every batch.

To reduce computation, we consider two workflows: KL-only $\rightarrow$ Basic+ $\rightarrow$ Exact and KL-only $\rightarrow$ Basic+ $\rightarrow$ LV $\rightarrow$ Exact. In both workflows, only cases unresolved at one stage proceed to the next. The latter additionally applies LV after preliminary screening to reduce the number of cases requiring Exact refinement. We compare both workflows with Full Exact to assess their overall computational benefit, and compare the two workflows to isolate the additional benefit of LV beyond screening. Algorithm~\ref{alg:screening-lv-refinement} summarises both workflows; the LV stage is enabled only in the second workflow.

\begin{algorithm}[htbp]
\caption{Screening and refinement for threshold decisions}
\label{alg:screening-lv-refinement}
\begin{algorithmic}[1]
\Statex \textbf{Input:} Marginals $a,\hat b$, cost matrix $C$, KL radius $\rho$, threshold $h$, and whether to enable LV.
\Statex \textbf{Assumptions:} $K\geq2$, $a,\hat b\in\Delta_K$,
$C\in\mathbb R_+^{K\times K}$ with $C_{ii}=0$ for all $i$,
and $0\leq\rho<\infty$.
\Statex \textbf{Output:} Alarm, compatible explanation, or unresolved.
\Statex \textbf{Threshold rule for Basic+, LV, and Exact:} Return alarm if the lower bound exceeds $h$, or compatible explanation if the upper bound is at most $h$; otherwise continue.

\If{$D_{\mathrm{KL}}(\hat b\|a)\leq\rho$}
    \State \Return the threshold decision using $V(\rho)=0$.
\EndIf

\State Compute the Basic+ bounds $L_{\mathrm B},U_{\mathrm B}$.
\State Apply the threshold rule; return if decided.

\If{LV is enabled}
    \State Compute the LV bounds $L(\rho),U(\rho)$.
    \State Apply the threshold rule; return if decided.
\EndIf

\State Perform direct KL refinement with feasibility and primal--dual gap checks.
\If{the refinement passes the numerical checks}
    \State Apply the threshold rule to its checked bounds; return if decided.
\EndIf
\State \Return unresolved.
\end{algorithmic}
\end{algorithm}

The KL-only screen checks $D_{\mathrm{KL}}(\hat b\|a)\leq\rho$. When this holds, $q=a$ is feasible and $V(\rho)=0$, so the threshold decision can be made directly. Otherwise, the batch proceeds to Basic+.

Basic+ computes the balanced OT cost $W=OT_C(a,\hat b)$. Let $s_\rho=\sqrt{\rho/2}$. Pinsker's inequality gives $\operatorname{TV}(\hat b,q)\leq s_\rho$ for every KL-feasible $q$ \citep{canonne2023}. We therefore use
\[
L_{\mathrm B}
=
\max\left\{
0,\;
W-c_{\max}s_\rho,\;
c_{\min}\bigl[\operatorname{TV}(a,\hat b)-s_\rho\bigr]_+
\right\},
\qquad
U_{\mathrm B}=W,
\]
where $c_{\max}=\max_{i,j}C_{ij}$, $c_{\min}=\min_{i\ne j}C_{ij}$, $\operatorname{TV}(a,\hat b)=\tfrac12\|a-\hat b\|_1$, and $[x]_+=\max\{x,0\}$.

The two nontrivial terms in $L_{\mathrm B}$ account for a bound on the reduction in $W$ and the minimum cost of moving mass between classes, respectively. The upper bound $U_{\mathrm B}=W$ follows from the feasible choice $q=\hat b$. Numerically, we use the checked lower LP endpoint for $W$ in $L_{\mathrm B}$ and its checked upper endpoint in $U_{\mathrm B}$, together with conservative corrections. If these bounds do not determine the threshold decision, the batch proceeds to LV or directly to Exact, depending on the chosen workflow. A derivation of the KL-only and Basic+ screening rules is provided in Appendix~\ref{app:screening-bounds}.

The LV stage computes the interval $[L(\rho),U(\rho)]$ using the LP backend with the recentered LV outer approximation and the sharp LV inner approximation. If $L(\rho)>h$, it raises an alarm; if $U(\rho)\leq h$, it certifies the existence of a compatible explanation within the uncertainty set. Otherwise, the batch proceeds to Exact refinement.

For cases requiring Exact refinement, a direct constrained solve is performed using CLARABEL \citep{Clarabel_2024}, with feasibility and primal--dual gap checks. Its checked bounds are used with the same threshold rule as in Section~\ref{exp_valid}. Failed or inconclusive refinements remain in the unresolved count; none occurred in this experiment. A compatible explanation does not establish that the clean target distribution itself has OT cost at most $h$.

For timing, each method processes all $44{,}000$ test batches three times. In each repetition, the methods use the same batch order, and each method starts in a new process. Timings include model construction, screening, bound evaluation, refinement, and numerical checks; imports, input preparation, warmups, and I/O are excluded.

\begin{figure}[t]
    \centering
    \includegraphics[width=\textwidth]{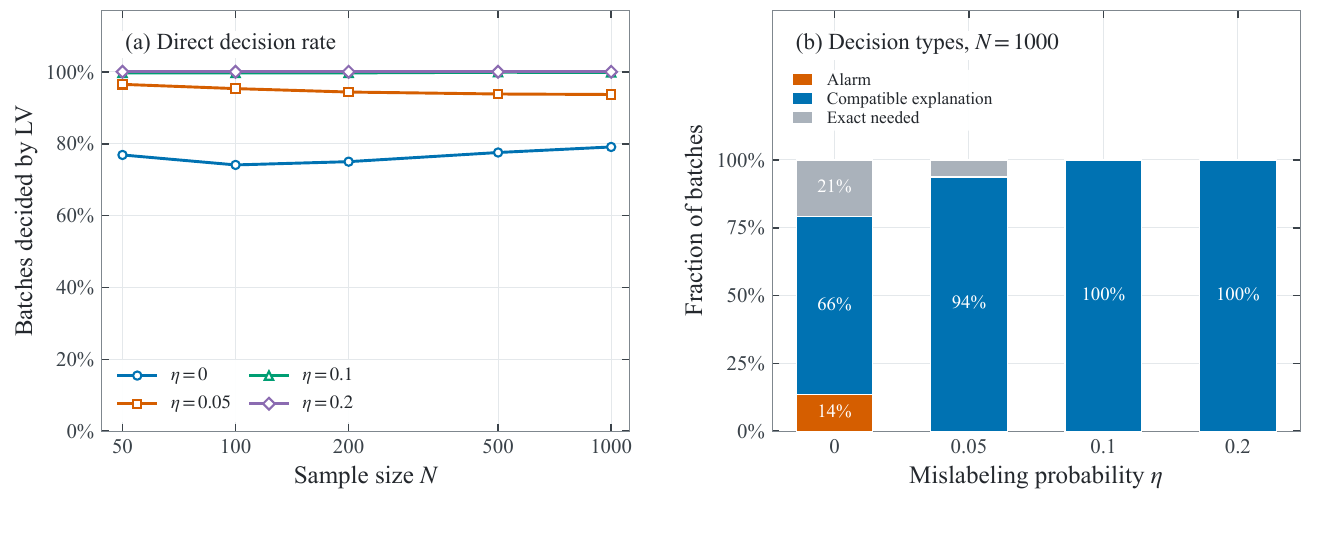}
    \caption{
        Standalone sharp LP-LV decisions.
        (a) Fraction resolved directly versus sample size.
        (b) Alarm, compatible-explanation, and unresolved proportions
        at $N=1000$.
        Each $(N,\eta)$ setting contains 22 target populations
        and 100 trials per population.
        Decisions precede preliminary screening and Exact refinement.
        All 44,000 cases are included; percentage labels are rounded.
    }
    \label{fig:cifar10_lv_decisions}
\end{figure}

Figure~\ref{fig:cifar10_lv_decisions} shows that standalone LV resolves most batches without exact refinement. Both refinement pipelines agree with Full Exact on every batch, with no observed false alarms. At the tested positive noise rates, Full Exact also raises no alarms, as the calibrated ambiguity sets admit low-cost explanations even for shifted populations.

After KL-only and Basic+ screening, LV resolves an additional
1,744 of the 3,680 remaining cases (47.39\%).
Relative to the same pipeline without LV, this reduces total runtime
by 19.11\% ($1.24\times$ speedup), with LV faster in all three
paired timing blocks (Table~\ref{tab:cifar10_runtime}).

\begin{table}[t]
    \centering
    \small
    \caption{
        End-to-end runtime and Exact calls over all 44,000 batches.
        Times are means $\pm$ sample standard deviations over three
        paired timing blocks.
        All procedures use identical observations, costs, KL budgets,
        and thresholds.
        Timing includes construction, screening, numerical certification,
        and Exact refinement; common input preparation is excluded.
        No calls failed or remained unresolved after refinement.
    }
    \label{tab:cifar10_runtime}
    \begin{tabular}{lrr}
        \hline
        Procedure & Total runtime (s) & Exact calls \\
        \hline
        Full Exact
        & $89.8689\pm2.5700$ & 44,000 \\
        KL-only$\rightarrow$ Basic+$\rightarrow$Exact
        & $9.8194\pm0.4063$ & 3,680 \\
        KL-only$\rightarrow$Basic+$\rightarrow$LV$\rightarrow$Exact
        & $7.9431\pm0.2834$ & 1,936 \\
        \hline
    \end{tabular}
\end{table}

\subsubsection{CIFAR-10N: Certification under Human Label Noise}

We extend the controlled experiment to CIFAR-10N \citep{wei2022learning}, using three human annotation variants across all ten classes. Each image has three human-provided labels: \emph{Aggregate} combines them by majority voting with random tie-breaking; \emph{Random~1} uses the first submitted label for each image; and \emph{Worst} randomly selects an incorrect label whenever one is available, otherwise retaining the clean label. 

\begin{figure}[htbp!]
    \centering
    \includegraphics[width=\textwidth]
    {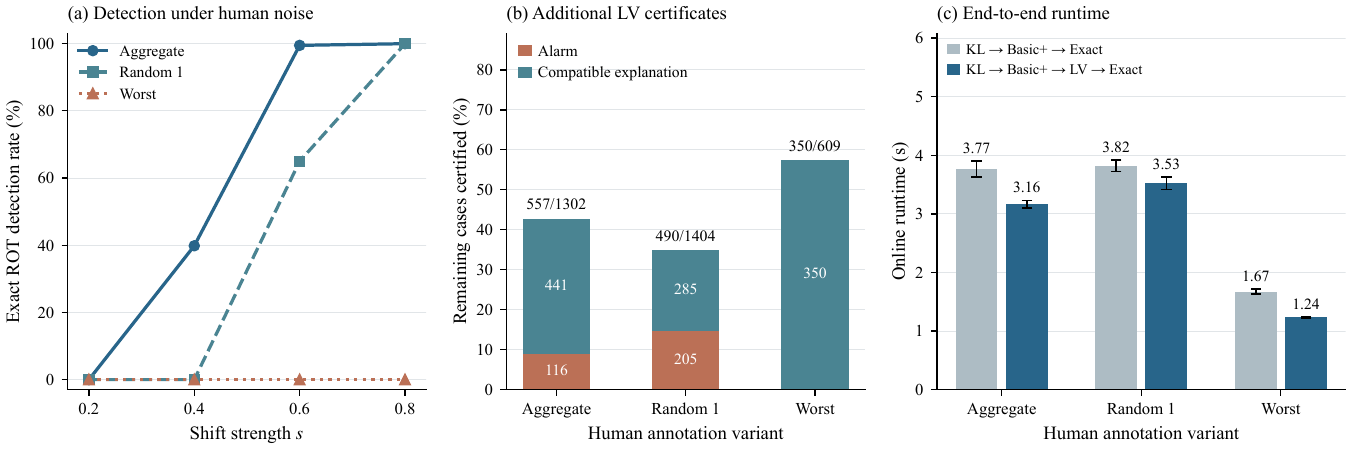}
    \caption{CIFAR-10N validation under the prescribed KL budgets,
    using Aggregate, Random~1 and Worst human annotations
    on the same image batches.
    (a) Empirical Exact ROT detection rate versus shift strength $s$,
    measured as the percentage of clean-shifted batches for which
    Exact ROT raises an alarm.
    (b) Additional LV alarm and compatible-explanation certificates,
    as percentages of the cases unresolved by KL-only and Basic+;
    labels above bars show certified/remaining counts.
    (c) Total online runtime for the two explicitly labeled refinement
    pipelines, averaged over five paired timing blocks of
    3,660 cases per annotation variant.
    Error bars are 95\% $t$ intervals for block-to-block timing
    variability. LV uses the sharp inner approximation and recentered
    outer approximation. Each stage runs only on cases unresolved
    by preceding stages.}
    \label{fig:cifar10n_human_validation}
\end{figure}

We use uniform reference weights $a=(0.1,\ldots,0.1)$ and the same frozen encoder and normalized-centroid cost definition as above. The 50,000 CIFAR-10N training images are stratified by clean class into disjoint calibration, validation, and test pools of 10,000, 10,000, and 30,000 images, respectively (1,000, 1,000, and 3,000 per class). The 10,000 official CIFAR-10 test images are used to construct the reference centroids. Starting from $a$, we move probability mass of $0.02$, $0.04$, $0.06$, or $0.08$ along each of five directed class pairs: airplane to bird, automobile to truck, cat to dog, deer to horse, and frog to ship. All other class proportions remain $0.1$, giving 20 pair-transfer compositions. We also form vertex mixtures by selecting each of the ten classes in turn and assigning it proportion $0.1+0.9s$, while assigning each of the other nine classes proportion $0.1(1-s)$, with $s\in\{0.2,0.4,0.6,0.8\}$. This gives 40 vertex mixtures. Together with the unchanged uniform composition $a$, these yield 61 clean compositions. The three variants share 3,660 image batches from 61 controlled clean compositions, $N\in\{100,500,1000\}$ and 20 trials. Images are sampled without replacement within each batch at fixed clean class counts; batches may reuse images. The labels are human annotations, while the controlled compositions make the distribution shifts semi-synthetic. Figure~\ref{fig:cifar10n_human_validation}(a) uses only the 40 vertex mixtures, with $s$ denoting their shift strength, whereas the aggregate results use all 61 compositions.

Reference, calibration, validation and test images are disjoint. We fix $h=0.0113914$ at the pooled 95th percentile of independent clean null validation OT costs. Let $\hat b_{\mathrm{cal}}$ and $q_{\mathrm{cal}}^{\mathrm{clean}}$ denote the noisy-label and clean-label histograms of the same calibration batch. For each annotation variant and $N$, the KL radius is set to the pooled 95th percentile of $D_{\mathrm{KL}}(\hat b_{\mathrm{cal}} \|q_{\mathrm{cal}}^{\mathrm{clean}})$ over 2,440 calibration batches, fixed before testing. This empirical calibration does not establish the preceding theorem's finite-sample confidence guarantee. The optimization and decision rule are as above, with $q\in\Delta_{10}$.

We compare LV with the same \emph{KL-only} and \emph{Basic+} screens used in the controlled CIFAR-10 experiment, applying the same decision rule and refining unresolved batches with Exact. The \emph{Exact ROT detection rate} is the fraction of batches satisfying $OT_C(a,q^{\mathrm{clean}})>h$ for which the exact constrained value also exceeds $h$.

Figure~\ref{fig:cifar10n_human_validation} shows that LV resolves additional cases beyond elementary screening and reduces mean runtime across all three annotation variants. All final decisions agree with Full Exact, with no observed false alarms. Under Worst annotations, the additional LV certificates identify compatible explanations even for shifted batches, while Full Exact detects no shifts in these tests.

Table~\ref{tab:review827-cifar-coverage} summarizes coverage of clean target-batch histograms across all 549 composition--sample-size--variant settings.
Pooled coverage is close to $95\%$, but some settings have 0/20 covered batches.
Test clean labels are used only for evaluation; these checks concern batch histograms rather than population marginals. Pooled empirical coverage does not imply composition-wise coverage, and the symmetric-noise coverage guarantee is not claimed here. The inference from an LV alarm to clean-batch shift additionally requires coverage of the clean histogram.

\begin{table}[htbp!]
    \centering
    \small
    \caption{Empirical coverage on CIFAR-10N, evaluated against
    the clean-label histogram of the same target batch.
    Each variant includes 183 composition--sample-size settings
    with 20 trials each.
    The final column counts settings with 0/20 covered trials.}
    \label{tab:review827-cifar-coverage}
    \begin{tabular}{lcc}
        \hline
        Variant & Pooled coverage & Zero-coverage settings \\
        \hline
        Aggregate & $3495/3660$ (95.49\%) & $2/183$ \\
        Random~1  & $3481/3660$ (95.11\%) & $4/183$ \\
        Worst     & $3454/3660$ (94.37\%) & $5/183$ \\
        \hline
    \end{tabular}
\end{table}

\FloatBarrier
\section{Conclusion}\label{concl}
In this work, we constructed inner and outer approximations of the KL ambiguity set using LV distortion balls for finite categorical marginal distributions. We also reformulated the surrogate robust optimal transport problems induced by these approximations as standard balanced OT problems. The resulting surrogate problems yield computable certified lower and upper bounds on the KL-constrained ROT objective. We further provided a finite-sample calibration of the KL radius that accounts for sampling uncertainty and allows an additive correction for label corruption under the stated assumptions.

Our results show that the KL-constrained ROT problem can be solved through certified value bounds while preserving an explicit characterization of marginal uncertainty. From a computational perspective, the proposed method reduces the LV surrogate problems to standard OT subproblems. The synthetic experiments support numerical interval validity across different geometries and nominal weights, and illustrate how the uncertainty level affects interval width. Our numerical experiments on CIFAR-10 and CIFAR-10N further demonstrate that the resulting certificates provide additional runtime savings beyond elementary screening while retaining the decisions of the original KL-constrained problem after refinement.

Despite these results, the proposed framework has some limitations. The positive lower bound assumption in the KL radius calibration may be restrictive in practice, particularly for distributions with rare categories. Moreover, the outer LV approximation may introduce considerable conservatism depending on the nominal distributions, potentially becoming less informative as the number of categories increases.

A natural direction for future work is to extend the proposed framework beyond KL divergence to broader divergence families, such as $\chi^2$ and R\'enyi divergences. Another direction is to investigate the construction of inner and outer LV approximations of KL balls for continuous distributions. It would also be interesting to explore applications in generative modeling, where the proposed framework may offer a robust and interpretable means of controlling distributional uncertainty.

\acks{Zihan Yu is supported by the Dean’s Doctoral Scholarship from the Faculty of Science and Engineering at The University of Manchester. Mengqi Chen is supported by the Warwick Statistics Centre for Doctoral Training and acknowledges funding from the University of Warwick. Samuel Kaski is supported by EU funding ERC ODD-ML 101201120 and the UKRI Turing AI World-Leading Researcher Fellowship (EP/W002973/1). Michele acknowledges support from the Prob\_AI Hub and the London Mathematical Society. ChatGPT (GPT-6.2, OpenAI) was used to assist with proofreading, improving the clarity and presentation of the manuscript, preparing Figure~\ref{fig:framework_overview}, and developing the experimental code. The authors reviewed and verified all AI-assisted content and code and take full responsibility for the manuscript and its results.}

\bibliography{references}

\newpage
\appendix
\section{Proofs}
\label{appendix-proof}

\subsection{Proof of Proposition \ref{prop:kl_noise_radius}}
\label{prf:kl_noise_radius}
\begin{proof}
For the observation marginal $s^\star$,
\citet[Theorem~I.2]{9097208} gives, for every fixed
$\varepsilon>(K-1)/N$,
\begin{equation*}
\label{eq:kl_sampling_tail}
    \mathbb P\left\{
        D_{\mathrm{KL}}(\hat p\|s^\star)\geq\varepsilon
    \right\}
    \leq
    \exp\left[
        -N\varepsilon+(K-1)
        +(K-1)\log\left(
            \frac{N\varepsilon}{K-1}
        \right)
    \right].
\end{equation*}
By the definition of $\epsilon_s$ in
\eqref{eq:kl_sampling_radius}, this gives
\begin{equation}
\label{eq:kl_sampling_coverage}
    \mathbb P\left\{
        D_{\mathrm{KL}}(\hat p\|s^\star)\leq\epsilon_s
    \right\}
    \geq1-\delta_s.
\end{equation}

For the noise contribution,
\[
    \frac{s_i^\star}{p_i^\star}
    =
    1+\frac{\eta}{K-1}
        \left(\frac{1}{p_i^\star}-K\right).
\]
If $p_i^\star<1/K$, this ratio is increasing in $\eta$ and decreasing in $p_i^\star$, and is therefore bounded above by
$r_+$. If $p_i^\star\geq1/K$, the ratio is at most $1\leq r_+$. Hence
\[
    \frac{s_i^\star}{p_i^\star}
    \leq r_+,
    \qquad i=1,\ldots,K.
\]

On the sampling event in \eqref{eq:kl_sampling_coverage},
\begin{align*}
    D_{\mathrm{KL}}(\hat p\|p^\star)
    &=
    D_{\mathrm{KL}}(\hat p\|s^\star)
    +
    \sum_{i=1}^K
        \hat p_i
        \log\frac{s_i^\star}{p_i^\star}\\
    &\leq
    \epsilon_s+\log r_+
    =
    \epsilon_{\mathrm{joint}}.
\end{align*}
Since the sampling event occurs with probability at least $1-\delta_s\geq1-\delta$, the stated coverage follows.

Finally, $p_i^\star\geq\ell$ implies
\[
    D_{\mathrm{KL}}(\hat p\|p^\star)
    \leq
    \log(1/\ell),
\]
which yields the tightened radius in
\eqref{eq:kl_noise_radius_tightened}.
\end{proof}

\subsection{Proof of Theorem \ref{thm:inner-ball}}
\label{prf:thm-1}
\begin{proof}
Choose any $Q\in B_{\mathrm{LV}}^\epsilon(P_0)$. Then, by the definition of LV distortion and the characterization of the lower probability of an $\epsilon$-contaminated credal set
\citep[Example 3]{wasserman}, \citep[Lemma 3.1]{caprio2025optimal},
we have
\[
Q(A)\ge (1-\epsilon)P_0(A),
\qquad \forall A\in\mathcal F.
\]

For $\epsilon\in[0,1)$, this implies $P_0\ll Q$. Therefore, the Radon--Nikodym derivative $\frac{dP_0}{dQ}$ exists. Moreover, since
\[
(1-\epsilon)P_0\le Q,
\]
we have
\[
\frac{dP_0}{dQ}\le \frac{1}{1-\epsilon},
\qquad Q\text{-a.s.}
\]
Since $P_0\ll Q$, it follows that
\[
D_{\mathrm{KL}}(P_0\|Q)
=
\int_{\Omega}
\log\left(\frac{dP_0}{dQ}\right)\,dP_0
\le
-\log(1-\epsilon).
\]
Thus,
\[
Q\in B_{\mathrm{KL}}^{\rho}(P_0),
\qquad
\rho=-\log(1-\epsilon).
\]
\end{proof}

\subsection{Proof of Proposition \ref{prop:tight_inner_radius}}
\label{prf:tight_inner_radius}
\begin{proof}
The LV ball admits the representation
\[
B_{\mathrm{LV}}^\epsilon(a)
= (1-\epsilon)a+\epsilon\Delta_K
= \operatorname{conv}\left\{q^{(1)},\ldots,q^{(K)}\right\},
\qquad
q^{(j)} = (1-\epsilon)a+\epsilon e_j,
\]
where $e_j$ is the $j$-th standard basis vector. Since $D_{\mathrm{KL}}(a\|\cdot)$ is convex, its maximum over this simplex is attained at a vertex.

For fixed $\epsilon \in (0,1)$, define
\[
h_\epsilon(t) =
\begin{cases}
-(1-t)\log(1-\epsilon)
-t\log\left(1-\epsilon+\dfrac{\epsilon}{t}\right),
& 0<t\leq1,\\[2mm]
-\log(1-\epsilon),
& t=0.
\end{cases}
\]
Direct calculation, using the convention for zero coordinates, gives
\[
D_{\mathrm{KL}}\bigl(a\|q^{(j)}\bigr)
= h_\epsilon(a_j).
\]
The function $h_\epsilon$ is continuous on $[0,1]$. For $t\in(0,1)$, writing $x=\epsilon/[t(1-\epsilon)]>0$, we obtain
\[
h_\epsilon'(t)
= -\log(1+x)+\frac{x}{1+x}<0.
\]
Thus, $h_\epsilon$ is strictly decreasing on $[0,1]$, and the largest vertex value corresponds to $a_j=m$, yielding
\[
\max_{q \in B_{\mathrm{LV}}^\epsilon(a)}
D_{\mathrm{KL}}(a\|q)
= h_\epsilon(m)
= H_m(\epsilon).
\]
In particular, when $m=0$, any vertex indexed by $a_j=0$ attains the value $-\log(1-\epsilon)$. The same maximum identity holds at $\epsilon=0$, since the LV ball then reduces to $\{a\}$.

Furthermore, $H_m(0)=0$, $H_m(\epsilon)\to\infty$ as $\epsilon\uparrow1$, and
\[
H_m'(\epsilon)
= \frac{(1-m)\epsilon}
{(1-\epsilon)\bigl(m+(1-m)\epsilon\bigr)}
>0,
\qquad 0<\epsilon<1.
\]
This derivative formula also holds for $m=0$, where it simplifies to $1/(1-\epsilon)$. Therefore, $H_m(\epsilon)=\rho$ has a unique solution in $[0,1)$. When $m=0$, solving this equation gives
\[
\epsilon_{\mathrm{in}}^\star
=1-\exp\bigl(-\rho\bigr).
\]
The exact maximum established above shows that the inner inclusion holds precisely when $\epsilon\leq\epsilon_{\mathrm{in}}^\star$. In particular, every larger radius in $[0,1)$ contains a vertex whose KL divergence exceeds $\rho$, proving maximality.
\end{proof}

\subsection{Proof of Theorem \ref{thm:outer-approx-iff-finite-support}}
\label{prf:thm-2}

Before proving our Theorem \ref{thm:outer-approx-iff-finite-support}, we need to derive and show two important lemmas.

\begin{lemma}[Finitely many atoms]
\label{lem:atomic-structure}
For a probability measure $P_0$ on $(\Omega,\mathcal F)$ and $m>0$, the
following are equivalent:
\begin{enumerate}[label=(\roman*)]
\item $P_0(A)>0\implies P_0(A)\ge m$ for all $A\in\mathcal F$;
\item there exist $k\le 1/m$ and pairwise disjoint $P_0$-atoms
      $A_1,\dots,A_k\in\mathcal F$ with $P_0\bigl(\bigcup_i A_i\bigr)=1$
      and $P_0(A_i)\ge m$ for every $i$.
\end{enumerate}
\end{lemma}

\begin{proof}
(ii) $\Rightarrow$ (i). Since $P_0(\bigcup_i A_i)=1$, for any $A\in\mathcal F$ we have $P_0(A)=\sum_{i=1}^k P_0(A\cap A_i)$, and each summand lies in $\{0,P_0(A_i)\}$ because $A_i$ is an atom. If $P_0(A)>0$, at least one summand equals $P_0(A_i)\ge m$.

(i) $\Rightarrow$ (ii). Consider finite measurable partitions $\Omega=\bigsqcup_{j=1}^{n}B_j$ with $P_0(B_j)>0$ for every $j$. For any such partition, $1=\sum_j P_0(B_j)\ge nm$ by (i), so $n\le 1/m$; since the partition $\{\Omega\}$ is of this form, we may pick one, say $\{A_1,\dots,A_k\}$, with $k$ maximal. If some $A_i$ were not an atom, there would exist a measurable $B\subseteq A_i$ with $0<P_0(B)<P_0(A_i)$, and splitting $A_i$ into $B$ and $A_i\setminus B$ would give such a partition with $k+1$ parts, a contradiction. Hence every $A_i$ is a $P_0$-atom, and $P_0(A_i)\ge m$ by (i).
\end{proof}

\begin{lemma}[Radon-Nikodym characterisation of LV]
\label{lem:Radon-Nikodym-LV}

Let $(\Omega,\mathcal{F})$ be a measurable space, and let P and Q be probability measures on $(\Omega,\mathcal{F})$. Let $Q=Q^{a}+Q^{s}$ be the Lebesgue decomposition of Q with respect to P, i.e. $Q^{a}\ll P$ and $Q^{s}\perp P$. Let $g\coloneqq \frac{\text{d}Q^{a}}{\text{d}P}$ be the Radon-Nikodym derivative. Then,
\begin{equation*}
D_{\mathrm{LV}}(Q,P) = 1 - \essinf_{P}g.
\end{equation*}

In particular, if P and Q admit densities p and q with respect to the Lebesgue measure $\lambda$ and $Q\ll P$, then 
\begin{equation*}
D_{\mathrm{LV}}(Q,P) = 1 -{\essinf_{\omega:p(\omega)>0}}\frac{q(\omega)}{p(\omega)}. 
\end{equation*}
\end{lemma}

\begin{proof}
The result follows directly from  \citet[Lemma D.3]{chen2026bulk}.
\end{proof}

We are now ready for the proof of our main result.

\begin{proof}
\emph{(i) $\Rightarrow$ (ii).}
We argue by contrapositive.
Assume that (ii) fails, i.e., for every $m>0$ there exists a measurable set $A\in\mathcal F$ such that
\[
0<P_0(A)<m.
\]
We will show that no function $f$ as in Definition~\ref{def:outer-approx-property} can exist.

Fix any $\alpha\in(0,1)$ and, for any measurable set $A$ with $0<P_0(A)<1$, define a probability measure $Q$ by
\[
\frac{\mathrm dQ}{\mathrm dP_0}(\omega)
\coloneqq
h(\omega)
=
\begin{cases}
\alpha, & \omega\in A,\\[0.4em]
\displaystyle \frac{1-\alpha P_0(A)}{1-P_0(A)}, & \omega\in A^c.
\end{cases}
\]
Since
\[
\int h \,\mathrm dP_0
=
\alpha P_0(A)
+
\frac{1-\alpha P_0(A)}{1-P_0(A)}(1-P_0(A))
=1,
\]
$Q$ is indeed a probability measure and $Q\ll P_0$.

The density $h$ takes only the two values
\[
h_A=\alpha\in(0,1),
\qquad
h_{A^c}=\frac{1-\alpha P_0(A)}{1-P_0(A)}>1.
\]
Hence, by Lemma~\ref{lem:Radon-Nikodym-LV},
\[
D_{\mathrm{LV}}(Q,P_0)
=
1-\operatorname*{ess inf}_{P_0} h
=
1-\alpha.
\]
In particular, this value is independent of the choice of $A$.

On the other hand,
\[
D_{\mathrm{KL}}(P_0\|Q)
=
\int \log\frac{\mathrm dP_0}{\mathrm dQ} \mathrm dP_0
=
\int \log\frac{1}{h} \mathrm dP_0
=
P_0(A)\log\frac{1}{\alpha}
+
(1-P_0(A))
\log\frac{1-P_0(A)}{1-\alpha P_0(A)}.
\]
The second term is nonpositive, because
\[
\frac{1-P_0(A)}{1-\alpha P_0(A)}\le 1
\quad\Longleftrightarrow\quad
1-P_0(A)\le 1-\alpha P_0(A),
\]
which holds since $\alpha<1$ and $P_0(A)>0$. Therefore,
\[
D_{\mathrm{KL}}(P_0\|Q)
\le
P_0(A)\log\frac{1}{\alpha}.
\]

Now, since (ii) fails, for each $n\in\mathbb N$ we can choose a measurable set $A_n$ such that
\[
0<P_0(A_n)<\frac1n.
\]
Let $P_n$ be the probability measure associated with $A_n$ and the same fixed $\alpha\in(0,1)$. Then
\[
D_{\mathrm{KL}}(P_0\|P_n)
\le
P_0(A_n)\log\frac1\alpha
\le
\frac1n\log\frac1\alpha
\xrightarrow[n\to\infty]{} 0,
\]
whereas
\[
D_{\mathrm{LV}}(P_n,P_0)=1-\alpha
\qquad\text{for all } n.
\]

Suppose, for contradiction, that there exists a function $f$ as in Definition~\ref{def:outer-approx-property}. Set
\[
\epsilon_n'\coloneqq D_{\mathrm{KL}}(P_0\|P_n).
\]
Then $\epsilon_n'\to 0$, and by the assumed outer approximation property,
\[
D_{\mathrm{LV}}(P_n,P_0)\le f(\epsilon_n')
\qquad\text{for all }n.
\]
But Definition~\ref{def:outer-approx-property} requires
\[
\lim_{x\downarrow 0} f(x)=0,
\]
so in particular
\[
f(\epsilon_n')\xrightarrow[n\to\infty]{} 0.
\]
Therefore,
\[
D_{\mathrm{LV}}(P_n,P_0)\xrightarrow[n\to\infty]{} 0,
\]
contradicting the fact that
\[
D_{\mathrm{LV}}(P_n,P_0)=1-\alpha>0
\qquad\text{for all }n.
\]
Hence no such function $f$ can exist, and (i) fails.

\emph{(ii) $\Rightarrow$ (i).}
Assume that there exists $m>0$ such that
\[
P_0(A)>0
\quad\Longrightarrow\quad
P_0(A)\ge m
\qquad
\text{for every }A\in\mathcal F.
\]

Let $P$ be any probability measure on $(\Omega,\mathcal F)$. For every $A\in\mathcal F$ with $P_0(A)>0$, condition (ii) gives
\[
P_0(A)\ge m.
\]
Hence
\[
\frac{P_0(A)-P(A)}{P_0(A)}
\le
\frac{|P_0(A)-P(A)|}{m}.
\]
Taking the supremum over all $A$ with $P_0(A)>0$, we obtain
\[
D_{\mathrm{LV}}(P,P_0)
\le
\frac{1}{m}
\sup_{A\in\mathcal F}|P_0(A)-P(A)|
=
\frac{1}{m}D_{\mathrm{TV}}(P_0,P).
\]

By Pinsker's inequality \citep{canonne2023},
\[
D_{\mathrm{TV}}(P_0,P)
\le
\sqrt{\frac12 D_{\mathrm{KL}}(P_0\|P)}.
\]
Therefore,
\[
D_{\mathrm{LV}}(P,P_0)
\le
\frac{1}{m}
\sqrt{\frac12 D_{\mathrm{KL}}(P_0\|P)}.
\]

Consequently, if
\[
D_{\mathrm{KL}}(P_0\|P)\le\rho,
\]
then
\[
D_{\mathrm{LV}}(P,P_0)
\le
\frac{1}{m}\sqrt{\frac{\rho}{2}}.
\]

To obtain an upper bound that is strictly less than $1$ for every finite $\rho\ge 0$, let $A\in\mathcal F$ be such that $a\coloneqq P_0(A)>0$, and write $b\coloneqq P(A)$. By condition (ii), we have $a\ge m$.

If $b\ge a$, then $(a-b)/a\le 0$. Otherwise, if $b<a$, the finiteness of $D_{\mathrm{KL}}(P_0\|P)$ implies that $b>0$. By the data processing inequality for the KL divergence,
\[
\begin{aligned}
D_{\mathrm{KL}}(P_0\|P)
&\ge a\log\frac{a}{b}+(1-a)\log\frac{1-a}{1-b}\\
&\ge a\log\frac{a}{b}+(1-a)\log(1-a)\\
&\ge m\log\frac{a}{b}-\log 2,
\end{aligned}
\]
where we use the convention $0\log 0=0$.

Since $D_{\mathrm{KL}}(P_0\|P)\le\rho$, it follows that
\[
\frac{b}{a}\ge\exp\left(-\frac{\rho+\log 2}{m}\right).
\]
Consequently,
\[
\frac{P_0(A)-P(A)}{P_0(A)}\le 1-\exp\left(-\frac{\rho+\log 2}{m}\right).
\]
This inequality also holds when $b\ge a$. Taking the supremum over all $A\in\mathcal F$ with $P_0(A)>0$, we obtain
\[
D_{\mathrm{LV}}(P,P_0)\le 1-\exp\left(-\frac{\rho+\log 2}{m}\right).
\]

Combining this bound with the preceding Pinsker bound, we may take
\[
f(\rho)\coloneqq\min\left\{\frac{1}{m}\sqrt{\frac{\rho}{2}},\,1-\exp\left(-\frac{\rho+\log 2}{m}\right)\right\}.
\]
Then $f$ is nondecreasing, $f(0)=0$, and
\[
\lim_{\rho\downarrow0}f(\rho)=0.
\]
Moreover, for every finite $\rho\ge0$,
\[
0\le f(\rho)\le 1-\exp\left(-\frac{\rho+\log 2}{m}\right)<1.
\]
Thus $P_0$ admits a fixed-center KL-to-LV outer approximation over all probability measures in the sense of Definition~\ref{def:outer-approx-property}.
\end{proof}

\subsection{Proof of Proposition~\ref{prop:recenter-existence-optimality}}
\label{app:recenter-proof}

\begin{proof}
The key observation is that an LV ball is characterized by coordinatewise lower bounds:
\[
\mathcal B_{\mathrm{LV}}^\eta(V)
=
\left\{
    P\in\Delta_K:
    p_i\geq(1-\eta)v_i
    \text{ for every }i
\right\},
\qquad
V=(v_i)\in\Delta_K,\quad \eta\in[0,1].
\]
Therefore, the smallest LV ball enclosure is determined by the largest coordinatewise lower bounds that hold throughout the KL ball. These lower bounds need not be attained simultaneously by the same distribution.

\emph{Step 1: Compute the exact coordinatewise lower bounds.}
For each $i$, we first determine the smallest possible value of $p_i$ over the KL ball:
\[
    \ell_i
    :=
    \min_{P\in\mathcal B_{\mathrm{KL}}^{\rho}(P_0)} p_i.
\]
Fix $i$ and write $a=p_{0,i}\in(0,1)$. We first consider the case $0<a<1$. Since only the $i$th coordinate is relevant, we group coordinate $i$ against all remaining coordinates. By the log-sum inequality,
\[
\begin{aligned}
    D_{\mathrm{KL}}(P_0\|P)
    &=
    a\log\frac{a}{p_i}
    +
    \sum_{j\neq i}
    p_{0,j}\log\frac{p_{0,j}}{p_j}
    \\
    &\geq
    a\log\frac{a}{p_i}
    +
    (1-a)\log\frac{1-a}{1-p_i}
    \\
    &=
    d_{\mathrm{Ber}}(a\|p_i).
\end{aligned}
\]
Therefore, every $P\in\mathcal B_{\mathrm{KL}}^{\rho}(P_0)$ must satisfy
\[
    d_{\mathrm{Ber}}(a\|p_i)\leq\rho.
\]

To find the smallest admissible value of $p_i$, it is enough to consider $p_i\in(0,a]$. On this interval, the function $x\mapsto d_{\mathrm{Ber}}(a\|x)$ is continuous and strictly decreasing, from $+\infty$ to $0$. Hence there is a unique $x_i\in(0,a]$ such that
\[
    d_{\mathrm{Ber}}(a\|x_i)=\rho.
\]
It follows that every distribution in the KL ball satisfies $p_i\geq x_i$.

To show that this bound is attained, define $P^{(i)}$ by
\[
    p_i^{(i)}=x_i,\qquad
    p_j^{(i)}=\frac{1-x_i}{1-a}p_{0,j},
    \quad j\neq i.
\]
These coordinates sum to one, since
\[
    \sum_{j=1}^K p_j^{(i)}
    =x_i+\frac{1-x_i}{1-a}(1-a)=1.
\]
Moreover,
\[
\begin{aligned}
    D_{\mathrm{KL}}(P_0\|P^{(i)})
    &=
    a\log\frac{a}{x_i}
    +(1-a)\log\frac{1-a}{1-x_i}\\
    &=
    d_{\mathrm{Ber}}(a\|x_i)
    =\rho.
\end{aligned}
\]
Thus $P^{(i)}$ belongs to the KL ball and attains $p_i^{(i)}=x_i$. Therefore, $\ell_i=x_i$.

For the boundary cases, if $a=0$, then $\ell_i=0$, attained by $P=P_0$. If $a=1$, then $D_{\mathrm{KL}}(P_0\|P)=-\log p_i$, so $p_i\geq e^{-\rho}$. Since $K\geq2$, this bound is attained by assigning $p_i=e^{-\rho}$ and the remaining mass to any other coordinate. Thus, $\ell_i=e^{-\rho}$.

\emph{Step 2: Construct the enclosing ball and prove optimality.} Since $0\leq\ell_i\leq p_{0,i}$ for every $i$, and at least one $\ell_i$ is strictly positive for finite $\rho$, we have $0<s\leq1$. Hence the center and radius in \eqref{eq:recenter_parameters} are well-defined, and
\[
    (1-\epsilon^{\mathrm{rec}})
    P^{\mathrm{rec}}_0(\{\omega_i\})
    =
    \ell_i.
    \qquad\text{for every }i.
\]
By the LV-ball characterization above,
\[
    \mathcal B_{\mathrm{LV}}^{\epsilon^{\mathrm{rec}}}
        (P^{\mathrm{rec}}_0)
    =
    \left\{
        P\in\Delta_K:
        p_i\geq\ell_i
        \text{ for every }i
    \right\}.
\]
Since $\ell_i$ is the minimum possible value of the $i$th coordinate over the KL ball, it follows immediately that
\[
    \mathcal B_{\mathrm{KL}}^{\rho}(P_0)
    \subseteq
    \mathcal B_{\mathrm{LV}}^{\epsilon^{\mathrm{rec}}}
        (P^{\mathrm{rec}}_0).
\]

Now consider any LV ball
$\mathcal B_{\mathrm{LV}}^\eta(V)$
that contains
$\mathcal B_{\mathrm{KL}}^{\rho}(P_0)$. Its coordinatewise lower bounds must satisfy
\[
    (1-\eta)v_i
    \leq
    \min_{P\in\mathcal B_{\mathrm{KL}}^{\rho}(P_0)}p_i
    =
    \ell_i
    \qquad\text{for every }i.
\]
Therefore,
\[
    \left\{
        P\in\Delta_K:
        p_i\geq\ell_i
        \text{ for every }i
    \right\}
    \subseteq
    \mathcal B_{\mathrm{LV}}^\eta(V).
\]
Thus every enclosing LV ball contains $\mathcal B_{\mathrm{LV}}^{\epsilon^{\mathrm{rec}}} (P^{\mathrm{rec}}_0)$, which proves minimum-set optimality. When $m=\min_i p_{0,i}>0$, the sharp fixed-center LV ball is also such an enclosure, which yields the additional inclusion stated in the proposition.

Summing the inequalities $(1-\eta)v_i\leq\ell_i$ over $i$ and using $\sum_i v_i=1$ gives
\[
    1-\eta
    \leq
    \sum_{i=1}^{K}\ell_i
    =
    s.
\]
Hence
\[
    \eta
    \geq
    1-s
    =
    \epsilon^{\mathrm{rec}},
\]
which proves minimum-radius optimality.

\emph{Step 3: Verify the small-budget behavior.}
As $\rho$ increases, the KL ball expands, so each $\ell_i$ is nonincreasing and therefore $\epsilon^{\mathrm{rec}}=1-\sum_i\ell_i$ is nondecreasing.

From \eqref{eq:recenter_binary_kl},
\[
    \ell_i(0)=p_{0,i},
    \qquad
    \ell_i(\rho)\to p_{0,i}
    \quad\text{as }\rho\downarrow0.
\]
Since there are finitely many coordinates,
\[
    s=\sum_{i=1}^K \ell_i \to 1.
\]
Consequently,
\[
    \epsilon^{\mathrm{rec}}(0)=0,
    \qquad
    \epsilon^{\mathrm{rec}}\to0,
    \qquad
    P^{\mathrm{rec}}_0\to P_0,
\]
as $\rho\downarrow0$.
\end{proof}

\subsection{Proof of Proposition \ref{prop:augmented_lv_ot}}
\label{prf:aguOT}
\begin{proof}
Throughout, write
\[
a=(1-\epsilon_P)\hat p,
\qquad
b=(1-\epsilon_Q)\hat q.
\]
The idea is to interpret the excess marginal masses \(p-a\) and \(q-b\) of a feasible plan \(\pi\) for \eqref{eq:finite-crot-lp} as source and target contamination, respectively. The two virtual states of the augmented problem act as anonymous placeholders for these contaminating masses: since the location of the contamination is itself optimized over, each unit of contaminating mass is billed at the best price it could possibly attain, namely \((\underline c_X)_i\) for mass leaving \(x_i\) toward an arbitrary target, \((\underline c_Y)_j\) for mass arriving at \(y_j\) from an arbitrary source, and \(\underline c\) for mass whose endpoints are both arbitrary. We prove the identity \eqref{eq:augmented-crot-representation} by establishing the two inequalities separately.

\medskip
\noindent
\textbf{Step 1:
\(\operatorname{CROT}_{c}^{\epsilon_P,\epsilon_Q}(\hat p,\hat q)
\leq
\operatorname{OT}_{\widetilde C}
(\widetilde p_{\epsilon_P},\widetilde q_{\epsilon_Q})\).}
Take any feasible augmented plan
\[
\widetilde\pi=
\begin{pmatrix}
A & u\\
v^\top & w
\end{pmatrix}
\in
\Gamma(\widetilde p_{\epsilon_P},\widetilde q_{\epsilon_Q}),
\]
where \(A\in\mathbb R_+^{n\times m}\) collects the transport between real states, \(u\in\mathbb R_+^{n}\) the mass sent from real sources to the virtual target, \(v\in\mathbb R_+^{m}\) the mass sent from the virtual source to real targets, and \(w\geq0\) the virtual-to-virtual mass. 

We realize the virtual mass on the original state space at the cheapest admissible locations: choose
\(j_i\in\arg\min_{j} C_{ij}\) for each \(i\),
\(i_j\in\arg\min_{i} C_{ij}\) for each \(j\), and
\((i_0,j_0)\in\arg\min_{i,j}C_{ij}\), and define \(\pi\) entrywise by
\[
\pi_{ij}
\coloneqq
A_{ij}
+u_i\,\mathbf 1\{j=j_i\}
+v_j\,\mathbf 1\{i=i_j\}
+w\,\mathbf 1\{(i,j)=(i_0,j_0)\}.
\]
In words: the mass \(u_i\) that \(\widetilde\pi\) sent from \(x_i\) to the virtual target is re-routed to the cheapest real target \(y_{j_i}\); the mass \(v_j\) arriving at \(y_j\) from the virtual source is re-routed from the cheapest real source \(x_{i_j}\); and the virtual-to-virtual mass \(w\) is placed at the globally cheapest cell \((i_0,j_0)\).

Since the first \(n\) row sums and the first \(m\) column sums of \(\widetilde\pi\) equal \(a\) and \(b\), respectively, and the extra terms only add nonnegative mass, the resulting plan satisfies
\[
\pi\mathbf 1_m\geq a,
\qquad
\pi^\top\mathbf 1_n\geq b,
\qquad
\mathbf 1_n^\top\pi\mathbf 1_m=1,
\]
so \(\pi\) is feasible for \eqref{eq:finite-crot-lp}. Moreover, by the choice of the minimum-cost destinations and sources,
\[
C_{i j_i}=(\underline c_X)_i,
\qquad
C_{i_j j}=(\underline c_Y)_j,
\qquad
C_{i_0 j_0}=\underline c,
\]
so the realization is cost-preserving:
\[
\langle C,\pi\rangle
=
\langle\widetilde C,\widetilde\pi\rangle.
\]
Minimizing over all feasible \(\widetilde\pi\) yields
\[
\operatorname{CROT}_{c}^{\epsilon_P,\epsilon_Q}(\hat p,\hat q)
\leq
\operatorname{OT}_{\widetilde C}
(\widetilde p_{\epsilon_P},\widetilde q_{\epsilon_Q}).
\]

\medskip
\noindent
\textbf{Step 2:
\(\operatorname{OT}_{\widetilde C}
(\widetilde p_{\epsilon_P},\widetilde q_{\epsilon_Q})
\leq
\operatorname{CROT}_{c}^{\epsilon_P,\epsilon_Q}(\hat p,\hat q)\).}
Conversely, take any feasible plan \(\pi\) for \eqref{eq:finite-crot-lp}, with marginals \(p=\pi\mathbf 1_m\geq a\) and \(q=\pi^\top\mathbf 1_n\geq b\). Unlike in Step~1, the plan \(\pi\) carries no intrinsic labeling of which portion of its mass is nominal and which is contaminating; to map it into the augmented problem we must therefore assign such a labeling. At each source \(x_i\) we declare a fraction
\[
\lambda_i=
\begin{cases}
a_i/p_i, & p_i>0,\\
0, & p_i=0,
\end{cases}
\]
of the local mass to be nominal, and analogously at each target \(y_j\) a fraction
\[
\mu_j=
\begin{cases}
b_j/q_j, & q_j>0,\\
0, & q_j=0,
\end{cases}
\]
with \(0\leq\lambda_i,\mu_j\leq1\) since \(p\geq a\) and \(q\geq b\). Applying the two labels independently splits each mass \(\pi_{ij}\) into four parts,
\[
\lambda_i\mu_j\pi_{ij},\qquad
\lambda_i(1-\mu_j)\pi_{ij},\qquad
(1-\lambda_i)\mu_j\pi_{ij},\qquad
(1-\lambda_i)(1-\mu_j)\pi_{ij},
\]
corresponding respectively to nominal--nominal, nominal--contaminating, contaminating--nominal, and contaminating--contaminating transport. Collect these into an augmented plan by setting
\[
A_{ij}=\lambda_i\mu_j\pi_{ij},\qquad
u_i=\sum_j\lambda_i(1-\mu_j)\pi_{ij},\qquad
v_j=\sum_i(1-\lambda_i)\mu_j\pi_{ij},
\]
and
\[
w=\sum_{i,j}(1-\lambda_i)(1-\mu_j)\pi_{ij},
\qquad
\widetilde\pi=
\begin{pmatrix}
A & u\\
v^\top & w
\end{pmatrix}.
\]
Feasibility of \(\widetilde\pi\) is a direct marginal check. For each
\(i\),
\[
\sum_j A_{ij}+u_i
=\lambda_i\sum_j\pi_{ij}
=\lambda_i p_i=a_i,
\]
and similarly \(\sum_i A_{ij}+v_j=b_j\) for each \(j\). Moreover,
\[
\sum_jv_j+w=\sum_i(p_i-a_i)=\epsilon_P,
\qquad
\sum_i u_i+w=\sum_j(q_j-b_j)=\epsilon_Q.
\]
Hence
\(\widetilde\pi\in\Gamma(\widetilde p_{\epsilon_P},\widetilde q_{\epsilon_Q})\).

It remains to compare costs. By construction of the augmented cost matrix,
\[
(\underline c_X)_i\leq C_{ij},\qquad
(\underline c_Y)_j\leq C_{ij},\qquad
\underline c\leq C_{ij}
\qquad\text{for all }i,j,
\]
i.e., re-billing any of the last three parts of \(\pi_{ij}\) at the virtual-state price can only decrease its cost. Therefore
\[
\langle\widetilde C,\widetilde\pi\rangle
\leq
\langle C,\pi\rangle.
\]
Minimizing over all feasible \(\pi\) gives
\[
\operatorname{OT}_{\widetilde C}
(\widetilde p_{\epsilon_P},\widetilde q_{\epsilon_Q})
\leq
\operatorname{CROT}_{c}^{\epsilon_P,\epsilon_Q}(\hat p,\hat q).
\]

\medskip
Combining the two inequalities proves
\eqref{eq:augmented-crot-representation}.
\end{proof}

\subsection{Proof of the KL-only and Basic+ screening rules}
\label{app:screening-bounds}

\begin{proof}
Assume $K\ge2$, $a,\hat b\in\Delta_K$, $0\le\rho<\infty$, and $C\in\mathbb R_+^{K\times K}$ with $C_{ii}=0$, using the screening notation from the main text. If $D_{\mathrm{KL}}(\hat b\|a)\le\rho$, then $q=a$ is feasible and the diagonal transport plan has zero cost; hence $V(\rho)=0$.

For any KL-feasible $q$, Pinsker's inequality gives $\operatorname{TV}(\hat b,q)\le s_\rho$. In an optimal plan in $\Gamma(a,q)$, move $q_j-\hat b_j$ units of mass from each column with $q_j>\hat b_j$ to the deficient columns, preserving source row sums. Since total surplus equals total deficit, this produces a plan in $\Gamma(a,\hat b)$ by rerouting $\operatorname{TV}(\hat b,q)$ units of mass. Costs lie in $[0,c_{\max}]$, so
\[
\operatorname{OT}_C(a,q)\ge W-c_{\max}\operatorname{TV}(\hat b,q)\ge W-c_{\max}s_\rho.
\]
Moreover, every $\pi\in\Gamma(a,q)$ satisfies $\sum_i\pi_{ii}\le\sum_i\min\{a_i,q_i\}=1-\operatorname{TV}(a,q)$. Thus, by the definition of $c_{\min}$ and the triangle inequality for total variation,
\[
\operatorname{OT}_C(a,q)\ge c_{\min}\operatorname{TV}(a,q)\ge c_{\min}\bigl[\operatorname{TV}(a,\hat b)-s_\rho\bigr]_+.
\]
Minimizing over KL-feasible $q$, combining with $V(\rho)\ge0$, and using the feasible choice $q=\hat b$ for the upper bound yields $L_{\mathrm B}\le V(\rho)\le W=U_{\mathrm B}$.
\end{proof}

\section{Sharp KL-to-LV Outer Approximation on Finite Space}
\label{sharp_approx}
We now specialize the outer approximation problem to a finite discrete
space. 

Let $P_0$ and $P$ be probability measures on the finite state space $\{\omega_1,\dots,\omega_K\}$, with $K\geq2$ and $D_{\mathrm{KL}}(P_0\|P)<\infty$, and write
\[
p_{0,i}\coloneqq P_0(\{\omega_i\}),
\qquad
p_i\coloneqq P(\{\omega_i\}),
\qquad
i\in\{1,\ldots,K\},
\]
with $p_{0,i}>0$ for all $i$. Let
\[
m\coloneqq \min_{1\le i\le K}p_{0,i},
\qquad
s_i\coloneqq \frac{p_i}{p_{0,i}}>0,
\qquad
t\coloneqq \min_{1\le i\le K}s_i\in(0,1].
\]

Since $P$ is a probability measure on the same finite space,
\[
\sum_{i=1}^K p_{0,i}s_i
=
\sum_{i=1}^K p_i
=
1.
\]

The following result identifies the exact KL cost associated with a prescribed minimum likelihood ratio.

\begin{lemma}[Extremal KL Divergence at a Fixed Minimum Ratio]
\label{lem:min-extremal}
Assume $m\in(0,1)$ and define
\[
G_m(t)
:=
-m\log t
-(1-m)\log\left(\frac{1-mt}{1-m}\right),
\qquad
t\in(0,1].
\]
Among all probability measures $P$ satisfying
\[
\min_{1\le i\le K}\frac{p_i}{p_{0,i}}=t,
\]
the KL divergence is minimized at
\[
D_{\mathrm{KL}}(P_0\|P)=G_m(t).
\]
More precisely, the minimum is attained by choosing an index $j^\star$ with
\[
p_{0,j^\star}=m
\]
and setting
\[
s_{j^\star}=t,
\qquad
s_i=
r(t):=\frac{1-mt}{1-m},
\quad i\neq j^\star.
\]
Moreover, $G_m$ is strictly decreasing on $(0,1]$, with
\[
G_m(1)=0,
\qquad
G_m(t)\longrightarrow+\infty
\quad\text{as }t\downarrow0.
\]
Hence $G_m$ is invertible from $(0,1]$ onto $[0,\infty)$.
\end{lemma}

\begin{proof}
If $t=1$, then $s_i\ge1$ for every $i$, while
\[
\sum_{i=1}^Kp_{0,i}s_i=1.
\]
Hence $s_i=1$ for every $i$, and
\[
D_{\mathrm{KL}}(P_0\|P)=0=G_m(1).
\]

Assume henceforth that $t\in(0,1)$. Choose an index $j$ such that
\[
s_j=t,
\]
and write
\[
q:=p_{0,j}\ge m.
\]
The normalization condition gives
\[
\sum_{i\neq j}p_{0,i}s_i=1-qt.
\]
By the concavity of the logarithm,
\[
\sum_{i\neq j}p_{0,i}\log s_i
\le
(1-q)\log\left(\frac{1-qt}{1-q}\right),
\]
and therefore
\[
D_{\mathrm{KL}}(P_0\|P)
\ge
F_t(q),
\]
where
\[
F_t(q)
:=
-q\log t
-(1-q)\log\left(\frac{1-qt}{1-q}\right).
\]

For fixed $t\in(0,1)$, define
\[
v:=\frac{1-qt}{t(1-q)}\ge1.
\]
A direct differentiation yields
\[
F_t'(q)
=
\log v-1+\frac1v.
\]
Since
\[
\log v-1+\frac1v\ge0,
\qquad v\ge1,
\]
$F_t$ is nondecreasing in $q$. Hence
\[
D_{\mathrm{KL}}(P_0\|P)
\ge
F_t(q)
\ge
F_t(m)
=
G_m(t).
\]

Equality is attained by choosing $j^\star$ such that $p_{0,j^\star}=m$ and setting
\[
s_{j^\star}=t,
\qquad
s_i=\frac{1-mt}{1-m},
\quad i\neq j^\star.
\]
Indeed,
\[
mt+(1-m)\frac{1-mt}{1-m}=1,
\]
and the remaining ratios satisfy
\[
\frac{1-mt}{1-m}\ge1>t.
\]
Thus the minimum ratio is exactly $t$, and
\[
D_{\mathrm{KL}}(P_0\|P)=G_m(t).
\]

Finally,
\[
G_m'(t)
=
-\frac{m(1-t)}{t(1-mt)}
<0,
\qquad t\in(0,1),
\]
while
\[
G_m(1)=0,
\qquad
G_m(t)\longrightarrow+\infty
\quad\text{as }t\downarrow0.
\]
Hence $G_m$ is invertible on $(0,1]$.
\end{proof}

We next relate $t$ to the LV distortion. For every
$A\subseteq\Omega$,
\[
P(A)
=
\sum_{\omega_i\in A}p_{0,i}s_i
\ge
tP_0(A).
\]
Hence
\[
D_{\mathrm{LV}}(P,P_0)\le1-t.
\]
If $j$ satisfies $s_j=t$, then taking $A=\{\omega_j\}$ gives
\[
\frac{P_0(\{\omega_j\})-P(\{\omega_j\})}
     {P_0(\{\omega_j\})}
=
1-t.
\]
Therefore,
\[
D_{\mathrm{LV}}(P,P_0)=1-t.
\]

Combining this identity with Lemma~\ref{lem:min-extremal} gives the sharp finite-space outer radius.

\begin{proposition}[Sharp Finite-Space Outer Radius]
\label{prop:finite-sharp-outer}
For $m\in(0,1)$ and $\rho\ge0$, let
\[
t^\star(\rho,m)
:=
G_m^{-1}(\rho)
\]
and define
\[
\epsilon^\star(\rho,m)
:=
1-t^\star(\rho,m).
\]
Then
\[
\mathcal B_{\mathrm{KL}}^{\rho}(P_0)
\subseteq
\mathcal B_{\mathrm{LV}}^{\epsilon^\star(\rho,m)}(P_0).
\]
Moreover, the radius $\epsilon^\star(\rho,m)$ is sharp.
\end{proposition}

\begin{proof}
Let
\[
D_{\mathrm{KL}}(P_0\|P)\le\rho.
\]
By Lemma~\ref{lem:min-extremal},
\[
G_m(t)
\le
D_{\mathrm{KL}}(P_0\|P)
\le
\rho.
\]
Since $G_m$ is strictly decreasing,
\[
t\ge G_m^{-1}(\rho)
=
t^\star(\rho,m).
\]
Therefore,
\[
D_{\mathrm{LV}}(P,P_0)
=
1-t
\le
1-t^\star(\rho,m)
=
\epsilon^\star(\rho,m).
\]

To see that the bound is sharp, take the extremal distribution from Lemma~\ref{lem:min-extremal} with
\[
t=t^\star(\rho,m).
\]
For this distribution,
\[
D_{\mathrm{KL}}(P_0\|P)
=
G_m(t^\star(\rho,m))
=
\rho,
\]
while
\[
D_{\mathrm{LV}}(P,P_0)
=
1-t^\star(\rho,m)
=
\epsilon^\star(\rho,m).
\]
Hence the stated outer radius is attained.
\end{proof}

In particular,
\[
\epsilon^\star(\rho,m)
=
1-G_m^{-1}(\rho)
\]
is nondecreasing in $\rho$ and satisfies
\[
\epsilon^\star(\rho,m)\downarrow0
\qquad
\text{as }\rho\downarrow0.
\]

\section{Unified numerical computation of LV approximation radii}
\label{radius-est}

We present a common numerical framework for the fixed-center outer approximation, the optimal recentered outer approximation, and the sharp same-center inner approximation. Let $a=(a_1,\ldots,a_K)\in\Delta_K$ be the nominal probability vector on a fixed ambient state space of size $K\geq1$, and write $\rho=\rho\in[0,\infty)$. Zero empirical coordinates are permitted, and all ambient categories are retained.

\paragraph{Singleton state space.}

If $K=1$, then $\Delta_1=\{(1)\}$ and the KL ambiguity set is the singleton $\{a\}$ for every $\rho\geq0$. We set
\[
\ell_1=1,
\qquad
a^{\mathrm{rec}}=a=(1),
\qquad
\epsilon^{\mathrm{out,fix}}
=
\epsilon^{\mathrm{out,rec}}
=
\epsilon^{\mathrm{in}}
=
0.
\]
Every LV radius represents the same singleton in this case, and zero is chosen as a convenient representative. No scalar inversion is required. The remaining constructions concern $K\geq2$, including nominal point masses in a larger ambient state space.

For $K\geq2$, define
\[
m_0\coloneqq\min_{1\leq i\leq K}a_i,
\qquad
m_+\coloneqq\min_{\{i:a_i>0\}}a_i.
\]
Thus, $m_0\in[0,1)$ and $m_+\in(0,1]$. The inner approximation depends on the minimum over all ambient coordinates, whereas the fixed-center outer approximation depends on the minimum positive nominal mass.

\paragraph{A common scalar equation.}

For $\alpha\in(0,1]$, define
\begin{equation*}
\label{eq:unified-radius-kernel}
G_\alpha(t)
\coloneqq
d_{\mathrm{Ber}}(\alpha\|\alpha t)
=
\begin{cases}
-\alpha\log t
-(1-\alpha)\log\left(\dfrac{1-\alpha t}{1-\alpha}\right),
&0<\alpha<1,\\[2mm]
-\log t,
&\alpha=1,
\end{cases}
\qquad 0<t\leq1.
\end{equation*}
For $0<\alpha<1$, the function satisfies $G_\alpha(1)=0$, $G_\alpha(t)\to\infty$ as $t\downarrow0$, and
\[
G_\alpha'(t)
=
-\frac{\alpha(1-t)}{t(1-\alpha t)}
<0,
\qquad 0<t<1.
\]
The same strict monotonicity and endpoint properties hold for $G_1(t)=-\log t$. Consequently, for every finite $\rho\geq0$ and $\alpha\in(0,1]$, there exists a unique $t^\star(\rho,\alpha)\in(0,1]$ satisfying
\begin{equation*}
\label{eq:unified-radius-root}
G_\alpha(t^\star(\rho,\alpha))=\rho.
\end{equation*}
The boundary cases have explicit solutions:
\[
t^\star(0,\alpha)=1,
\qquad
t^\star(\rho,1)=e^{-\rho}.
\]
Coordinates with zero nominal mass are handled directly below and require no scalar inversion.

\paragraph{Specializations to the three approximation constructions.}

For the fixed-center outer approximation, only coordinates with $a_i>0$ impose nontrivial LV lower constraints. The controlling mass is therefore $m_+$. Indeed, when $m_+<1$, the exact minimum of $q_i/a_i$ over the KL ball is $t^\star(\rho,a_i)$ for each positive nominal coordinate. The monotonicity argument in Lemma~\ref{lem:min-extremal} shows that this quantity is nondecreasing in $a_i$, so its minimum is attained at $a_i=m_+$. Thus, the sharp fixed-center outer radius is 
\[ \epsilon^{\mathrm{out,fix}}=1-t^\star(\rho,m_+). \]
In particular, if $m_+=1$ and $K\geq2$, then 
\[ \epsilon^{\mathrm{out,fix}}=1-e^{-\rho}. \]

For the optimal recentered outer approximation, the exact coordinatewise lower bounds of the KL ball are
\[
\ell_i
=
\begin{cases}
0,
&a_i=0,\\[1mm]
a_i\,t^\star(\rho,a_i),
&0<a_i<1,\\[1mm]
e^{-\rho},
&a_i=1.
\end{cases}
\]
For $a_i=0$, the nominal vector itself attains the minimum zero. For $0<a_i<1$, the scalar equation gives $d_{\mathrm{Ber}}(a_i\|\ell_i)=\rho$. For $a_i=1$, the KL constraint reduces to $-\log q_i\leq\rho$, yielding $\ell_i=e^{-\rho}$. Set
\[
s=\sum_{i=1}^K\ell_i,
\qquad
a_i^{\mathrm{rec}}=\frac{\ell_i}{s},
\qquad
\epsilon^{\mathrm{out,rec}}=1-s.
\]
For finite $\rho$, we have $s>0$, so the recentered probability vector is well defined even when some of its coordinates are zero.

For the sharp same-center inner approximation, first suppose $m_0>0$. Then
\[
G_{1-m_0}(1-\epsilon)
=
-(1-m_0)\log(1-\epsilon)
-m_0\log\left(1-\epsilon+\frac{\epsilon}{m_0}\right)
=
H_{m_0}(\epsilon).
\]
If $m_0=0$, choose an ambient coordinate $j$ with $a_j=0$. The vertex $q=(1-\epsilon)a+\epsilon e_j$ satisfies
\[
D_{\mathrm{KL}}(a\|q)
=
-\log(1-\epsilon),
\]
so the universal inner radius $1-e^{-\rho}$ is already sharp. Both cases can therefore be written as
\[
\epsilon^{\mathrm{in}}
=
1-t^\star(\rho,1-m_0).
\]
In particular, $m_0=0$ invokes the explicit $\alpha=1$ branch.

If the nominal vector is a point mass but the ambient state space has $K\geq2$ categories, these formulas give
\[
a^{\mathrm{rec}}=a,
\qquad
\epsilon^{\mathrm{out,fix}}
=
\epsilon^{\mathrm{out,rec}}
=
\epsilon^{\mathrm{in}}
=
1-e^{-\rho}.
\]
This case retains all unobserved ambient categories and is distinct from the singleton ambient state space treated above.

\begin{corollary}[Small-radius calibration]
\label{cor:small-radius}
For each fixed $\alpha\in(0,1)$, as $\rho\downarrow0$,
\[
1-t^\star(\rho,\alpha)
=
\sqrt{\frac{2(1-\alpha)}{\alpha}\rho}
+
o(\sqrt{\rho}).
\]
\end{corollary}

\begin{proof}
Write $t=1-\eta$, where $\eta\downarrow0$. Taylor expansion yields
\[
\begin{aligned}
G_\alpha(1-\eta)
&=
-\alpha\log(1-\eta)
-(1-\alpha)\log\left(1+\frac{\alpha}{1-\alpha}\eta\right)\\
&=
\frac{\alpha}{2(1-\alpha)}\eta^2+o(\eta^2).
\end{aligned}
\]
Solving $G_\alpha(1-\eta)=\rho$ gives the stated expansion.
\end{proof}

Taking $\alpha=m_+$ recovers the fixed-center outer-radius expansion when $m_+<1$, while taking $\alpha=1-m_0$ gives the sharp inner-radius expansion when $m_0>0$. For $\alpha=1$, the explicit solution instead gives $1-t^\star(\rho,1)=1-e^{-\rho}=\rho+O(\rho^2)$.

\paragraph{Initial bracketing.}

Only the case $0<\alpha<1$ and $\rho>0$ requires numerical iteration. Define
\[
t_-^{(0)}
\coloneqq
\exp\left(
-\frac{\rho+(1-\alpha)\log\frac{1}{1-\alpha}}{\alpha}
\right),
\qquad
t_+^{(0)}
\coloneqq
\exp\left(-\frac{\rho}{\alpha}\right).
\]
Then
\[
0<t_-^{(0)}\leq t^\star(\rho,\alpha)\leq t_+^{(0)}<1.
\]
To verify this, note that
\[
1\leq\frac{1-\alpha t}{1-\alpha}\leq\frac{1}{1-\alpha},
\qquad 0<t\leq1,
\]
and hence
\[
-\alpha\log t+(1-\alpha)\log(1-\alpha)
\leq G_\alpha(t)\leq-\alpha\log t.
\]
It follows that
\[
G_\alpha(t_-^{(0)})\geq\rho,
\qquad
G_\alpha(t_+^{(0)})\leq\rho.
\]

\paragraph{Safeguarded Newton--bisection.}

We maintain a bracket $[t_-,t_+]$ satisfying
\[
G_\alpha(t_-)\geq\rho\geq G_\alpha(t_+),
\qquad
t^\star(\rho,\alpha)\in[t_-,t_+].
\]
For $0<\alpha<1$, the small-radius expansion provides the initial predictor
\[
\widetilde t_0
=
1-\sqrt{\frac{2(1-\alpha)}{\alpha}\rho},
\]
which is projected onto the initial bracket. At each iteration, a Newton proposal is accepted only if it lies in the central part of the current bracket; otherwise, a bisection step is used. This ensures that the bracket width decreases by a factor of at most $3/4$ at every iteration. 

\begin{algorithm}[!t]
\caption{Unified Newton--bisection solver for LV radius calibration}
\label{alg:unified-radius-solver}
\begin{algorithmic}[1]

\Statex \textbf{Input:} Parameter $\alpha\in(0,1]$, finite KL radius $\rho\geq0$, and numerical tolerance $\tau_{\mathrm{num}}>0$
\Statex \textbf{Output:} A root bracket $[t_-,t_+]$ containing $t^\star(\rho,\alpha)$, with $t_+-t_-\leq\tau_{\mathrm{num}}$

\If{$\rho=0$}
    \State \Return $(1,1)$
\EndIf

\If{$\alpha=1$}
    \State \Return $(e^{-\rho},e^{-\rho})$
\EndIf

\State Initialize
\[
t_-\gets
\exp\left(
-\frac{\rho+(1-\alpha)\log\frac{1}{1-\alpha}}{\alpha}
\right),
\qquad
t_+\gets\exp\left(-\frac{\rho}{\alpha}\right).
\]

\State Set
\[
t\gets
\min\left\{
t_+,\,
\max\left\{
t_-,\,
1-\sqrt{\frac{2(1-\alpha)}{\alpha}\rho}
\right\}
\right\}.
\]

\While{$t_+-t_->\tau_{\mathrm{num}}$}

    \State Compute the Newton proposal
    \[
    \widetilde t
    \gets
    t-\frac{G_\alpha(t)-\rho}{G_\alpha'(t)}.
    \]

    \If{$\widetilde t$ is not finite or $\widetilde t\notin[t_-+\frac14(t_+-t_-),\,t_+-\frac14(t_+-t_-)]$}
        \State $\widetilde t\gets(t_-+t_+)/2$
    \EndIf

    \If{$G_\alpha(\widetilde t)\geq\rho$}
        \State $t_-\gets\widetilde t$
    \Else
        \State $t_+\gets\widetilde t$
    \EndIf

    \State $t\gets\widetilde t$

\EndWhile

\Statex \textit{Use the lower root endpoint for outer reconstruction and the upper root endpoint for inner reconstruction.}

\State \Return $(t_-,t_+)$

\end{algorithmic}
\end{algorithm}

The bracket-width stopping criterion directly controls the error in the recovered radii. A residual criterion alone does not provide the same control near $\rho=0$, since $G_\alpha'(t)\to0$ as $t\uparrow1$ for $0<\alpha<1$.

\paragraph{Conservative numerical reconstruction.}

For $K\geq2$, let $[t_-(\rho,\alpha),t_+(\rho,\alpha)]$ denote the bracket returned by Algorithm~\ref{alg:unified-radius-solver}. The fixed-center outer and inner radii are reconstructed as
\[
\begin{aligned}
\widehat\epsilon^{\mathrm{out,fix}}
&=1-t_-(\rho,m_+)
\geq\epsilon^{\mathrm{out,fix}},\\
\widehat\epsilon^{\mathrm{in}}
&=1-t_+(\rho,1-m_0)
\leq\epsilon^{\mathrm{in}}.
\end{aligned}
\]

For the recentered outer approximation, set
\[
\widehat\ell_i
=
\begin{cases}
0,&a_i=0,\\[1mm]
a_i\,t_-(\rho,a_i),&a_i>0,
\end{cases}
\qquad
\widehat s=\sum_{i=1}^K\widehat\ell_i,
\]
and define
\[
\widehat a_i^{\mathrm{rec}}
=
\frac{\widehat\ell_i}{\widehat s},
\qquad
\widehat\epsilon^{\mathrm{out,rec}}
=
1-\widehat s.
\]
Since $\widehat\ell_i\leq\ell_i$ and $(1-\widehat\epsilon^{\mathrm{out,rec}})\widehat a_i^{\mathrm{rec}}=\widehat\ell_i$, the reconstructed LV ball remains a valid outer approximation.

For use in Algorithm~\ref{alg:lv_approx}, the calibration framework returns $(\widehat\epsilon^{\mathrm{in}},\widehat a^{\mathrm{out}},\widehat\epsilon^{\mathrm{out}})$, where $(\widehat a^{\mathrm{out}},\widehat\epsilon^{\mathrm{out}})=(a,\widehat\epsilon^{\mathrm{out,fix}})$ for the fixed-center outer approximation and $(\widehat a^{\mathrm{out}},\widehat\epsilon^{\mathrm{out}})=(\widehat a^{\mathrm{rec}},\widehat\epsilon^{\mathrm{out,rec}})$ for the recentered outer approximation; the inner LV ball remains centered at $a$. If the explicit inner construction of Theorem~\ref{thm:inner-ball} is selected, use $1-e^{-\rho}$ instead of $\widehat\epsilon^{\mathrm{in}}$.

These inclusion guarantees are stated in exact arithmetic. Certified floating-point implementations require verified sign tests and appropriate directed rounding in all branches and in the final reconstruction.

\section{Numerical implementation of bounds-computation}
\label{numerical-implementation}

Let $(a_{\mathrm{out}},b_{\mathrm{out}})$ and $(a_{\mathrm{in}},b_{\mathrm{in}})$ denote the outer and inner augmented marginals. The outer problem provides a lower bound through a feasible dual solution, and the inner problem provides an upper bound through a feasible transport plan. In the LP implementation, we extract the approximate primal transport plans and dual potentials returned by the solver. Since these are only approximately feasible, we first repair them. We correct the outer potentials by setting $\bar f_i=f_i-\max\{0,\max_j(f_i+g_j-\widetilde C_{ij})\}$ and $\bar g_j=g_j$, which ensures dual feasibility, $\bar f_i+\bar g_j\leq\widetilde C_{ij}$.

For the inner plan, we first replace negative entries by zero. We then scale down each row whose sum exceeds its target in $a_{\mathrm{in}}$ so that the row sum equals the target, leaving the other rows unchanged. Next, we apply the same rule to the columns of the row-scaled plan, using $b_{\mathrm{in}}$ as the column targets. Let $P$ denote the resulting plan. In exact arithmetic, its row and column sums do not exceed their respective targets. The remaining mass deficits in row $i$ and column $j$ are therefore
\[
r_i=(a_{\mathrm{in}})_i-\sum_jP_{ij}\geq0,\qquad s_j=(b_{\mathrm{in}})_j-\sum_iP_{ij}\geq0.
\]
Since both target marginals have total mass one, the total missing mass is the same whether computed from rows or columns:
\[
\Delta=\sum_i r_i=\sum_j s_j=1-\sum_{i,j}P_{ij}.
\]

We distribute the missing mass in proportion to these deficits by setting $\widehat\pi_{\mathrm{in}}=P+rs^\top/\Delta$ when $\Delta>0$, and $\widehat\pi_{\mathrm{in}}=P$ otherwise. This adds exactly $r_i$ to row $i$ and $s_j$ to column $j$, so in exact arithmetic $\widehat\pi_{\mathrm{in}}\in\Gamma(a_{\mathrm{in}},b_{\mathrm{in}})$. Weak duality and primal feasibility then yield
\[
L_{\mathrm{LP}}:=a_{\mathrm{out}}^\top\bar f+b_{\mathrm{out}}^\top\bar g
\leq C_{\mathrm{KL}}^\star
\leq\langle\widetilde C,\widehat\pi_{\mathrm{in}}\rangle=:U_{\mathrm{LP}}.
\]
In floating-point arithmetic, we widen the reported endpoints outward (decreasing the lower endpoint and increasing the upper endpoint) to account for numerical evaluation errors, remaining marginal residuals, and augmented-marginal construction errors.

For the Sinkhorn algorithm, we first remove rows and columns with zero marginal mass before solving each augmented problem, since their scaling factors would be zero and their logarithms undefined. For the outer problem, we reindex the remaining entries and denote the reduced marginals and cost matrix by \(a,b,C\). All indices below refer to this reduced problem.

For numerical stability, we subtract \(s_0=\min_{i,j}C_{ij}\) from all costs, so that the largest entry of the kernel \(\exp(-(C-s_0)/\tau)\) is one. Since every feasible transport plan has unit mass, this shifts the objective by the constant \(-s_0\) without changing the optimizer. Sinkhorn alternately rescales the rows and columns of this kernel to approximately match the marginals \(a,b\). The resulting transport matrix has entries \[ \widehat\pi_{ij}=u_i\exp\!\left(-\frac{C_{ij}-s_0}{\tau}\right)v_j, \] where \(u,v>0\) are the row and column scaling factors.

To obtain a lower bound without requiring convergence, we convert these factors into entropic dual potentials. Under the convention \(H(\pi)=-\sum_{i,j}\pi_{ij}\log\pi_{ij}\), the choice \[ f_i=\tau(\log u_i+1)+s_0,\qquad g_j=\tau\log v_j \] satisfies \(\exp((f_i+g_j-C_{ij})/\tau-1)=\widehat\pi_{ij}\). Evaluating the entropic dual at these potentials gives \[
\begin{aligned}
D_{\mathrm{out}}
:=& D_{C,\tau}(f,g;a,b) \\
 =& s_0+\tau\Bigg[
    1+\sum_i a_i\log u_i+\sum_j b_j\log v_j
    -\sum_{i,j}\exp\!\left(\log u_i+\log v_j-\frac{C_{ij}-s_0}{\tau}\right)
\Bigg].
\end{aligned}
\]

The exponential sum equals the total mass of \(\widehat\pi\).
We evaluate it explicitly from \(u\), \(v\), and \(C\)
rather than setting it to one. By entropic weak duality, the nonnegativity of \(H\) on unit-mass plans, and the outer relaxation, respectively, \[ D_{\mathrm{out}}\leq\min_{\pi\in\Gamma(a,b)}\left\{\langle C,\pi\rangle-\tau H(\pi)\right\}\leq\operatorname{OT}_{C}(a,b)\leq C_{\mathrm{KL}}^\star. \]

For the inner problem, we apply the plan repair described for the LP implementation to the Sinkhorn plan and use the unregularized transport cost of the repaired plan as the upper endpoint. Combining the outer dual bound with the minimum-cost bound $\underline c$ gives, in exact arithmetic,
\[
L_{\mathrm{SH}}:=\max\{\underline c,D_{\mathrm{out}}\}
\leq C_{\mathrm{KL}}^\star
\leq\langle\widetilde C,\widehat\pi_{\mathrm{in}}\rangle=:U_{\mathrm{SH}}.
\]
We record the iteration count and marginal residuals. Since these bounds do not require convergence, runs that reach the prescribed iteration limit are retained when the subsequent numerical checks pass. As in the LP implementation, the reported floating-point endpoints are widened outward to account for numerical evaluation errors, remaining marginal residuals, and augmented-marginal construction errors.

For numerical validation, we solve the original KL-constrained problem directly and report a single reference value. We use CVXPY with the CLARABEL solver, with tolerances of $2\times10^{-10}$ and at most $700$ iterations. We assess the accuracy of this reference value using an independently evaluated primal--dual gap and feasibility checks: the primal objective is evaluated on a repaired transport plan that satisfies the original constraints within numerical tolerance, and the dual objective is evaluated after correcting the dual variables to ensure feasibility. Both repairs are described below.

To repair the primal solution, we clip negative plan entries and normalize the total mass; for fixed-source references, we instead rescale the rows to their prescribed masses. If a KL budget is still exceeded, we mix the resulting plan $P$ with a nominal balanced OT plan $\pi_0\in\Gamma(a,b)$, which satisfies all KL budgets:
\[
\pi_{\mathrm{ref}}=(1-\theta)\pi_0+\theta P.
\]
For each exceeded budget, a scalar root search finds the value of $\theta$ at which that budget becomes active. We take the smallest of these values, subtract $10^{-13}$ as a safety margin, and clip the result at zero. If no budget is exceeded, we use $\pi_{\mathrm{ref}}=P$. The repaired mass and KL constraints are checked with tolerance $10^{-11}$.

To repair the dual solution for two-sided references, let $\alpha_i$ and $\beta_j$ denote the solver-returned multipliers of the source- and target-marginal equalities, respectively. We clip the KL multipliers to nonnegative values and set
\[
\alpha_i\leftarrow\min\{\alpha_i,-10^{-15}\},\qquad \beta_j\leftarrow\min\{\beta_j,-10^{-15}\},\qquad \eta=\max_{i,j}(-C_{ij}-\alpha_i-\beta_j).
\]
Here $\eta$ is the multiplier of the unit-mass constraint. This choice gives $C_{ij}+\alpha_i+\beta_j+\eta\ge0$, so the transport dual constraints hold in exact arithmetic. We then reevaluate the dual objective at these corrected multipliers to obtain $d_{\mathrm{ref}}$, and replace it by $\max\{\min_{i,j}C_{ij},d_{\mathrm{ref}}\}$, since every unit-mass plan has cost at least $\min_{i,j}C_{ij}$. For fixed-source references, we instead reconstruct potentials using $v_j=\min_i(C_{ij}-u_i)$ and determine the remaining scalar shift by a one-dimensional root search when needed.

Let $p_{\mathrm{ref}}=\langle C,\pi_{\mathrm{ref}}\rangle$ be the repaired primal objective. We pad both values by $10^{-9}$ to absorb floating-point evaluation errors, defining
\[
L_{\mathrm{ref}}=d_{\mathrm{ref}}-10^{-9},\qquad U_{\mathrm{ref}}=p_{\mathrm{ref}}+10^{-9},
\]
and report $V_{\mathrm{ref}}=(L_{\mathrm{ref}}+U_{\mathrm{ref}})/2$ as the reference value.

A reference is accepted only when the solver termination status and independent feasibility checks pass, both endpoints are finite, and the padded primal--dual gap satisfies $0\le U_{\mathrm{ref}}-L_{\mathrm{ref}}\le\varepsilon_{\mathrm{ref}}=2\times10^{-7}$.

\end{document}